\PassOptionsToPackage{full}{textcomp}
\documentclass{article}
\usepackage[main, final]{neurips_2026}
\usepackage{etoolbox}

\usepackage[utf8]{inputenc}
\usepackage[T1]{fontenc}
\usepackage{inconsolata}
\usepackage{times}

\usepackage{amsmath,amssymb,amsfonts}
\usepackage{nicefrac}
\usepackage{latexsym}
\usepackage{stix}
\usepackage{microtype}
\usepackage{geometry}
\usepackage{float}
\usepackage{placeins}
\usepackage{caption}
\usepackage{adjustbox}
\usepackage{etoc}
\usepackage{comment}

\usepackage[table]{xcolor}
\usepackage{colortbl}
\usepackage{booktabs}
\usepackage{multirow}
\usepackage{tabularx}
\usepackage[most]{tcolorbox}
\usepackage{siunitx}

\usepackage{titletoc}

\usepackage{algorithm}
\usepackage{algpseudocode}
\usepackage{graphicx}
\usepackage{enumitem}
\usepackage[colorlinks=true, linkcolor=blue, citecolor=blue, urlcolor=blue]{hyperref}
\usepackage{url}
\usepackage{fontawesome5} % Load the fontawesome5 package
\definecolor{cellgreen}{HTML}{D0EDD0}
\definecolor{cellred}{HTML}{F5D0D0}
\definecolor{cellyellow}{HTML}{FDF6CE}
\definecolor{cellpeak}{HTML}{EBF3FB}
\definecolor{hdrgray}{HTML}{E6E8EB}
\definecolor{seistint}{HTML}{EBF3FB}
\definecolor{cardnavy}{HTML}{1F2F4A}
\definecolor{refblue}{HTML}{E3ECF7}
\definecolor{seisblue}{HTML}{D5E6F7}
\definecolor{basegray}{HTML}{F1F2F4}
\definecolor{gaingreen}{HTML}{DDF0DD}
\definecolor{lossred}{HTML}{F8DDDD}
\definecolor{famsparse}{HTML}{FFF7DC}
\definecolor{famdense}{HTML}{E6F4E4}
\definecolor{famlate}{HTML}{DFF2F0}
\definecolor{famllm}{HTML}{EFE8F7}
\definecolor{famprod}{HTML}{FCEADF}
\definecolor{famheur}{HTML}{EFEFEF}
\newcommand{\gain}[1]{\cellcolor{gaingreen}#1}
\newcommand{\loss}[1]{\cellcolor{lossred}#1}

\newcommand{\bandrules}[1][1.1]{\setlength{\aboverulesep}{0pt}\setlength{\belowrulesep}{0pt}\renewcommand{\arraystretch}{#1}}
\newcommand{\swatch}[2]{{\setlength{\fboxsep}{1.2pt}\colorbox{#1}{#2}}}

\newcommand{\seismos}{\textsc{SEISMOS}}

\title{\seismos{}: A Statistical Signal Detection Framework for Semantic Chunking}

\author{%
\textbf{
Ishtiak Mahmud Saad\textsuperscript{$\clubsuit$},
Mominul Islam\textsuperscript{$\vardiamondsuit$},
Shahriyar Zaman Ridoy\textsuperscript{$\varheartsuit\bigstar$}},\\
\textbf{Md Manjurul Ahsan\textsuperscript{$\spadesuit\bigstar$}, and
Azmine Toushik Wasi\textsuperscript{$\maltese\bigstar$}}
\\[2pt]
\textsuperscript{$\clubsuit$}Rajshahi University of Engineering \& Technology
\textsuperscript{$\vardiamondsuit$}Tulane University \\
\textsuperscript{$\varheartsuit$}North South University
\textsuperscript{$\spadesuit$}University of Oklahoma
\textsuperscript{$\maltese$}University of Surrey
\\
\textsuperscript{$\bigstar$}Computational Intelligence and Operations Laboratory (CIOL)
\\[2pt]
\small{\texttt{ishtiak.m.saad@gmail.com, mislam9@tulane.edu,}}\\[-1pt]
\small{\texttt{shahriyar.ridoy@northsouth.edu, ahsan@ou.edu, a.wasi@surrey.ac.uk}}
}

\begin{document}
\maketitle

\begin{abstract}
Chunking is a hidden bottleneck in dense retrieval and retrieval-augmented
generation: it determines the units that can be indexed, retrieved, and
ultimately used as evidence. Yet most systems still segment documents using
fixed token windows or globally thresholded semantic similarity drops, treating
chunking as an engineering heuristic rather than a statistical decision. We
propose \textbf{\seismos{}}, a statistical signal detection framework for semantic
chunking. \seismos{} models consecutive sentence-embedding cosine similarities as a
document-level signal and derives boundary decisions from the null hypothesis of
no semantic transition. Across four development BEIR corpora, we establish three
corpus-invariant properties: bimodal document structure, rapid survival decay of
shallow local minima, and positive lag-1 autocorrelation. These properties show
that semantic boundaries should be detected by variance-normalized deviations,
not by document means or global similarity thresholds. Accounting for
autocorrelation leads to a normalized discrete Laplacian detector that identifies
significant semantic valleys through a single interpretable decision rule.
Evaluated on five BEIR benchmarks, \seismos{} consistently improves over
fixed-length, recursive, and production semantic chunking baselines under one
fixed operating configuration. Without corpus-specific retuning, the same
detector transfers to a held-out TREC-COVID corpus. Beyond short documents,
\seismos{} remains competitive with strong fixed-length chunking on long-document
(DAPR, ConTEB) and multilingual (MIRACL) retrieval across four encoders, and in
end-to-end RAG on LongBench it retrieves better-ranked evidence and yields more
faithful answers at 15--23$\times$ lower preprocessing cost than production
semantic chunkers. Our results suggest that the
boundaries needed for effective retrieval are already encoded in
embedding-similarity signals, and that principled, efficient, LLM-free chunking
can be obtained by detecting them statistically. SEISMOS is available at: \href{https://seismos-sc.github.io/}{\texttt{seismos-sc.github.io}}.

\end{abstract}

% ============================================================

\section{Introduction}
Retrieval-augmented generation (RAG) systems ground language model outputs in
external evidence retrieved from a pre-indexed
corpus~\cite{lewis2020retrieval, guu2020realm, shi2023replug}, and a model
cannot reason over evidence the retriever fails to surface~\cite{izacard2021fido,
trivedi2022interleaving}. Most research therefore targets retrievers,
rerankers, encoders, or generators. Yet a more primitive design choice is made
before any query is observed: each document must be partitioned into the units
that will be indexed, retrieved, and used as evidence. This preprocessing step,
\emph{chunking}, imposes a structural constraint on every downstream
component, and its failures are silent. Once a document is mis-segmented, no
retriever, reranker, or generator can recover a coherent evidence unit that was
never created.

Despite this leverage, chunking remains a comparatively under-theorized stage of
the RAG pipeline. Retrieval systems commonly index fixed-length
passages~\cite{callan1994passage, salton1993automatic,
karpukhin2020dense, izacard2022contriever}, with measurable cost: uniform
segmentation can split coherent evidence and merge unrelated facts, degrading
both precision and recall in dense retrieval~\cite{chen2024dense,
shin2025multidocfusion, lyu2024}. Semantic chunking, placing
boundaries where consecutive sentence-embedding cosine similarity
drops, offers a natural alternative~\cite{hearst1997texttiling,
reimers2019sentencebert, xiao2023cpack}. It now underlies a growing family of
methods, including breakpoint thresholding~\cite{qu2025semantic},
LLM-prompted boundary identification~\cite{duarte2024lumberchunker},
perplexity-based segmentation~\cite{zhao2024metachunking}, deferred chunking
under long-context encoders~\cite{gunther2024late}, and post-hoc chunk
filtering~\cite{ru2024chunkrag}. Yet the boundary criterion usually takes the
same form: a global threshold, fixed by hand or set as a corpus percentile of
similarity drops~\cite{qu2025semantic, langchain2023semantic,
llamaindex2023semantic}.

We argue that this design is not merely heuristic but statistically
misspecified. Boundary detection is, at its core, a hypothesis test: at each
candidate position, we must decide whether an observed similarity drop is
consistent with the null hypothesis of no semantic transition. Under that null,
a key cancellation occurs: \emph{the document mean similarity $\bar{x}_D$ drops
out of the test statistic by construction}. It is orthogonal to the inference
being made and cannot legitimately appear in a threshold derived from the null.
Yet thresholds proportional to $\bar{x}_D$, or corpus-level percentiles shaped
by inter-document variation, are common in current systems. The well-specified
normalizer, derived from the null distribution itself, is the document standard
deviation $\sigma_D$.

We propose \textbf{\seismos{}}, a statistical signal detection framework for
semantic chunking, grounded in three core ideas. First, we identify \textbf{three corpus-invariant signal properties} across four development corpora from the Benchmarking Information Retrieval (\textsc{beir}) benchmark~\cite{thakur2021beir}: bimodal document structure, where 18--23\% of documents contain genuine boundaries and 34--58\% are flat; exponential survival decay of shallow local minima; and positive first-order autoregressive (AR(1)) autocorrelation of 0.27--0.38 (\S\ref{app:signal}). Second, we derive a \textbf{variance-normalized boundary test} from the null distribution of the
similarity signal, replacing mean-scaled thresholding with a $z$-scored
criterion whose single parameter $k$ corresponds directly to a Gaussian-tail
false-positive rate (\S\ref{sec:hypothesis}). Third, we introduce an
\textbf{AR(1)-corrected discrete Laplacian detector} whose statistic is exact
under AR(1) and self-normalizing: a single sample standard deviation of the
second-difference sequence absorbs both $\sigma$ and $\rho$ without external
estimation (\S\ref{sec:laplacian}). \seismos{} requires only the sentence encoder
already used for indexing, runs in $O(n)$ time after embedding, exposes one
interpretable parameter, and incurs no LLM forward pass at chunking
time, placing it in a lower-cost regime than recent LLM-based
segmenters~\cite{duarte2024lumberchunker, zhao2024metachunking}.

Our contributions are as follows:
\begin{itemize}[label=$\Rightarrow$, itemsep=0.3pt, topsep=0.3pt, parsep=0pt, partopsep=0pt]
  \item A statistical reframing of semantic chunking as hypothesis testing,
        formally identifying threshold-by-percentile and threshold-by-mean
        designs as misspecified rather than merely heuristic
        (\S\ref{sec:hypothesis}, App.~\ref{app:mean-scale-failure}).
  \item Three corpus-invariant properties of the cosine-similarity signal that
        motivate the detector and explain its zero-shot transferability
        (\S\ref{sec:methodology}, App.~\ref{app:signal}).
  \item A variance-normalized, AR(1)-corrected discrete Laplacian detector
        with a single tail-probability parameter and no corpus-specific
        estimation of $\sigma$ or $\rho$ (\S\ref{sec:laplacian}).
  \item Empirical evaluation across short-document, long-document,
        multilingual, and end-to-end RAG settings: under fixed $k=2.5$,
        \seismos{} outperforms fixed-length, recursive, and production semantic
        chunkers on five BEIR benchmarks and transfers unchanged to a held-out
        corpus; on DAPR, ConTEB, MIRACL, and LongBench it remains competitive
        with strong fixed-length chunking across four encoders and improves
        evidence retrieval and answer faithfulness in RAG
        (\S\ref{sec:experiments}, \S\ref{sec:5-analysis}).
\end{itemize}

With $k=2.5$ fixed across all experiments, \seismos{} achieves the highest performance -- Normalized Discounted Cumulative Gain at 10 (NDCG@10) --
on all five BEIR datasets, exceeding the best-tuned fixed-length chunker by up
to $4.98\%$, the best-tuned recursive chunker by up to $6.21\%$, and both
LangChain and LlamaIndex production semantic chunkers on four of five datasets.
The same $k$ transfers \emph{unchanged} to a fully held-out TREC-COVID corpus on
which no signal analysis or parameter tuning was performed. On long documents
(DAPR, ConTEB) and three typologically distinct languages (MIRACL), \seismos{}
matches or approaches Fixed@480 under the same encoder, with $k$ acting as an
encoder-conditional operating point that is flat within each
encoder--benchmark family (2.5 for BGE and gte-multilingual; 3.0--3.5 for
E5-family encoders on long documents). In end-to-end RAG on LongBench
NarrativeQA, \seismos{} improves chunk-level nDCG@5 by 68--79\% relative and
HHEM faithfulness by $+0.043$ to $+0.098$ over all four baselines.

% ============================================================
%  SECTION 2 — RELATED WORK
% ============================================================
\section{Related Work}
\label{sec:related}
\textbf{Dense retrieval and indexing.}
Modern dense retrieval encodes queries and passages into a shared embedding
space and retrieves by approximate nearest-neighbor
search~\cite{karpukhin2020dense, xiong2021approximate, hofstatter2021tasb,
izacard2022contriever, johnson2019billion}. Sparse, late-interaction, and
reranking methods such as SPLADE, ColBERT, and cross-encoder rerankers improve
matching after the index has been constructed~\cite{formal2022splade,
khattab2020colbert, santhanam2022colbertv2, nogueira2019passage,
zhuang2023rankt5}. LLM-augmented retrievers further synthesize query-time
pseudo-documents to improve recall~\cite{gao2022hyde, shen2024lamer}.
Contextual retrievers inject document context into chunk representations,
through prepended LLM-generated context~\cite{anthropic2024contextual},
context-aware contrastive training (InSeNT)~\cite{conti2025context}, or
embedding-level reranking across passages (EBCAR)~\cite{yuan2026ebcar}. These
methods operate downstream of segmentation: if chunking fails to expose a
coherent evidence unit, the retriever cannot recover it. \seismos{} instead
targets the indexing stage itself and is complementary to these retrieval and
reranking methods.

\textbf{Text segmentation and semantic chunking.}
Classical topic segmentation methods place boundaries using lexical cohesion,
probabilistic topic shifts, or latent document structure
\cite{hearst1997texttiling, utiyama2001statistical, eisenstein2008bayesian,
chen2009global, riedl2012topictiling}. Semantic chunking replaces lexical
features with sentence-embedding similarity, using encoders such as
Sentence-BERT and BGE to form a one-dimensional signal over adjacent
sentences~\cite{reimers2019sentencebert, xiao2023cpack}. Existing breakpoint
methods and production chunkers in LangChain and LlamaIndex typically convert
this signal into boundaries using global thresholds, hand-selected cutoffs, or
corpus-level percentiles~\cite{qu2025semantic, langchain2023semantic,
llamaindex2023semantic}. \seismos{} differs by deriving the boundary rule from the
null hypothesis of no semantic transition: the document mean cancels from the
test statistic, and the relevant normalizer is the document-level variation of
the similarity signal.

\textbf{Adaptive and LLM-based chunking.}
Recent methods use richer model-derived signals for segmentation. LumberChunker
prompts an LLM to identify narrative boundaries~\cite{duarte2024lumberchunker};
Meta-Chunking uses sentence-level perplexity as a semantic uncertainty
signal~\cite{zhao2024metachunking}; Late Chunking delays segmentation until
after long-context encoding~\cite{gunther2024late}; and ChunkRAG filters
retrieved chunks post hoc using an LLM relevance check~\cite{ru2024chunkrag}.
These methods show that adaptive signals can improve chunking or retrieval
quality, but they incur additional inference cost: LumberChunker issues one
LLM call per candidate boundary and Meta-Chunking one LLM forward pass per
sentence. \seismos{} targets a lower-cost
regime: it uses only the sentence encoder already required for indexing and
performs boundary detection with linear-time arithmetic after embedding.

\textbf{Long-document and RAG evaluation.}
DAPR~\cite{wang2024dapr} evaluates passage retrieval inside long
multi-passage documents, ConTEB~\cite{conti2025context} retrieval of chunks
whose meaning depends on document context, MIRACL~\cite{zhang2023miracl}
multilingual retrieval, and LongBench~\cite{bai2024longbench} question
answering over documents of tens of thousands of tokens; RAG generation is
commonly scored with answer overlap and grounding detectors such as
HHEM~\cite{vectara2024hhem}.

\textbf{The cost of fixed-length chunking.}
Several studies show that uniform segmentation can degrade retrieval by
fragmenting coherent evidence or merging unrelated facts.
Chen et al.~\cite{chen2024dense} show that proposition-level indexing
improves Recall@5 over fixed-length chunks, and Shin et
al.~\cite{shin2025multidocfusion} find gains from structure-aware chunking on
long industrial documents. \seismos{} is an encoder-only, document-adaptive,
statistically calibrated alternative to fixed windows
(App.~\ref{app:positioning}).

\section{Methodology}
\label{sec:methodology}
We derive \seismos{} from the null distribution of the adjacent sentence-similarity
signal. The derivation is motivated by three corpus-invariant properties
established in $\S$\ref{app:signal}: (1)~\textbf{bimodal document
structure}, where roughly 18--23\% of documents contain sharp bilateral valleys
marking genuine topic transitions while 34--58\% are semantically flat;
(2)~\textbf{exponential survival decay}, where over 80\% of local minima vanish
under bilateral-prominence thresholds as low as $\tau{=}0.10$, indicating that
most minima are shallow noise; and (3)~\textbf{positive AR(1) autocorrelation},
where Autocorrelation Function at the first lag (lag-1 ACF) ranges from $0.27$ to $0.38$ across corpora, showing that
consecutive similarities are not independent draws. These properties rule out
fixed global thresholds as a reliable boundary rule and motivate the
variance-normalized, autocorrelation-aware detector developed below.

\subsection{Boundary Detection as Hypothesis Testing}
\label{sec:hypothesis}
Let $x_i = \langle \phi(s_i), \phi(s_{i+1}) \rangle$ denote the cosine
similarity between embeddings of consecutive sentences $s_i$ and $s_{i+1}$
under encoder $\phi$. The bilateral prominence of a local minimum at position
$i$ is
\begin{equation}
  P(i) = \min\bigl(x_{i-1} - x_i,\; x_{i+1} - x_i\bigr),
  \label{eq:prominence}
\end{equation}
and a candidate boundary is declared when $P(i) > \tau$. The key question is
how to set $\tau$.

\textbf{Null distribution.}
Under the null hypothesis $H_0$ that no semantic boundary exists at position
$i$, sentences on both sides are drawn from the same local semantic distribution
with mean $\mu$ and variance $\sigma^2$. The slope entering a candidate valley
then satisfies
\begin{equation}
  \mathbb{E}[x_{i-1} - x_i] = 0, \qquad
  \mathrm{Var}(x_{i-1} - x_i) = 2\sigma^2.
  \label{eq:null}
\end{equation}
The document mean $\bar{x}_D$ does not appear in Eq.~\eqref{eq:null}: it
cancels by construction. Therefore, thresholds proportional to $\bar{x}_D$, or
to corpus-level percentiles dominated by inter-document mean variation,
normalize by a statistic that is not the object of the boundary test. A formal
analysis of these failure modes is given in
$\S$\ref{app:mean-scale-failure}.

\textbf{$z$-score criterion.}
Standardizing Eq.~\eqref{eq:null} by the document standard deviation
$\sigma_D$ yields
\begin{equation}
  z = \frac{x_{i-1} - x_i}{\sqrt{2}\,\sigma_D}.
  \label{eq:zscore}
\end{equation}
Thus, the split rule $x_{i-1} - x_i > k\,\sigma_D$ is equivalent to
$z > k/\sqrt{2}$. The parameter $k$ maps to a Gaussian critical value
$z_\alpha = k/\sqrt{2}$ with one-sided false-positive rate
$\Pr(Z > k/\sqrt{2})$, $Z \sim \mathcal{N}(0,1)$. At $k{=}2.5$, this gives
$z_\alpha \approx 1.77$ and a tail probability of approximately 3.8\%. Unlike
mean-scaled thresholds, this criterion is invariant to baseline similarity
level and per-document variance, making $k$ comparable across corpora.

\begin{figure*}[t]
\centering
\includegraphics[width=\textwidth]{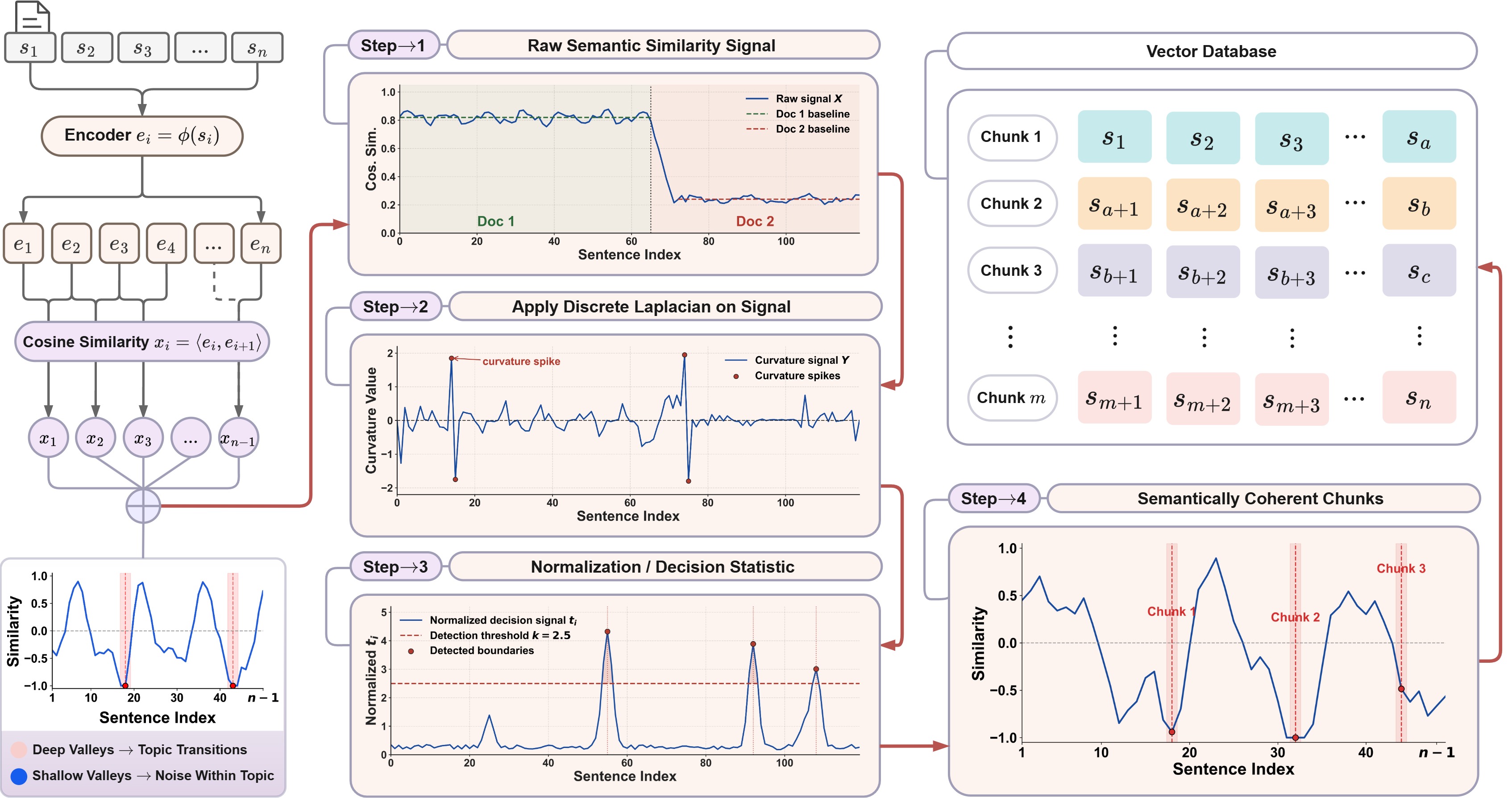}
\caption{\textbf{\seismos{} Pipeline.}
\seismos{} maps an ordered sentence sequence $\{s_1,\ldots,s_n\}$ into sentence
embeddings $e_i=\phi(s_i)$ and forms the adjacent cosine-similarity signal
$x_i=\langle e_i,e_{i+1}\rangle$. The raw signal contains document-specific
semantic baselines, so \seismos{} applies the discrete Laplacian
$D_i=x_{i+1}-2x_i+x_{i-1}$ to emphasize local curvature induced by semantic
transitions. The curvature signal is normalized into a decision statistic
$t_i$, and boundaries are declared when $t_i>k$. The selected boundaries split
the document into semantically coherent chunks, which are indexed in a vector
database for downstream retrieval.}
\label{fig:seismos-pipeline}
\end{figure*}

\subsection{$z$-Score Detector}
\label{sec:seismos}
The first \seismos{} detector follows directly from Eq.~\eqref{eq:null}. Given the
similarity signal $X = \{x_1,\ldots,x_{n-1}\}$, a boundary is declared at
interior position $i \in \{2,\ldots,n-2\}$ if both incoming and outgoing slopes
exceed the document-normalized threshold:
\begin{equation}
  \text{split at } i
  \;\Longleftrightarrow\;
  \frac{x_{i-1} - x_i}{\sigma_D} > k
  \;\;\wedge\;\;
  \frac{x_{i+1} - x_i}{\sigma_D} > k.
  \label{eq:split_rule}
\end{equation}
This bilateral condition prevents one-sided fluctuations from being treated as
topic boundaries. Pseudocode is given in Algorithm~\ref{alg:seismos}
($\S$\ref{app:algorithms}).

\textbf{Stability gate.}
On near-flat documents, $\sigma_D \to 0$ and Eq.~\eqref{eq:split_rule} can
amplify small numerical fluctuations into spurious splits. We therefore add a
structural safeguard: if $\sigma_D < \varepsilon$, the document is returned
unsplit. The value $\varepsilon{=}0.04$ is not tuned by cross-validation; it
corresponds to the empirical flat tail of the $\sigma_D$ distribution across
the corpora analyzed in $\S$\ref{app:signal}. 
%Sensitivity sweeps over $\varepsilon \in \{0.02,0.04,0.06,0.08\}$ yield NDCG@10 variation below $0.0005$ on every development dataset, despite a fourfold change in the fraction of gated documents.

\textbf{Independence assumption.}
The split rule in Eq.~\eqref{eq:split_rule} assumes that consecutive similarity
values $x_{i-1}$ and $x_i$ are independent, so that
$\mathrm{Var}(x_{i-1}-x_i) = 2\sigma^2$ (Eq.~\eqref{eq:null}). Empirically,
the signal exhibits lag-1 autocorrelation $\rho \in [0.27, 0.38]$ across all
corpora, violating this assumption and making the $z$-score criterion
approximately 24\% conservative at $\rho{=}0.35$.
$\S$\ref{sec:laplacian} corrects this exactly without estimating $\rho$.

\subsection{AR(1) Correction: The Discrete Laplacian}
\label{sec:laplacian}
The $z$-score detector assumes consecutive similarities are independent.
Empirically, they are not: lag-1 ACF ranges from $0.27$ to $0.38$ across
corpora ($\S$\ref{app:signal}). We therefore derive a curvature-based
statistic whose variance is exact under an AR(1) null model.

\textbf{Slope variance under AR(1).}
For an AR(1) process with coefficient $\rho$,
\begin{equation}
  \mathrm{Var}(x_{i-1} - x_i) = 2\sigma^2(1-\rho).
  \label{eq:slope_var_ar1}
\end{equation}
At $\rho{=}0.35$, this equals $1.3\sigma^2$ rather than $2\sigma^2$, so the
independence-based $z$-score detector overestimates the slope variance and is
therefore conservative. A calibrated detector should account for the local
autocorrelation structure of the similarity signal.

\textbf{Discrete Laplacian.}
Define the second difference at each interior position:
\begin{equation}
  D_i = x_{i+1} - 2x_i + x_{i-1}, \qquad i=2,\ldots,n-2.
  \label{eq:laplacian}
\end{equation}
At a semantic valley, $x_i$ lies below both neighbors, so $D_i>0$, with larger
values corresponding to deeper valleys. Expanding $\mathrm{Var}(D_i)$ as a
linear combination of three AR(1) variables and substituting
$\mathrm{Cov}(x_{i+\ell},x_i)=\rho^{|\ell|}\sigma^2$ gives
\begin{equation}
  \mathrm{Var}(D_i) = \sigma^2\bigl(6 - 8\rho + 2\rho^2\bigr).
  \label{eq:var_laplacian}
\end{equation}
This variance is exact under AR(1) and does not assume independence.

\textbf{Self-normalizing estimator.}
The sample standard deviation
\begin{equation}
  \hat{s}_D = \mathrm{std}(D_2,D_3,\ldots,D_{n-2})
  \label{eq:sd_estimator}
\end{equation}
estimates the scale of the second-difference process, absorbing both the signal
variance $\sigma^2$ and the autocorrelation coefficient $\rho$. Thus, neither
$\sigma$ nor $\rho$ needs to be estimated separately.

\textbf{Test statistic.}
The normalized curvature statistic is
\begin{equation}
  t_i = \frac{D_i}{\hat{s}_D},
  \label{eq:ti}
\end{equation}
where $D_i > 0$ at valleys by definition of Eq.~\eqref{eq:laplacian}.
Under the null, $\mathbb{E}[D_i] = 0$ and $t_i$ is approximately
$\mathcal{N}(0,1)$; the approximation arises because $\hat{s}_D$ is
estimated from $n-3$ values, so the exact null distribution is $t$ with
$n-4$ degrees of freedom, which is well approximated by the Normal at the
operating threshold $k{=}2.5$. A boundary is declared if $t_i > k$, which
for the Laplacian corresponds to a one-sided false-positive rate of
$\Pr(Z > 2.5) \approx 0.6\%$ under the null ,  stricter than the
per-slope rate of 3.8\% in the bilateral $z$-score rule, reflecting the
Laplacian's single unified criterion.

\textbf{Properties.}
The Laplacian formulation has four advantages over the bilateral $z$-score
rule in Eq.~\eqref{eq:split_rule}. First, curvature subsumes both slopes:
\[
  D_i = (x_{i-1}-x_i) + (x_{i+1}-x_i),
\]
so the detector can capture asymmetric valleys that the bilateral conjunction
may reject. Second, the normalizer $\hat{s}_D$ reflects the AR(1)-aware scale
$\sigma^2(6-8\rho+2\rho^2)$ from Eq.~\eqref{eq:var_laplacian} without
separately estimating $\rho$. Third, the detector uses a single inequality
$t_i>k$ rather than two slope constraints. Fourth, near-flat documents are self-gating: as $\sigma_D \to 0$, all
$x_i \to \mu$, so $D_i \to 0$ linearly in $\sigma_D$ (since $D_i$ is a
linear combination of the $x_i$), and $\hat{s}_D \to 0$ at the same rate.
The ratio $t_i = D_i/\hat{s}_D$ therefore remains bounded and oscillates
near zero, never consistently exceeding $k$. No explicit stability gate is
required; the only structural constraint is $n \geq 5$ to ensure
$\hat{s}_D$ is estimated from at least three values.
Two further properties matter for long documents. Because $D_i$ measures
curvature rather than a single-step drop, any concave region of the signal
contributes to it, including broad troughs spread over several sentences; and
because $\hat{s}_D$ rescales by the document's own curvature scale, a gradual
transition in a low-variance document can yield the same $t_i$ as a sharp
transition in a high-variance one. Finally, boundaries are placed only between
sentences, so no chunk splits a sentence; in our long-document runs all
methods additionally share a 480-token chunk budget (\S\ref{sec:experiments}),
and oversized chunks arise only from single source sentences longer than the
budget (App.~\ref{app:chunk_geometry}).

\textbf{Empirical convergence.}
At $k{=}2.5$, the Laplacian and $z$-score detectors yield NDCG@10 within
$0.001$--$0.003$ of each other on all five corpora. Empirically,
$\hat{s}_D \approx 2.0\,\sigma_D$, so the Laplacian's effective threshold is
approximately $5.0\,\sigma_D$, roughly twice the bilateral-prominence
rule, which explains why both detectors select similar boundary sets despite
operating on different statistics. Table~\ref{tab:derivation_arc} summarizes
the derivation arc.

\begin{table}[t]
\centering
\setlength{\tabcolsep}{6pt}
\bandrules
\caption{Derivation arc. Each step introduces one statistical correction over
its predecessor; flaws follow from the null distribution in
$\S$\ref{sec:hypothesis}.}
\label{tab:derivation_arc}
\begin{tabularx}{\columnwidth}{c l >{\raggedright\arraybackslash\hsize=0.7\hsize}X >{\raggedright\arraybackslash\hsize=1.3\hsize}X}
\toprule
\rowcolor{hdrgray}
\textbf{\#} & \textbf{Threshold} & \textbf{Normalizer basis} & \textbf{Flaw / achievement} \\
\midrule
1
  & $\alpha \cdot \bar{x}_D$
  & Document mean $\bar{x}_D$
  & $\bar{x}_D$ cancels in the null (Eq.~\ref{eq:null}); statistically
    misspecified \\[3pt]
2
  & $k \cdot \sigma_D$ (slope)
  & Document std $\sigma_D$
  & Correct normalizer; assumes independence; conservative under positive
    autocorrelation \\[3pt]
\midrule
\rowcolor{seistint}
3
  & $k \cdot \hat{s}_D$ (Laplacian)
  & $\mathrm{std}(D)$, self-normalized
  & AR(1)-aware variance (Eq.~\ref{eq:var_laplacian}); single test; no separate
    estimation of $\sigma$ or $\rho$ \\
\bottomrule
\end{tabularx}
\end{table}

\section{Experiments}
\label{sec:experiments}
We organize the evaluation around four questions:\textit{
\textbf{(Q1)}~Does \seismos{} outperform fixed-length, recursive, and production semantic
chunkers under one fixed parameter? \textbf{(Q2)}~Does the detector transfer to a
held-out corpus, to long documents, to other languages, and to other encoders?
\textbf{(Q3)}~Do retrieval differences translate into downstream RAG evidence and
answer quality? \textbf{(Q4)}~Are the design
decisions, variance normalization, AR(1)-aware curvature normalization, and the
choice of $k$, empirically justified?}
\\
\textbf{Benchmarks.}
\emph{Short documents:} five BEIR datasets~\cite{thakur2021beir}, SciFact,
NFCorpus, FiQA, ArguAna, and TREC-COVID. SciFact, NFCorpus, FiQA, and ArguAna
serve as development corpora for analyzing signal structure and selecting
$k{=}2.5$; TREC-COVID is held out from all parameter selection and
configuration choices. They were chosen for comparability with prior semantic
chunking work~\cite{qu2025semantic} and domain diversity
(App.~\ref{app:datasets}); their median length is 6--10 sentences.
\emph{Long documents:} four DAPR subsets~\cite{wang2024dapr} (MS~MARCO, Natural
Questions, ConditionalQA, Genomics; 500 sampled queries each) and three ConTEB
subsets~\cite{conti2025context} (NarrativeQA, ESG, Geography).
\emph{Multilingual:} MIRACL~\cite{zhang2023miracl} Japanese, German, and Arabic
(200 queries per language). \emph{End-to-end RAG:} LongBench
NarrativeQA~\cite{bai2024longbench}, 100 QA pairs from 20 documents of
7{,}471--67{,}562 tokens (mean ${\approx}27$k); details in App.~\ref{app:setup}.
\\
\textbf{Encoder, indexing, and metric.}
BEIR experiments use \texttt{BGE-base-en-v1.5}~\cite{xiao2023cpack} as the
sentence encoder for all methods; long-document experiments additionally use
E5-base-v2~\cite{wang2022e5} and GTE-base~\cite{li2023gte}, and MIRACL uses
gte-multilingual~\cite{zhang2024mgte}. On long-document and multilingual
benchmarks the primary baseline is Fixed@480, a fixed 480-token chunker under the
same encoder, and retrieval is scored at the chunk (passage) level with each
benchmark's official metrics. On BEIR, documents are sentence-tokenized with Natural Language Toolkit (NLTK)~\cite{bird2009natural},
embedded sentence-by-sentence, chunked by the method under evaluation, and
indexed with Facebook AI Similarity Search (FAISS)~\cite{johnson2019billion} under inner-product similarity.
Each document is scored by its maximum chunk score. We evaluate against the
official BEIR query sets at NDCG@10 -- the
primary metric; Mean Reciprocal Rank at 10 (MRR@10) and Recall@10 are reported in
$\S$\ref{app:main_results}.
\\
\textbf{\seismos{} Configuration.}
For the $z$-score detector (Algorithm~\ref{alg:seismos}), we fix $k{=}2.5$ and
$\varepsilon{=}0.04$. For the Laplacian detector
(Algorithm~\ref{alg:laplacian}), we fix $k{=}2.5$ with a five-sentence minimum
and a degenerate-scale safeguard. No dataset-specific tuning is applied: the
same configuration is used on every corpus, including held-out TREC-COVID.
\\
\textbf{Baselines.}
We compare against three baseline categories. \textit{Heuristic chunkers:}
\textbf{Fixed} and \textbf{Recursive} chunking are swept over
$\{256,512,768,1024\}$ character lengths with 10\% overlap, and we report the
best per-dataset configuration. \textit{Production semantic chunkers:}
\texttt{LangChain SemanticChunker}~\cite{langchain2023semantic} is evaluated
with its strongest thresholding mode per dataset, and \texttt{LlamaIndex
SemanticSplitter}~\cite{llamaindex2023semantic} uses a one-sentence buffer and
95th-percentile breakpoint.
\\
\textbf{Internal
ablation baselines:} \textbf{Primitive} uses a rolling-window local mean
(window size 5), and \textbf{Adaptive Prominence} uses a fixed universal
mean-scaled threshold $\alpha{=}0.05$. For external context, we also include
BEIR-reported numbers for sparse, dense, late-interaction, and LLM-augmented
retrievers on the same benchmark. These reference retrievers are not chunking
baselines and are not directly comparable to the chunking methods under our
fixed encoder/indexing setup. We exclude LLM-based segmenters such as
LumberChunker~\cite{duarte2024lumberchunker} and
Meta-Chunking~\cite{zhao2024metachunking} from the head-to-head comparison, as
they need a generative forward pass per document ($\S$\ref{sec:discussion}).
\\
\textbf{RAG pipeline.}
For end-to-end evaluation only the chunker varies. A single E5-base-v2 encoder
produces sentence embeddings for chunking, chunk embeddings for indexing, and
query embeddings; chunks are indexed in FAISS \texttt{IndexFlatIP}, the top-5
chunks are retrieved, and Qwen2.5-7B-Instruct~\cite{qwen2024qwen25} generates
answers with greedy decoding and one fixed prompt. All five chunkers share a
480-token chunk budget, and \seismos{} uses $k{=}2.5$. We report QA F1,
HHEM-2.1 faithfulness~\cite{vectara2024hhem}, chunk-level evidence metrics, and
a three-annotator human evaluation (App.~\ref{app:rag_setup},
App.~\ref{app:human_eval}).

\begin{table*}[t]
\centering
\bandrules[1.06]
\setlength{\tabcolsep}{7.5pt}
\caption{Zero-shot retrieval (NDCG@10, \%) on five BEIR datasets~\cite{thakur2021beir}. Rows are shaded by method family; \underline{underline} marks the best result within a family and \textbf{bold} the best overall. $\dagger$ = held-out corpus.}
\label{tab:best_comparison}
\begin{tabular}{l *{5}{S[table-format=2.2]}}
\toprule
\rowcolor{hdrgray}
{\textbf{Method}} & {\textbf{ArguAna}} & {\textbf{FiQA}} & {\textbf{NFCorpus}} & {\textbf{SciFact}} & {\textbf{TREC-COVID}$^\dagger$} \\
\midrule
\multicolumn{6}{l}{\textit{Sparse Retrieval}} \\
\rowcolor{famsparse}
{BM25~\cite{robertson2009bm25}} & 31.50 & 23.60 & 32.50 & 66.50 & 65.60 \\
\rowcolor{famsparse}
{SPLADE v2~\cite{formal2022splade}} & 47.90 & 33.60 & 33.40 & 69.30 & 71.00 \\
\rowcolor{famsparse}
{SPLADE++~\cite{formal2022splade}} & 51.80 & {\underline{34.90}} & 34.50 & {\underline{71.00}} & 72.50 \\
\rowcolor{famsparse}
{SPLADE++ v2~\cite{formal2022splade}} & {\underline{52.50}} & 34.80 & {\underline{34.80}} & {\underline{71.00}} & {\underline{72.70}} \\
\midrule
\multicolumn{6}{l}{\textit{Dense Retrieval}} \\
\rowcolor{famdense}
{DPR~\cite{karpukhin2020dense}} & 17.50 & 11.20 & 18.90 & 31.80 & 33.20 \\
\rowcolor{famdense}
{ANCE~\cite{xiong2021approximate}} & 41.50 & 29.50 & 23.70 & 50.70 & 65.40 \\
\rowcolor{famdense}
{TAS-B~\cite{hofstatter2021tasb}} & 42.90 & 30.00 & 31.90 & 64.30 & 48.10 \\
\rowcolor{famdense}
{Contriever~\cite{izacard2022contriever}} & 44.60 & 32.90 & 32.80 & 67.70 & 59.60 \\
\rowcolor{famdense}
{mContriever~\cite{izacard2022contriever}} & 41.30 & {\underline{36.70}} & {\underline{34.40}} & {\underline{69.20}} & {\underline{70.10}} \\
\rowcolor{famdense}
{Gen-Q~\cite{ma2021zeroshot}} & {\underline{49.30}} & 30.80 & 31.90 & 64.40 & 61.90 \\
\midrule
\multicolumn{6}{l}{\textit{Late Interaction}} \\
\rowcolor{famlate}
{ColBERT~\cite{khattab2020colbert}} & 23.30 & 31.70 & 30.50 & 67.10 & 67.70 \\
\rowcolor{famlate}
{ColBERTv2~\cite{santhanam2022colbertv2}} & {\underline{46.30}} & {\underline{35.60}} & {\underline{33.80}} & {\underline{69.30}} & {\underline{73.80}} \\
\midrule
\multicolumn{6}{l}{\textit{LLM-Augmented Retrieval}} \\
\rowcolor{famllm}
{HyDE~\cite{gao2022hyde}} & {\underline{46.60}} & {\underline{27.30}} & {--} & 69.10 & 59.30 \\
\rowcolor{famllm}
{LameR~\cite{shen2024lamer}} & 40.20 & 25.80 & {--} & {\underline{73.50}} & {\textbf{\underline{75.80}}} \\
\midrule
\multicolumn{6}{l}{\textit{Production Semantic Chunkers}} \\
\rowcolor{famprod}
{LangChain~\cite{langchain2023semantic}} & {\underline{63.62}} & {\underline{39.18}} & 36.78 & {\underline{73.57}} & {\underline{66.90}} \\
\rowcolor{famprod}
{LlamaIndex~\cite{llamaindex2023semantic}} & 56.85 & 35.68 & {\underline{37.05}} & 72.53 & 66.24 \\
\midrule
\multicolumn{6}{l}{\textit{Heuristic Chunking}} \\
\rowcolor{famheur}
{Recursive (best)} & 59.91 & {\underline{39.35}} & {\underline{37.33}} & {\underline{74.42}} & {\underline{70.00}} \\
\rowcolor{famheur}
{Fixed (best)} & {\underline{60.62}} & 39.04 & 36.36 & 74.22 & 69.81 \\
\midrule
\multicolumn{6}{l}{\textit{\seismos{} (ours)}} \\
\rowcolor{seistint}
{\seismos{} ($\alpha$-Prom.)} & 60.63 & 37.80 & 37.03 & 74.47 & 70.11 \\
\rowcolor{seistint}
{\seismos{} (Z-Score)} & 63.53 & 39.23 & {\textbf{\underline{37.63}}} & 74.52 & {\underline{71.40}} \\
\rowcolor{seistint}
{\seismos{} (Laplacian)} & {\textbf{\underline{63.63}}} & {\textbf{\underline{39.50}}} & {\textbf{\underline{37.63}}} & {\textbf{\underline{74.55}}} & 71.35 \\
\bottomrule
\end{tabular}
\end{table*}

\section{Findings and Analysis} \label{sec:5-analysis}
\subsection{Overall Results on BEIR (Q1)}
\label{sec:main_results}
\textbf{Comparison with SOTA.}
Table~\ref{tab:best_comparison} reports zero-shot NDCG@10 for all 21 methods across five BEIR datasets, including held-out TREC-COVID. Each column represents an independent benchmark and should be read column-by-column. Across reference retrievers, production semantic chunkers, heuristic chunkers, and \seismos{} variants, \seismos{} (Laplacian) under the fixed configuration $k{=}2.5$ achieves the best result among all evaluated chunking methods on every dataset. The observed gains over {DPR~\cite{karpukhin2020dense}} and {ANCE~\cite{xiong2021approximate}} primarily reflect weaknesses of the underlying retrievers rather than chunking quality itself; therefore, the most meaningful comparisons are against LangChain, LlamaIndex, and heuristic chunking baselines.

\textbf{Comparison with chunking baselines.}
Against the strongest non-\seismos{} chunkers, the Laplacian detector improves
NDCG@10 by up to $+4.98\%$ over the best fixed-length configuration,
$+6.21\%$ over the best recursive configuration, and $+11.93\%$ over
LlamaIndex, all on ArguAna. It also exceeds LangChain on all four development
datasets, with the largest development gain on NFCorpus. On TREC-COVID,
\seismos{} (Laplacian) achieves NDCG@10 of $71.35$, exceeding the best fixed
($69.81$), best recursive ($70.00$), LangChain ($66.90$), and LlamaIndex
($66.24$) chunkers.

\subsection{Transfer: Held-Out, Long-Document, and Multilingual (Q2)}
\label{sec:transfer}
\textbf{Held-out corpus.}
The TREC-COVID column of Table~\ref{tab:best_comparison} is not
used to select $k$, $\varepsilon$, the detector form, or any configuration
choice. The same $k{=}2.5$ selected on four development corpora, spanning
scientific claims, financial QA, biomedical text, and argumentation, transfers
unchanged to epidemiological literature and achieves the best chunking result.
This supports the claim that \seismos{} is driven by document-level signal
structure rather than corpus-specific calibration.

\begin{table}[t]
\centering
\small
\bandrules
\caption{Long-document (DAPR, ConTEB) and multilingual (MIRACL) retrieval,
nDCG@10 (\%), against Fixed@480 under the same encoder. DAPR and ConTEB use
E5-base-v2 with $k{=}3.0$; MIRACL uses gte-multilingual with $k{=}2.5$.
\textbf{Bold} = better of the two chunkers; $\Delta$ = \seismos{} $-$ Fixed@480,
shaded \swatch{gaingreen}{gain} or \swatch{lossred}{loss}.
NQ = Natural Questions; CondQA = ConditionalQA; NarrQA = NarrativeQA;
JA/DE/AR = Japanese/German/Arabic.}
\label{tab:transfer}
\setlength{\tabcolsep}{3.3pt}
\begin{tabular}{l
  S[table-format=2.1] S[table-format=2.1] S[table-format=2.1] S[table-format=2.1]
  S[table-format=2.1] S[table-format=2.1] S[table-format=2.1]
  S[table-format=2.1] S[table-format=2.1] S[table-format=2.1]}
\toprule
\rowcolor{hdrgray}
& \multicolumn{4}{c}{\textbf{DAPR}}
& \multicolumn{3}{c}{\textbf{ConTEB}}
& \multicolumn{3}{c}{\textbf{MIRACL}} \\
\cmidrule(lr){2-5}\cmidrule(lr){6-8}\cmidrule(lr){9-11}
\rowcolor{hdrgray}
{\textbf{Chunker}}
  & {MS MARCO} & {NQ} & {CondQA} & {Genomics}
  & {NarrQA} & {ESG} & {Geography}
  & {JA} & {DE} & {AR} \\
\midrule
{Fixed@480}
  & 67.1 & \textbf{48.1} & \textbf{27.9} & \textbf{43.2}
  & \textbf{82.2} & \textbf{46.1} & 93.6
  & 75.2 & 48.4 & 74.3 \\
\rowcolor{seistint}
{\seismos{}}
  & \textbf{68.1} & 47.1 & 26.9 & 42.9
  & \textbf{82.2} & 44.6 & \textbf{93.7}
  & \textbf{75.6} & \textbf{49.3} & \textbf{74.4} \\
\midrule
{$\Delta$}
  & \gain{{$+1.0$}} & \loss{{$-1.0$}} & \loss{{$-1.0$}} & \loss{{$-0.3$}}
  & {$\phantom{+}0.0$} & \loss{{$-1.5$}} & \gain{{$+0.1$}}
  & \gain{{$+0.4$}} & \gain{{$+0.8$}} & \gain{{$+0.1$}} \\
\bottomrule
\end{tabular}
\end{table}

\begin{table}[t]
\centering
\small
\bandrules
\caption{End-to-end RAG on LongBench NarrativeQA (E5-base-v2, FAISS top-5,
Qwen2.5-7B-Instruct); only the chunker varies. Human = mean correctness over
three annotators on 21 items (App.~\ref{app:human_eval}); nDCG, Recall, and
Precision are chunk-level at 5. \textbf{Bold} = best per column.}
\label{tab:rag}
\setlength{\tabcolsep}{5pt}
\begin{tabular}{l
  S[table-format=1.3] S[table-format=1.3] S[table-format=1.3]
  S[table-format=1.3] S[table-format=1.2] S[table-format=1.3]
  S[table-format=1.4]}
\toprule
\rowcolor{hdrgray}
& \multicolumn{3}{c}{\textbf{Answer}}
& \multicolumn{3}{c}{\textbf{Retrieved evidence}}
& {\textbf{Cost}} \\
\cmidrule(lr){2-4}\cmidrule(lr){5-7}\cmidrule(lr){8-8}
\rowcolor{hdrgray}
{\textbf{Chunker}}
  & {QA F1} & {HHEM} & {Human}
  & {nDCG} & {Recall} & {Precision}
  & {s/doc} \\
\midrule
{Fixed@480}           & 0.108 & 0.589 & 0.381 & 0.113 & 0.16 & 0.052 & \textbf{0.0004} \\
{Recursive}           & 0.111 & 0.603 & 0.333 & 0.113 & 0.15 & 0.060 & 0.436 \\
{LangChain Semantic}  & 0.105 & 0.632 & 0.429 & 0.106 & 0.14 & 0.046 & 2.036 \\
{LlamaIndex Semantic} & 0.111 & 0.644 & 0.333 & 0.108 & 0.14 & 0.052 & 3.105 \\
\rowcolor{seistint}
{\seismos{}}
  & \textbf{0.113} & \textbf{0.687} & \textbf{0.952}
  & \textbf{0.190} & \textbf{0.20} & \textbf{0.085} & 0.133 \\
\bottomrule
\end{tabular}
\end{table}

\textbf{Long documents and other encoders.}
Table~\ref{tab:transfer} compares \seismos{} with Fixed@480 under the
same encoder on documents of hundreds to thousands of tokens. The picture is one
of competitiveness rather than consistent superiority: \seismos{} improves on
DAPR MS~MARCO ($+1.0$) and matches Fixed@480 on ConTEB NarrativeQA and
Geography, but trails it by 0.3--1.5 points on DAPR Natural Questions,
ConditionalQA, Genomics, and ConTEB ESG. Across three encoders on ConTEB
(BGE, E5, GTE; App.~\ref{app:conteb}), \seismos{} is within 0.7 nDCG@10 of
Fixed@480 on 7 of 9 encoder--dataset pairs and ties or beats it on 5 of 9.
E5 with \seismos{} reaches 93.7 on ConTEB Geography, above every published
ConTEB baseline (App.~\ref{app:conteb}), but Fixed@480 with the same encoder
reaches 93.6, so this level reflects the encoder rather than the chunker.

\textbf{Multilingual transfer.}
On MIRACL, the operating point $k{=}2.5$ is applied without language-specific
calibration with the gte-multilingual encoder. \seismos{} matches or exceeds
Fixed@480 in all three languages, with the largest gain on German
($+0.83$ nDCG@10) and near-ties on Japanese and Arabic. Chunk geometry closely
tracks Fixed@480 (App.~\ref{app:miracl}), so the differences come from boundary
placement rather than chunk size.

\subsection{Downstream RAG (Q3)}
\label{sec:rag}
Table~\ref{tab:rag} reports end-to-end RAG on LongBench
NarrativeQA. Automatic QA F1 differs little across chunkers ($0.105$--$0.113$),
which is expected for abstractive NarrativeQA answers scored by token overlap.
The gaps are larger on measures of evidence and grounding: \seismos{} reaches
chunk nDCG@5 of $0.190$ versus $0.106$--$0.113$ for the baselines (68--79\%
relative), the highest chunk Recall@5 and evidence precision, and HHEM
faithfulness $+0.043$ to $+0.098$ above every baseline. A three-annotator human
evaluation on 21 items shows the same ordering ($0.952$ vs.\
$0.333$--$0.429$ correctness), with all paired tests rejecting at $p{<}0.005$; given the
small sample, we treat it as corroborating rather than as a precise effect
estimate (App.~\ref{app:human_eval}). Production semantic chunkers leave at least one chunk under 20 tokens in
94 of 100 document instances (mean minimum
6--7 tokens), versus 11 of 100 for \seismos{} (App.~\ref{app:chunk_geometry}),
which offers one explanation for their lower faithfulness. Preprocessing costs
0.133\,s per document for \seismos{}, 15--23$\times$ less than LangChain and
LlamaIndex.

\subsection{Phase Progression: From Heuristics to Statistical Detection (Q4)}
\label{sec:phase_progression}
\begin{table}[t]
\centering
\small
\bandrules
\setlength{\tabcolsep}{10pt}
\caption{Phase progression from heuristic to statistically grounded chunking,
NDCG@10 (\%). Each phase introduces one correction over its predecessor.
Variance normalization (Phase 2 $\rightarrow$ Phase 3) is the first step that
improves all four datasets (dev set) simultaneously under one fixed operating
rule.}
\label{tab:phase_progression}
\begin{tabular}{l
  S[table-format=2.2] S[table-format=2.2]
  S[table-format=2.2] S[table-format=2.2]}
\toprule
\rowcolor{hdrgray}
{\textbf{Phase}}
  & {\textbf{ArguAna}} & {\textbf{FiQA}}
  & {\textbf{NFCorpus}} & {\textbf{SciFact}} \\
\midrule
{1. Primitive (rolling mean)}
  & 49.27 & 29.29 & 36.75 & 70.44 \\
{2. Adaptive Prominence (best)}
  & 60.63 & 37.80 & 37.03 & 74.47 \\
\rowcolor{seistint}
{3. \seismos{} $z$-Score ($k{=}2.5$, fixed)}
  & 63.53 & 39.23 & {\textbf{37.63}} & 74.52 \\
\rowcolor{seistint}
{4. \seismos{} Laplacian ($k{=}2.5$, fixed)}
  & \textbf{63.63} & \textbf{39.50} & \textbf{37.63} & \textbf{74.55} \\
\midrule
{$\Delta$ (Phase 4 $-$ Phase 1)}
  & \gain{{$+14.36$}}
  & \gain{{$+10.21$}}
  & \gain{{$+0.88$}}
  & \gain{{$+4.11$}} \\
\bottomrule
\end{tabular}
\end{table}

The empirical progression from heuristic to statistically grounded chunking
mirrors the derivation arc of $\S$\ref{sec:methodology}. Table~\ref{tab:phase_progression}
summarizes the four phases.
\\
\textbf{Phase 1 $\rightarrow$ Phase 2: Mean-scaled adaptation helps but does not fully generalize.}
Adaptive Prominence with a fixed universal $\alpha{=}0.05$ improves over
Primitive chunking on three of four development datasets, confirming that
signal-adaptive thresholding is stronger than a rolling local-mean heuristic.
However, $\S$\ref{app:alpha} shows that the best $\alpha$ varies
substantially across corpora: values that benefit SciFact and FiQA can degrade
NFCorpus, whose curve peaks at a much smaller threshold. This is the empirical
form of the misspecification analyzed in
$\S$\ref{app:mean-scale-failure}: $\bar{x}_D$ and $\sigma_D$ are weakly,
and in some corpora negatively, correlated, so no single mean-scaled threshold
gives a consistent decision rule.
\\
\textbf{Phase 2 $\rightarrow$ Phase 3: Variance normalization resolves the conflict.}
Switching the normalizer from $\bar{x}_D$ to $\sigma_D$, the $z$-score
detector's central correction, improves all four development datasets
simultaneously: FiQA gains $+1.43$ NDCG points, ArguAna $+2.90$, NFCorpus
$+0.60$, and SciFact $+0.05$ over the fixed universal mean-scaled baseline.
With the threshold in document-standard-deviation units, one operating point
transfers across domains.
\\
\textbf{Phase 3 $\rightarrow$ Phase 4: AR(1)-aware curvature normalization tightens the detector.}
The Laplacian detector matches the $z$-score detector to within
$0.001$--$0.003$ NDCG@10 on all five corpora (Table~\ref{tab:seismos_combined_delta}).
The gain is small on short BEIR documents; its value is methodological: an
AR(1)-aware variance (Eq.~\ref{eq:var_laplacian}) and a single curvature
statistic replace the two-slope rule of Eq.~\ref{eq:split_rule}, without
estimating $\sigma$ or $\rho$ and with the same fixed operating parameter.

\subsection{Sensitivity Analyses (Q4)}
\label{sec:ablations}
\textbf{Sensitivity to $k$.}
We sweep $k \in \{0.50,0.75,1.00,1.25,1.50,2.00,2.50,3.00,3.50,4.00,5.00\}$
across all four development datasets with $\varepsilon{=}0.04$ fixed
(Table~\ref{tab:k_sensitivity}, $\S$\ref{app:k_sensitivity}). $k{=}2.5$ is the
smallest value at which \seismos{} exceeds Primitive on all four development
datasets (at $k{=}2.0$, NFCorpus remains slightly below), and the region above it
is flat, while $k{<}2.0$ admits noise splits on flat documents. $k{=}2.5$
corresponds to a one-sided null tail probability of about $3.8\%$.
\\
\textbf{Operating point across encoders and document regimes.}
The preferred $k$ is encoder-conditional rather than universal. It is $2.5$ for
BGE on BEIR and for gte-multilingual on MIRACL; for E5-base-v2 the BEIR plateau
spans $2.5$--$3.5$, and on long documents (DAPR, ConTEB) the plateau for E5, BGE,
and GTE shifts to $3.0$--$3.5$. Within each encoder--benchmark family the region
is flat, so $k$ is selected once per encoder family rather than per corpus
(App.~\ref{app:k_encoder}).
\\
\textbf{Sensitivity to the stability gate $\varepsilon$.}
We sweep $\varepsilon \in \{0.02,0.04,0.06,0.08\}$ on all four development
datasets. NDCG@10 variation is below $0.0005$ on every corpus, despite the
fraction of gated documents varying fourfold across the sweep. The detector is
therefore insensitive to $\varepsilon$ within the empirical flat-document tail.
\\
\textbf{AR(1) model validation.}
Per document, the empirical ratio $\hat{s}_D/\sigma_D\in[1.93,2.17]$ is stable
across four domains and implies $\rho\in[0.17,0.31]$, the same
positive-autocorrelation regime as the measured lag-1 ACF ($0.27$--$0.38$),
consistent with the AR(1) prediction $\sqrt{6-8\rho+2\rho^2}$
(Eq.~\ref{eq:var_laplacian}; Table~\ref{tab:ar1_validation}, App.~\ref{app:acf}).
\\
\textbf{Qualitative analysis.}
\label{sec:qual}
On SciFact, ArguAna, and NFCorpus, \seismos{} places boundaries at genuine
discourse transitions, preserving argumentative blocks and treatment stages and
suppressing spurious fixed-length splits ($\S$\ref{app:qualitative}).

% ============================================================
%  SECTION 6 — DISCUSSION
% ============================================================
\section{Discussion}
\label{sec:discussion}
\textbf{Computational class.}
\seismos{} requires one encoder pass per sentence, shared with indexing, followed by only $O(n)$ arithmetic. On LongBench documents (mean ${\approx}27$k tokens), its total preprocessing is 0.133\,s per document, of which the boundary detector itself takes 0.0025\,s, versus 2.036\,s for LangChain and 3.105\,s for LlamaIndex (App.~\ref{app:cost}). LLM-based approaches such as Meta-Chunking~\cite{zhao2024metachunking} and LumberChunker~\cite{duarte2024lumberchunker} require a generative forward pass per sentence or per candidate boundary, placing them in a substantially higher computational regime; a matched quality comparison under our pipeline is left to future work.
\\
\textbf{Generalization scope.}
The signal properties in Appendix~\ref{app:signal} were characterized on BEIR corpora with median lengths of 6--10 sentences. Our long-document and multilingual results show that the detector transfers to documents of hundreds to tens of thousands of tokens, to four encoders, and to three typologically distinct languages without per-corpus tuning, but they support competitiveness with strong fixed-length chunking rather than uniform superiority, and the preferred $k$ shifts by about one plateau step across encoder families and document regimes (\S\ref{sec:ablations}). The detector uses adjacent-sentence similarity only and does not model hierarchical document structure.
\\
\textbf{Limitations.}
\seismos{} operates at sentence granularity and depends on sentence tokenizer quality. Bullet-heavy text, tables, code, and badly segmented documents were not evaluated and may violate the assumptions of Appendix~\ref{app:signal}. The human evaluation covers 21 items, and the method is query-agnostic; long-range dependencies and query-aware chunking are left to future work.

\section{Conclusion}
\label{sec:conclusion}
We derived \seismos{} from the null hypothesis of cosine similarity signals under AR(1) autocorrelation, identifying $\sigma_D$ as the correct normalizer and the normalized discrete Laplacian as the exact test statistic, with a single parameter $k$ that maps to a significance level. On five BEIR datasets with TREC-COVID held out, \seismos{} (Laplacian) gives the best chunking result on every dataset at $k{=}2.5$, by up to $4.98\%$ and $6.21\%$ over the best fixed-length and recursive chunkers, without any LLM call. Beyond BEIR, it stays competitive with fixed-length chunking on long-document and multilingual retrieval across four encoders, and in end-to-end RAG it retrieves better-ranked evidence and yields more faithful answers at a fraction of the cost of production chunkers.

\bibliographystyle{plain}
\bibliography{custom}

\appendix
% Shared table style for the appendix: gray header band, SEISMOS tint,
% rules flush with the colored rows, and a small caption-to-table gap.
\definecolor{hdrgray}{HTML}{E6E8EB}
\definecolor{seistint}{HTML}{EBF3FB}
\captionsetup[table]{skip=6pt}
\AtBeginEnvironment{table}{%
  \setlength{\aboverulesep}{0pt}%
  \setlength{\belowrulesep}{0pt}%
  \renewcommand{\arraystretch}{1.15}}

\clearpage
\begin{center}
{\Large\bf Appendix}\\[3mm]
{\large\bf Table of Content}
\end{center}
\vspace{1em}
\startcontents[sections]
\printcontents[sections]{l}{1}{\setcounter{tocdepth}{3}}

\clearpage
\newpage

% ============================================================
%  APPENDIX A — ALGORITHMS
% ============================================================

\section{Algorithm Pseudocode}
\label{app:algorithms}

This appendix presents the complete pseudocode for both \seismos{} detectors.
Algorithm~\ref{alg:seismos} implements the z-score bilateral prominence detector
of $\S$\ref{sec:seismos}; Algorithm~\ref{alg:laplacian} implements the
theoretically complete discrete Laplacian detector of $\S$\ref{sec:laplacian}.
Both accept a sentence list and an encoder as inputs, compute the cosine
similarity sequence in a single forward pass, and return a list of text chunks.
The shared hyperparameter is $k{=}2.5$, fixed across all experiments without
dataset-specific tuning.

\textbf{Complexity.} Both algorithms are $O(n)$ in the number of sentences
after the encoder pass, which dominates. The similarity computation, boundary
detection, and segmentation steps are all linear scans.

\textbf{Relationship between the two algorithms.}
Algorithm~\ref{alg:seismos} is the practical implementation, guarded by the
stability gate $\varepsilon$ for Type~A documents. Algorithm~\ref{alg:laplacian}
is theoretically complete: flat documents self-identify through the ratio
$-D_i/\hat{s}_D$ remaining bounded, and it corrects for AR(1) autocorrelation
exactly. Empirically, both produce results within 0.001--0.003 NDCG@10 of each
other (Table~\ref{tab:seismos_combined_delta}).

\begin{algorithm}[h]
\caption{\seismos{} — Z-Score Bilateral Prominence}
\label{alg:seismos}
\begin{algorithmic}[1]
\small
\Require Sentences $S{=}\{s_1,\ldots,s_n\}$, encoder $\phi$,
         threshold $k{=}2.5$, gate $\varepsilon{=}0.04$
\Ensure  Chunks $\mathcal{C}$
\State $X \gets \bigl\{\langle\phi(s_i),\phi(s_{i+1})\rangle
       \mid i\in\{1,\ldots,n{-}1\}\bigr\}$ \Comment{one encoder pass}
\State $\sigma_D \gets \mathrm{std}(X)$
\If{$\sigma_D < \varepsilon$}
    \Return $[\mathrm{join}(S)]$ \Comment{Type~A: return unsplit}
\EndIf
\State $\mathcal{B} \gets \varnothing$
\For{$i \in \{2,\ldots,n{-}2\}$}
    \If{$(x_{i-1}-x_i)/\sigma_D > k$
        \textbf{ and } $(x_{i+1}-x_i)/\sigma_D > k$}
        \State $\mathcal{B} \gets \mathcal{B}\cup\{i\}$
    \EndIf
\EndFor
\State $\mathcal{C}\gets[\,]$,\quad $\mathit{curr}\gets[s_1]$
\For{$i\in\{1,\ldots,n{-}1\}$}
    \If{$i\in\mathcal{B}$}
        \State $\mathcal{C}.\mathrm{append}(\mathrm{join}(\mathit{curr}))$,\quad
               $\mathit{curr}\gets[s_{i+1}]$
    \Else
        \State $\mathit{curr}.\mathrm{append}(s_{i+1})$
    \EndIf
\EndFor
\State $\mathcal{C}.\mathrm{append}(\mathrm{join}(\mathit{curr}))$
\Return $\mathcal{C}$
\end{algorithmic}
\end{algorithm}

\begin{algorithm}[h]
\caption{\seismos{} — Discrete Laplacian Chunking}
\label{alg:laplacian}
\begin{algorithmic}[1]
\small
\Require Sentences $S{=}\{s_1,\ldots,s_n\}$, encoder $\phi$, threshold $k{=}2.5$
\Ensure  Chunks $\mathcal{C}$
\If{$n < 5$}
    \Return $[\mathrm{join}(S)]$ \Comment{too few sentences to estimate $\hat{s}_D$}
\EndIf
\State $X \gets \bigl\{\langle\phi(s_i),\phi(s_{i+1})\rangle
       \mid i\in\{1,\ldots,n{-}1\}\bigr\}$ \Comment{one encoder pass}
\State $D_i \gets x_{i+1} - 2x_i + x_{i-1}$ for $i\in\{2,\ldots,n{-}2\}$
       \Comment{discrete Laplacian}
\State $\hat{s}_D \gets \mathrm{std}(\{D_2,\ldots,D_{n-2}\})$
       \Comment{absorbs $\sigma$ and $\rho$}
\State $\mathcal{B} \gets \{\,i \mid D_i/\hat{s}_D > k,\;
       i\in\{2,\ldots,n{-}2\}\,\}$
       \hfill\Comment{$\hat{s}_D{=}0 \Rightarrow \mathcal{B}{=}\varnothing$}
\State $\mathcal{C}\gets[\,]$,\quad $\mathit{curr}\gets[s_1]$
\For{$i\in\{1,\ldots,n{-}1\}$}
    \If{$i\in\mathcal{B}$}
        \State $\mathcal{C}.\mathrm{append}(\mathrm{join}(\mathit{curr}))$,\quad
               $\mathit{curr}\gets[s_{i+1}]$
    \Else
        \State $\mathit{curr}.\mathrm{append}(s_{i+1})$
    \EndIf
\EndFor
\State $\mathcal{C}.\mathrm{append}(\mathrm{join}(\mathit{curr}))$
\Return $\mathcal{C}$
\end{algorithmic}
\end{algorithm}

% ============================================================
%  APPENDIX B — SIGNAL ANALYSIS
% ============================================================

\section{Signal Analysis}
\label{app:signal}

\begin{figure}[!htbp]
  \centering
  \includegraphics[width=\textwidth]{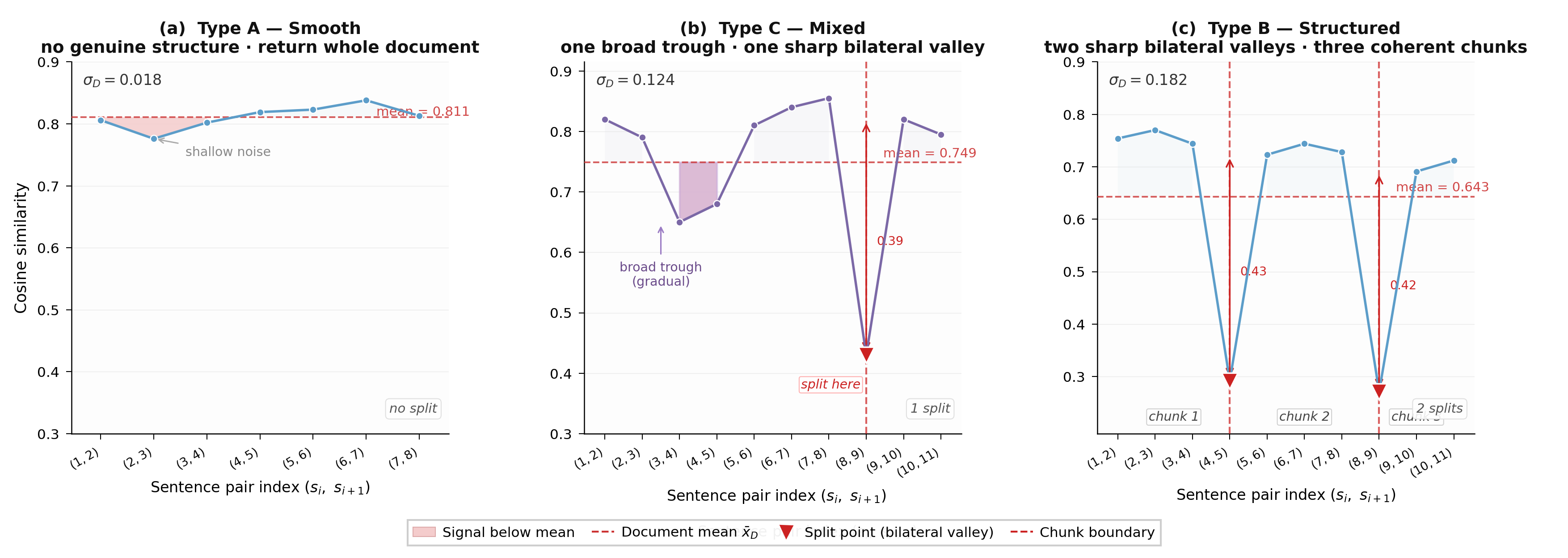}
  
  \caption{
  The cosine similarity signal $x_i = \cos(e_i, e_{i+1})$ computed between consecutive sentence embeddings across three document types, illustrated using real SciFact documents. Each point on the x-axis represents a consecutive sentence pair $(s_i, s_{i+1})$; the y-axis shows their cosine similarity. Pink regions mark where the signal falls below the document mean $\bar{x}_D$ (red dashed line). (a) Type A, Smooth ($\bar{x}_D = 0.811$, $\sigma_D = 0.018$): the signal oscillates tightly around a high mean with no prominent valleys. Every dip is shallow noise. (b) Type C, Mixed ($\bar{x}_D = 0.749$, $\sigma_D = 0.124$): a broad gradual trough spanning positions 1--4 falls below the mean but lacks bilateral sharpness, the slopes on both sides are too gradual to pass the significance threshold and it is ignored. (c) Type B, Structured ($\bar{x}_D = 0.643$, $\sigma_D = 0.182$): two deep bilateral valleys at positions 3 and 7, each with prominent drops on both sides, produce two splits and three coherent retrievable chunks. The contrast between panels illustrates why the threshold must be relative to the document's own signal statistics: the same absolute similarity value means something different in each panel.
  }
  \label{fig:motivation}
\end{figure}

The detector design in $\S$\ref{sec:methodology} rests on three empirical
properties of the cosine similarity sequence. This appendix characterizes those
properties systematically across five BEIR corpora before the chunking method
is introduced. The key empirical claim is that these properties are stable
across domains,  if they were domain artifacts, $k{=}2.5$ calibrated on four
development datasets would not transfer to TREC-COVID. For each corpus,
documents are sentence-tokenized, embedded using
BGE-base-en-v1.5~\cite{xiao2023cpack}, and the cosine similarity between
consecutive embeddings is computed, yielding a signal
$X{=}\{x_1,\ldots,x_{n-1}\}$ per document.

\subsection{Document Length}
\label{app:length}

\begin{figure}[!htbp]
\centering
\includegraphics[width=\textwidth]{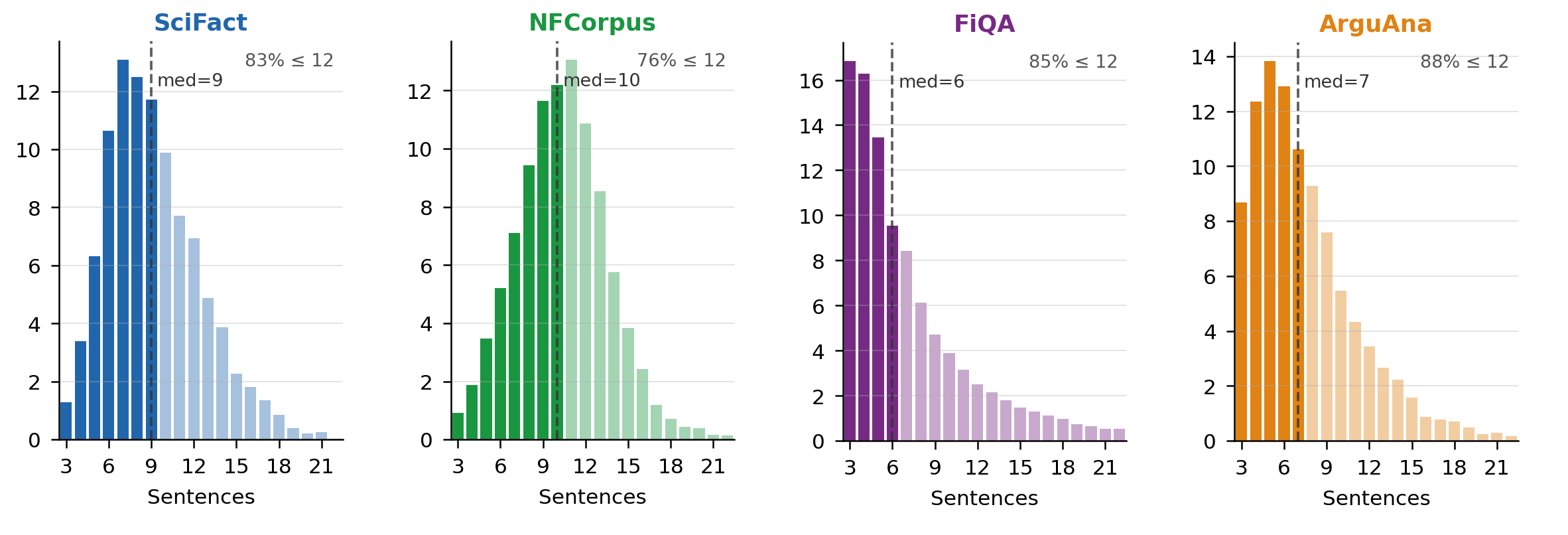}
\caption{Document length distributions (sentences) across all five BEIR
corpora. More than 75\% of documents contain at most 12 sentences, establishing
short documents as the dominant operating regime and ruling out methods that
require long sequential context.}
\label{fig:length_distributions}
\end{figure}

\textbf{What the figure shows.}
Figure~\ref{fig:length_distributions} shows the distribution of document
lengths in sentences. The median lies between 6 and 10 sentences in every
dataset, and more than 75\% of documents contain at most 12 sentences, 
the similarity signal has at most 11 observations for the majority of documents.

\textbf{Design implication.}
Any method requiring long sequential context will be unreliable on most
documents. \seismos{} produces stable decisions from 5--11 consecutive similarity
measurements, with minimum-length and stability gates handling edge cases.

\subsection{Bimodal Document Structure}
\label{app:bimodal}

\textbf{Three document populations.}
Table~\ref{tab:document_types} quantifies the distribution of document
types across all corpora.
\textbf{Type~A (Smooth, 34--58\%).} No sharp bilateral valleys; single coherent
topic; any segmentation is artificial fragmentation.
\textbf{Type~B (Structured, 18--23\%).} Repeated sharp bilateral minima marking
genuine transitions. The 18--23\% prevalence is stable across all five domains.
\textbf{Type~C (Mixed, 23--47\%).} Both sharp and shallow minima; requires
adaptive boundary decisions.

\begin{table}[!htbp]
\centering
\small
\setlength{\tabcolsep}{6pt}
\caption{Document structural distribution. Type~B prevalence is stable at
18--23\% across all domains, supporting the corpus-invariant detector design.}
\label{tab:document_types}
\begin{tabular}{l
  S[table-format=6.0] S[table-format=2.1]
  S[table-format=2.1] S[table-format=2.1]
  S[table-format=2.0]}
\toprule
\rowcolor{hdrgray}
{\textbf{Corpus}} & {\textbf{Size}}
  & {\textbf{A (\%)}} & {\textbf{B (\%)}} & {\textbf{C (\%)}}
  & {\textbf{Med.\ sen.}} \\
\midrule
{SciFact}  & 5183  & 44.9 & 18.1 & 37.1 & 9  \\
{NFCorpus} & 3633  & 33.6 & 19.4 & 47.0 & 10 \\
{FiQA}     & 57638 & 57.7 & 18.9 & 23.4 & 6  \\
{ArguAna}  & 8674  & 52.2 & 22.7 & 25.1 & 7  \\
\bottomrule
\end{tabular}
\end{table}

\textbf{Design implication.}
Fixed-length strategies are blind to document type. The similarity signal encodes
the Type~A/B/C distinction; fixed character counts do not.

\subsection{Exponential Survival Decay of Local Minima}
\label{app:survival}

\begin{figure}[!htbp]
\centering
\includegraphics[width=0.5\columnwidth]{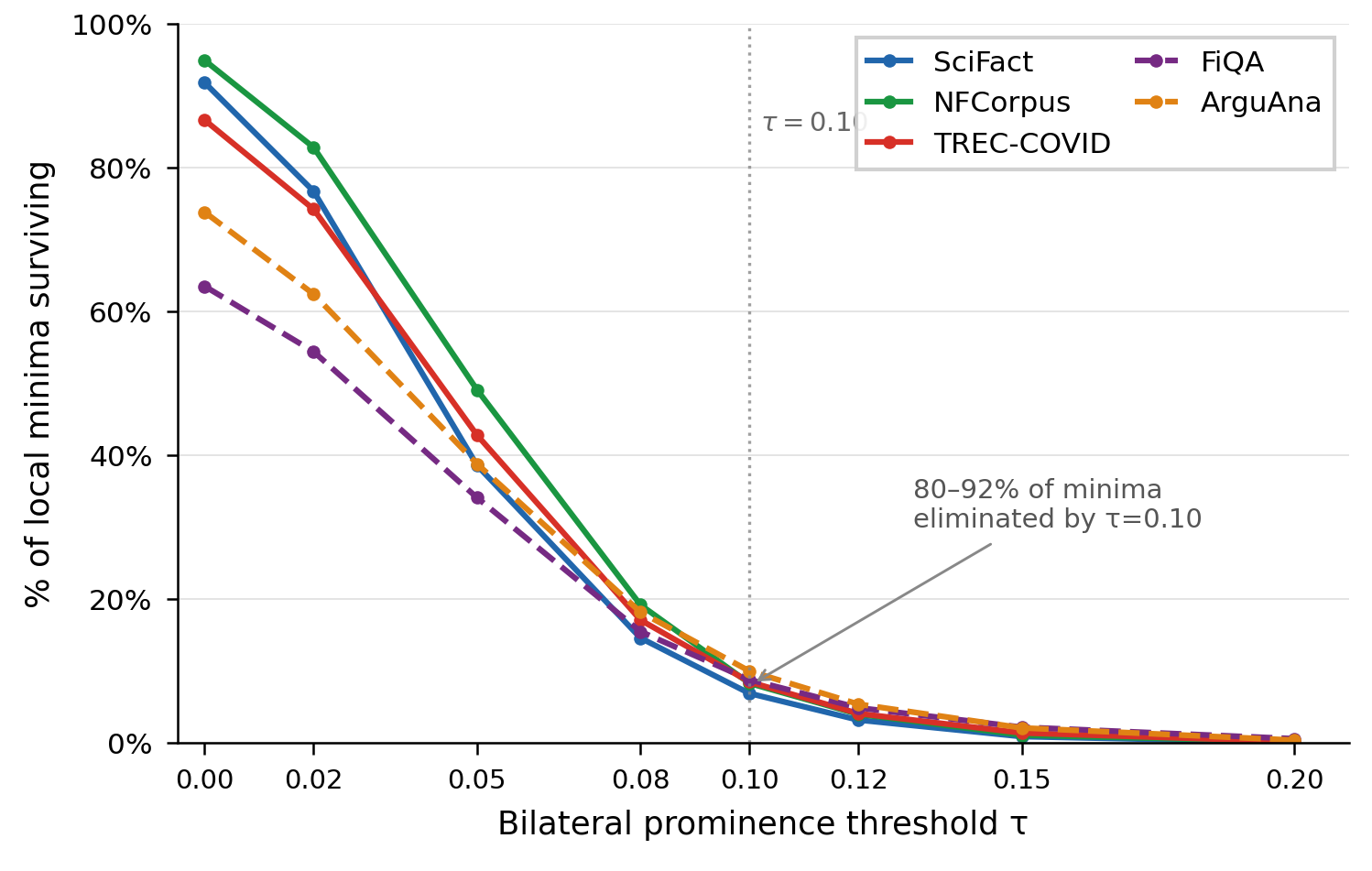}
\caption{Fraction of local minima surviving as $\tau$ increases. Rapid
exponential decay is consistent across five domains: 80--87\% of minima
disappear by $\tau{=}0.10$. No single absolute $\tau$ can simultaneously filter
noise in low-variance documents and retain boundaries in high-variance documents,
motivating the document-normalized criterion of $\S$\ref{sec:hypothesis}.}
\label{fig:tau_survival}
\end{figure}

\textbf{What the figure shows.}
Figure~\ref{fig:tau_survival} shows the fraction of local minima surviving as
the bilateral prominence threshold $\tau$ increases. By $\tau{=}0.10$, 80--87\%
of minima are eliminated across all five corpora.

\textbf{Design implication.}
Document-normalized thresholding is necessary: no absolute $\tau$ simultaneously
satisfies both low-variance and high-variance documents.

\subsection{AR(1) Autocorrelation Structure}
\label{app:acf}

\begin{figure}[!htbp]
\centering
\includegraphics[width=0.5\columnwidth]{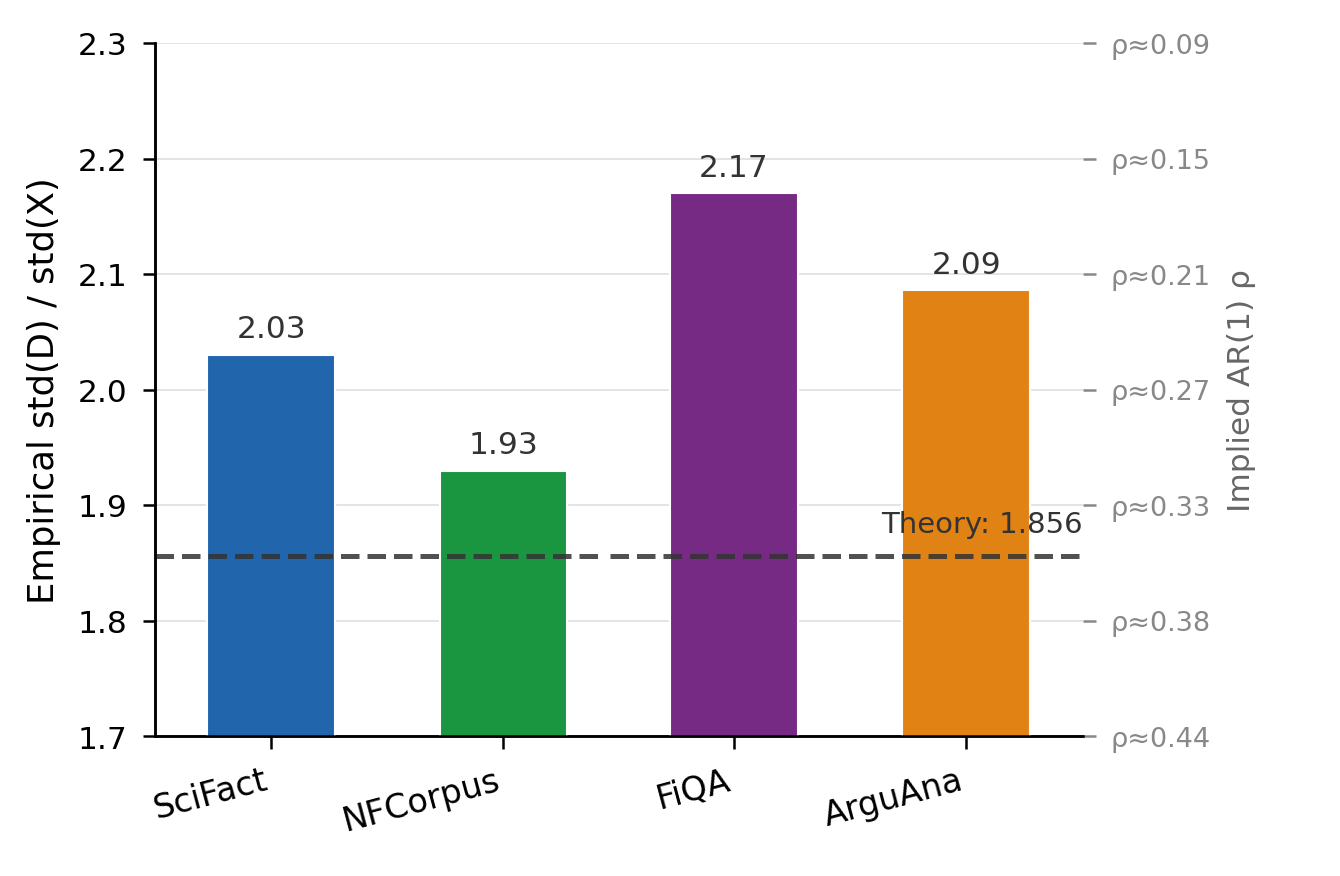}
\caption{Empirical factor $\hat{s}_D/\sigma_D$ (circles) vs.\ AR(1) theoretical
prediction (dashed, $\rho{=}0.35$). Consistency across domains validates the
AR(1) model.}
\label{fig:empirical_acf_comparison}
\end{figure}

\textbf{What the table and figure show.}
Table~\ref{tab:ar1_validation} and Figure~\ref{fig:empirical_acf_comparison}
report lag-1 ACF averaged per corpus. The ACF is consistently 0.27--0.38:
consecutive similarities are positively dependent. The key quantitative finding
is that $\hat{s}_D/\sigma_D \in [1.93, 2.17]$, consistent with the AR(1)
prediction $\sqrt{6-8\rho+2\rho^2}$.

\begin{table}[H]
\centering
\small
\setlength{\tabcolsep}{6pt}
\caption{AR(1) model validation. Empirical $\hat{r}=\hat{s}_D/\sigma_D$ is
measured per document; the AR(1) prediction is
$\sqrt{6-8\rho+2\rho^2}$ using the measured lag-1 ACF. The empirical ratio is
stable across four domains ($\text{range}=0.24$), supporting an
autocorrelated similarity-signal model; implied $\rho$ values lie in the same
positive-autocorrelation regime as the measured ACF.}
\label{tab:ar1_validation}
\begin{tabular}{l
  S[table-format=1.3] S[table-format=1.3]
  S[table-format=1.3] S[table-format=1.3]}
\toprule
\rowcolor{hdrgray}
{\textbf{Corpus}}
  & {\textbf{Lag-1 ACF}}
  & {\textbf{AR(1) pred.} $\hat{r}$}
  & {\textbf{Empirical} $\hat{r}$}
  & {\textbf{Implied} $\rho$} \\
\midrule
{SciFact}  & 0.379 & 1.804 & 2.030 & 0.251 \\
{NFCorpus} & 0.274 & 1.989 & 1.930 & 0.308 \\
{FiQA}     & 0.293 & 1.957 & 2.170 & 0.168 \\
{ArguAna}  & 0.270 & 1.996 & 2.086 & 0.218 \\
\midrule
{Mean}     & 0.318 & 1.937 & 2.059 & 0.236 \\
\bottomrule
\end{tabular}
\end{table}

% \begin{table}[!htbp]
% \centering
% \small
% \setlength{\tabcolsep}{0pt}
% \caption{AR(1) model validation. $\hat{r} = \hat{s}_D/\sigma_D$ measured
% directly per document. Under AR(1), its expectation equals
% $\sqrt{6-8\rho+2\rho^2}$ (Theoretical). Implied $\rho$ inverted from
% Eq.~\eqref{eq:var_laplacian}. Overlapping ranges validate the model.}
% \label{tab:ar1_validation}
% \begin{tabular*}{\columnwidth}{@{\extracolsep{\fill}} l
%   S[table-format=1.3] S[table-format=1.3]
%   S[table-format=1.3] S[table-format=1.3]
% @{}}
% \toprule
% {\textbf{Corpus}}
%   & {\textbf{Lag-1 ACF}}
%   & {\textbf{Theoretical} $\hat{r}$}
%   & {\textbf{Empirical} $\hat{r}$}
%   & {\textbf{Implied} $\rho$} \\
% \midrule
% {SciFact}       & 0.379 & 1.856 & 2.030 & 0.251 \\
% {NFCorpus}      & 0.274 & 1.989 & 1.930 & 0.308 \\
% {FiQA}          & 0.293 & 1.957 & 2.170 & 0.168 \\
% {ArguAna}       & 0.270 & 1.996 & 2.086 & 0.218 \\
% \midrule
% {\textbf{Mean}} & 0.318 & 1.932 & 2.059 & 0.236 \\
% \bottomrule
% \end{tabular*}
% \end{table}

\textbf{Design implication.}
Under AR(1) with $\rho{=}0.35$, the slope variance is 35\% smaller than the
independence assumption. A detector ignoring autocorrelation is systematically
overconservative. The Laplacian corrects this exactly via
Eq.~\eqref{eq:var_laplacian} without estimating $\rho$.

\subsection{Trough Depth Distribution}
\label{app:trough}

\begin{figure}[!htbp]
\centering
\includegraphics[width=0.9\columnwidth]{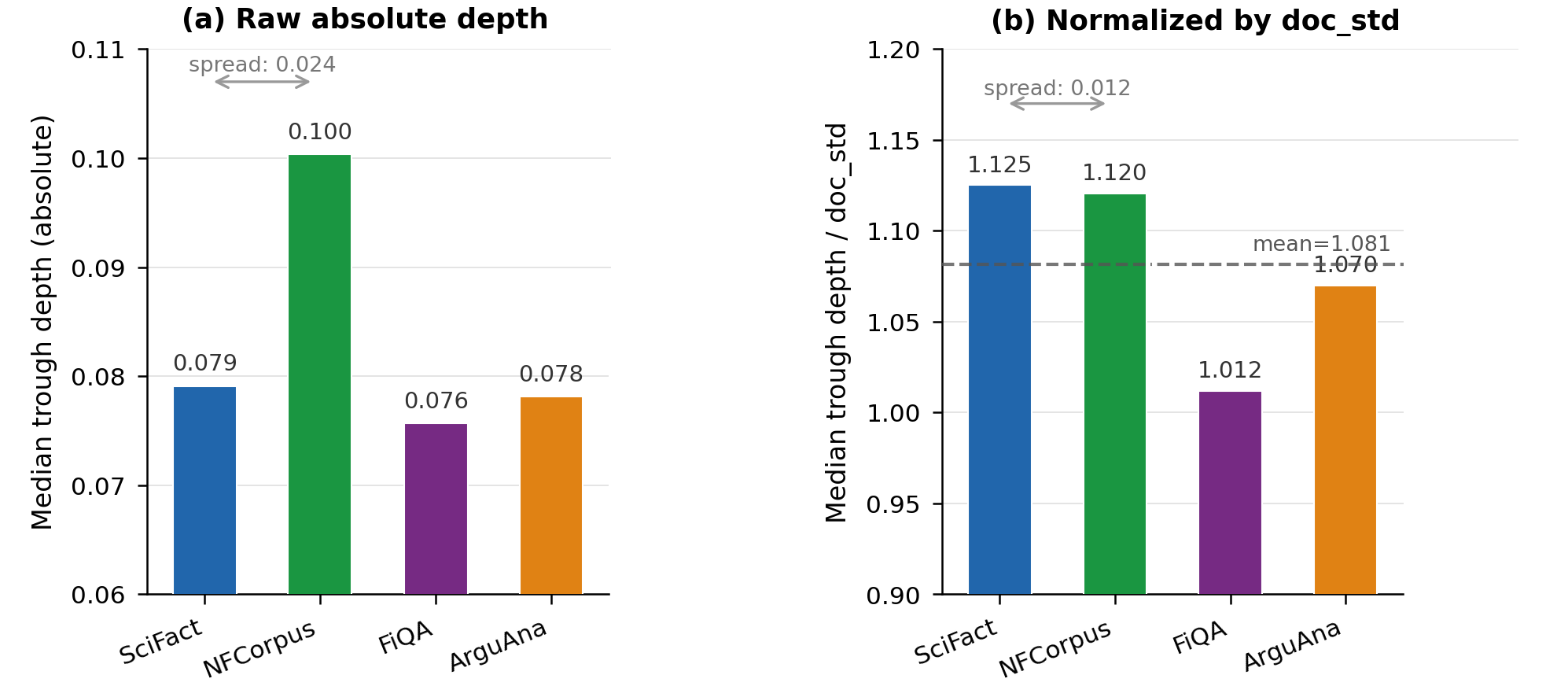}
\caption{Trough depth distributions in document-normalized $z$-score units.
Near-identical distributions across five diverse corpora provide direct empirical
support for $z$-score normalization: valleys of a given $z$-score carry the same
statistical significance regardless of corpus.}
\label{fig:trough_depth}
\end{figure}

\textbf{What the figure shows.}
Figure~\ref{fig:trough_depth} shows local minimum depths in document-normalized
$z$-score units. Despite global means ranging from 0.581 to 0.711, the
normalized distributions are nearly superimposable across all five corpora.

\textbf{Design implication.}
A fixed threshold $k$ on the $z$-scored criterion corresponds to a consistent
false-positive rate across corpora, which is why $k{=}2.5$ transfers without
retuning.

\subsection{Summary Statistics}
\label{app:signal_stats}

Table~\ref{tab:signal_stats} collects all signal statistics. Global means vary
substantially (0.581--0.711), confirming that any absolute threshold would need
per-corpus recalibration; the normalized properties,  Type~B prevalence and
lag-1 ACF,  do not, confirming that the $\sigma_D$-normalized criterion is
portable.

\begin{table}[!htbp]
\centering
\small
\setlength{\tabcolsep}{6pt}
\caption{Signal statistics across all five BEIR corpora. The stability of
Type~B prevalence (18--23\%) and Lag-1 ACF (0.27--0.38) across five diverse
domains is the primary empirical finding supporting the corpus-invariant design.}
\label{tab:signal_stats}
\begin{tabular}{l
  S[table-format=1.3] S[table-format=1.3] S[table-format=1.3]
  S[table-format=2.1] S[table-format=2.1] S[table-format=2.1]
  S[table-format=1.3]}
\toprule
\rowcolor{hdrgray}
{\textbf{Corpus}}
  & {\textbf{Global mean}} & {\textbf{Std}} & {\textbf{Lag-1 ACF}}
  & {\textbf{A (\%)}} & {\textbf{B (\%)}} & {\textbf{C (\%)}}
  & {\textbf{Med.\ depth}} \\
\midrule
{SciFact}    & 0.711 & 0.073 & 0.379 & 44.9 & 18.1 & 37.1 & 0.079 \\
{NFCorpus}   & 0.684 & 0.091 & 0.274 & 33.6 & 19.4 & 47.0 & 0.100 \\
{FiQA}       & 0.581 & 0.072 & 0.293 & 57.7 & 18.9 & 23.4 & 0.076 \\
{ArguAna}    & 0.603 & 0.073 & 0.270 & 52.2 & 22.7 & 25.1 & 0.078 \\
\bottomrule
\end{tabular}
\end{table}

% ============================================================
%  APPENDIX C — WHY MEAN-SCALED THRESHOLDS FAIL
% ============================================================

\section{Why Mean-Scaled Thresholds Fail}
\label{app:mean-scale-failure}

A natural first attempt at a document-adaptive threshold scales by the document
mean:
\begin{equation}
  \tau = \alpha\,\bar{x}_D.
  \label{eq:mean_threshold}
\end{equation}
Empirically, $\alpha{=}0.05$ outperforms a no-split baseline across all corpora.

\textbf{Structural limitation.}
Eq.~\eqref{eq:mean_threshold} assumes $\bar{x}_D \propto \sigma_D$. In SciFact,
$\mathrm{corr}(\bar{x}_D, \sigma_D) = -0.44$: higher-mean documents have
\emph{lower} variance. In FiQA, the correlation is $+0.01$. No single $\alpha$
generalizes: NFCorpus requires $\alpha{=}0.02$, FiQA requires $\alpha{=}0.14$
(Table~\ref{tab:alpha_sensitivity}).

\textbf{Reparameterization.}
Let $\mathrm{CV} = \sigma_D / \bar{x}_D$. In $z$-score units:
\begin{equation}
  k_{\mathrm{eff}} = \frac{\alpha}{\mathrm{CV}} = \frac{\alpha\,\bar{x}_D}{\sigma_D}.
  \label{eq:keff}
\end{equation}
Three of four datasets concentrate near $k_{\mathrm{eff}} \approx 1.0$--$1.15$
at their optimal $\alpha$; NFCorpus concentrates near $k_{\mathrm{eff}}
\approx 0.15$,  a factor-of-seven gap that no single $\alpha$ bridges.

\textbf{Theoretical incompatibility.}
The null distribution in $\S$\ref{sec:hypothesis} shows that $\bar{x}_D$
cancels by construction (Eqs.~\eqref{eq:null}).
It cannot appear in any valid test statistic. Mean-scaled thresholding is not
merely suboptimal,  it is statistically incompatible with the boundary hypothesis.

% ============================================================
%  APPENDIX D — EXPERIMENTAL SETUP DETAILS
% ============================================================

\section{Experimental Setup Details}
\label{app:setup}

\subsection{Datasets, Selection Rationale, and Statistics}
\label{app:datasets}

\textbf{Why these benchmarks.}
The five BEIR datasets were selected for three reasons: (i)~direct
comparability with prior semantic chunking work, which reports on these
collections~\cite{qu2025semantic}; (ii)~domain diversity across scientific
claims (SciFact), biomedical text (NFCorpus), financial QA (FiQA),
argumentation (ArguAna), and epidemiological literature (TREC-COVID); and
(iii)~an established evaluation protocol (qrels, encoder configurations,
retrieval procedure) that isolates the chunking variable. Their documents are
short (median 6--10 sentences; App.~\ref{app:length}), so they do not test
continuous long documents. We therefore add DAPR~\cite{wang2024dapr}, which
evaluates passage retrieval inside long multi-passage documents and includes
MS~MARCO documents and Natural Questions; ConTEB~\cite{conti2025context},
which evaluates retrieval of chunks whose meaning depends on surrounding
document context across narrative, ESG-report, and geographic text;
MIRACL~\cite{zhang2023miracl}, for typologically distinct languages; and
LongBench NarrativeQA~\cite{bai2024longbench}, for end-to-end RAG over
documents of tens of thousands of tokens. Table~\ref{tab:benchmarks}
summarizes the evaluation suite.

\begin{table}[!htbp]
\centering
\footnotesize
\caption{Evaluation suite. Doc.\ length gives typical document size.}
\label{tab:benchmarks}
\renewcommand{\arraystretch}{1.25}
\begin{tabularx}{\textwidth}{l
  >{\raggedright\arraybackslash}X
  >{\raggedright\arraybackslash}p{1.9cm}
  >{\raggedright\arraybackslash}p{2.7cm}
  >{\raggedright\arraybackslash}p{2.6cm}}
\toprule
\rowcolor{hdrgray}
\textbf{Benchmark} & \textbf{Subsets} & \textbf{Queries} & \textbf{Doc.\ length} & \textbf{Encoder(s)} \\
\midrule
BEIR & SciFact, NFCorpus, FiQA, ArguAna, TREC-COVID$^\dagger$ & official test sets & 6--10 sentences (median) & BGE; E5 (App.~\ref{app:k_encoder}) \\
DAPR & MS MARCO, Natural Questions, ConditionalQA, Genomics & 500 sampled / subset & hundreds--thousands of tokens & E5 \\
ConTEB & NarrativeQA, ESG, Geography & full & long, context-dependent chunks & BGE, E5, GTE \\
MIRACL & Japanese, German, Arabic (dev) & 200 / language & 22--67 sentences (mean) & gte-multilingual \\
LongBench & NarrativeQA (test) & 100 QA, 20 docs & 7{,}471--67{,}562 tokens & E5 \\
\bottomrule
\multicolumn{5}{@{}l}{\footnotesize $^\dagger$ Held out from all parameter selection.}
\end{tabularx}
\end{table}

\textbf{Subsampling.} Because of computational constraints, DAPR is evaluated
on 500 randomly sampled queries per subset under the official retrieval
protocol and metrics, so these results assess generalization to long-document
retrieval rather than replace the full benchmark. For MIRACL, each language
uses an independently constructed 30{,}000-article retrieval pool that retains
every relevant document of the 200 sampled queries (Table~\ref{tab:miracl_corpus}).
ConTEB subsets are evaluated in full. LongBench uses a deterministic subsample
(seed 42) of 20 documents with five questions each.

\subsection{Encoders and Configuration}
\label{app:encoders}

We use BGE-base-en-v1.5~\cite{xiao2023cpack}, E5-base-v2~\cite{wang2022e5}
(with the standard \texttt{query:}/\texttt{passage:} prefixes),
GTE-base~\cite{li2023gte}, and gte-multilingual~\cite{zhang2024mgte}. In
every experiment the same encoder produces the sentence embeddings used by the
detector, the chunk embeddings used for indexing, and the query embeddings.
Long-document and multilingual experiments compare \seismos{} with Fixed@480,
a fixed-length chunker with a 480-token budget under the same encoder, and
score retrieval at the chunk (passage) level with each benchmark's official
relevance labels. The operating point is $k{=}3.0$ for DAPR and ConTEB and
$k{=}2.5$ for MIRACL and LongBench; full $k$ sweeps are in
App.~\ref{app:k_encoder}.

\subsection{End-to-End RAG Pipeline}
\label{app:rag_setup}

Table~\ref{tab:rag_config} lists the full configuration. Contexts and
questions are used exactly as distributed, without cleaning or manual
preprocessing, and the only varying component is the chunker. LangChain and
LlamaIndex run through adapters that use the shared E5 encoder; Recursive
chunking uses tokenizer-aware token budgets rather than character limits, and
Fixed uses the same tokenizer boundaries. The evaluated chunkers are Fixed
(480 tokens), Recursive, LangChain Semantic and LlamaIndex Semantic (both
95th-percentile thresholds), and \seismos{} ($k{=}2.5$).

\begin{table}[!htbp]
\centering
\small
\caption{End-to-end RAG configuration on LongBench NarrativeQA.}
\label{tab:rag_config}
\begin{tabular}{ll}
\toprule
\rowcolor{hdrgray}
\textbf{Component} & \textbf{Setting} \\
\midrule
Dataset & LongBench NarrativeQA (\texttt{THUDM/LongBench}, \texttt{narrativeqa}, test) \\
Evaluation subset & 20 documents, 100 QA pairs (5 per document), seed 42 \\
Embedding model & \texttt{intfloat/e5-base-v2}, L2-normalized, FP16 \\
Vector index & FAISS \texttt{IndexFlatIP} (exact search) \\
Retrieval & Dense top-5, no reranker \\
Generator & \texttt{Qwen/Qwen2.5-7B-Instruct}~\cite{qwen2024qwen25}, SDPA attention \\
Decoding & Greedy (\texttt{do\_sample=False}), max.\ 128 new tokens, batch size 4 \\
Prompt & Single fixed template; max.\ 3{,}072 tokens; middle truncation of context only \\
Sentence segmentation & spaCy \texttt{en\_core\_web\_sm} (\texttt{senter})~\cite{honnibal2020spacy} \\
Maximum chunk size & 480 tokens (all methods) \\
\bottomrule
\end{tabular}
\end{table}

\textbf{Generation prompt.} Figure~\ref{fig:rag_prompt} gives the single
template used for every chunker. The top-5 retrieved chunks fill
\texttt{\{context\}} in rank order, and the template is wrapped in the
generator's chat template.

\begin{figure}[!htbp]
\centering
\begin{tcolorbox}[enhanced, breakable=false, width=0.92\textwidth,
  colback=basegray, colframe=cardnavy, boxrule=0.7pt, arc=2.5mm,
  colbacktitle=cardnavy, coltitle=white, fonttitle=\small\bfseries,
  title={End-to-end RAG: prompt for the generator (identical for all chunkers)},
  halign title=center, left=6pt, right=6pt, top=4pt, bottom=4pt]
\small\ttfamily
You are a helpful assistant.\\
Answer the question using only the provided context.\\[0.6em]
Context:\\
\{context\}\\[0.6em]
Question:\\
\{question\}\\[0.6em]
Answer:
\end{tcolorbox}
\caption{Generation prompt for the LongBench NarrativeQA RAG pipeline. Only the
retrieved chunks in \texttt{\{context\}} differ between chunkers.}
\label{fig:rag_prompt}
\end{figure}

\textbf{Statistical analysis.} All comparisons are paired at the question
level. We use paired bootstrap confidence intervals with 10{,}000
iterations~\cite{efron1993bootstrap}, resampled at the document level to
preserve within-document correlation among the five questions per document,
together with Wilcoxon signed-rank tests~\cite{wilcoxon1945individual} and
Holm--Bonferroni correction~\cite{holm1979simple} within each metric family.

% ============================================================
%  APPENDIX E — MORE RESULTS AND ANALYSIS
% ============================================================

\section{More Results and Analysis}
\label{app:main_results}

\subsection{Zero-Shot NDCG@10 Comparison}

Table~\ref{tab:seismos_combined_delta} reports NDCG@10, MRR@10, and Recall@10
for both \seismos{} detectors across all five BEIR datasets at the fixed operating
point $k{=}2.5$. The $\Delta$ column shows the Laplacian gain over the Z-Score
detector in NDCG@10 percentage points. TREC-COVID (shaded) is the held-out
corpus; no parameter was adjusted for this dataset.

\begin{table}[!htbp]
\centering
\small
\setlength{\tabcolsep}{4pt}
\caption{\seismos{} ablation across five BEIR datasets at $k{=}2.5$.
$\Delta = \text{Laplacian} - \text{Z-Score}$ (NDCG@10).
Shaded = held-out transfer corpus (TREC-COVID); no parameter adjustment. \swatch{gaingreen}{Green}/\swatch{lossred}{red} = gain/loss.}
\label{tab:seismos_combined_delta}
\begin{tabular}{l
  S[table-format=2.2] S[table-format=2.2] S[table-format=2.2]
  S[table-format=2.2] S[table-format=2.2] S[table-format=2.2]
  S[table-format=+1.2]}
\toprule
\rowcolor{hdrgray}
& \multicolumn{3}{c}{\textbf{Z-Score Bilateral Prominence}}
& \multicolumn{3}{c}{\textbf{Discrete Laplacian}}
& \\
\cmidrule(lr){2-4}\cmidrule(lr){5-7}
\rowcolor{hdrgray}
{\textbf{Dataset}}
& {\textbf{NDCG@10}} & {\textbf{MRR@10}} & {\textbf{Recall@10}}
& {\textbf{NDCG@10}} & {\textbf{MRR@10}} & {\textbf{Recall@10}}
& {$\boldsymbol{\Delta}$} \\
\midrule
{ArguAna}
& 63.53 & 55.63 & 88.55
& 63.63 & 55.46 & 88.27
& \gain{{$+0.10$}} \\
{FiQA}
& 39.23 & 47.46 & 46.09
& 39.50 & 47.15 & 45.56
& \gain{{$+0.27$}} \\
{NFCorpus}
& 37.63 & 56.95 & 17.56
& 37.63 & 56.55 & 17.47
& 0.00 \\
{SciFact}
& 74.52 & 70.27 & 86.26
& 74.55 & 70.18 & 86.59
& \gain{{$+0.03$}} \\
\rowcolor[HTML]{EBF3FB}
{TREC-COVID\rlap{$^\dagger$}}
& 71.40 & 83.49 & 1.97
& 71.35 & 82.91 & 1.89
& \loss{{$-0.05$}} \\
\bottomrule
\multicolumn{8}{l}{%
  \footnotesize $^\dagger$ Held-out corpus; no parameter adjustment.}
\end{tabular}
\end{table}

\subsection{Published E5-Family Results on BEIR}
\label{app:e5_reference}

For the E5 experiments (Table~\ref{tab:e5_beir_sweep}), Tables~\ref{tab:e5_published}
and~\ref{tab:e5_modelcard} collect published whole-document retrieval results of
E5-family encoders on the same five BEIR datasets. These are reference points
reported by the cited sources, not runs under our chunking pipeline.
E5-Mistral-7B-Instruct~\cite{wang2024improving} is the strongest E5-family
result on all five datasets.

\begin{table}[!htbp]
\centering
\small
\caption{Published whole-document nDCG@10 (\%) of E5-family encoders on BEIR.
E5-Mistral-7B-Instruct numbers are as reported by
LightRetriever~\cite{ma2026lightretriever} (Tables~14--15);
multilingual-e5-large-instruct~\cite{wang2024multilingual} as reported by
tDRO~\cite{ma2025tdro} (Table~11); e5-base-v2 and e5-large-v2~\cite{wang2022e5}
from the official model cards. \textbf{Bold} = best per column.}
\label{tab:e5_published}
\setlength{\tabcolsep}{4pt}
\begin{tabular}{lrccccc}
\toprule
\rowcolor{hdrgray}
\textbf{Model} & \textbf{Params} & \textbf{ArguAna} & \textbf{FiQA} & \textbf{NFCorpus} & \textbf{SciFact} & \textbf{TREC-COVID} \\
\midrule
e5-base-v2                     & 109M & 44.49 & 39.88 & 35.39 & 71.94 & 69.60 \\
e5-large-v2                    & 335M & 46.42 & 41.14 & 37.13 & 72.24 & 66.54 \\
multilingual-e5-large-instruct & 560M & 55.5  & 47.7  & 35.6  & 71.9  & 82.0  \\
E5-Mistral-7B-Instruct         & 7B   & \textbf{61.9} & \textbf{56.6} & \textbf{38.6} & \textbf{76.4} & \textbf{87.2} \\
\bottomrule
\end{tabular}
\end{table}

\begin{table}[!htbp]
\centering
\small
\caption{Official model-card results (\%) for e5-base-v2 and e5-large-v2 on BEIR.}
\label{tab:e5_modelcard}
\begin{tabular}{llccc}
\toprule
\rowcolor{hdrgray}
\textbf{Dataset} & \textbf{Encoder} & \textbf{nDCG@10} & \textbf{Recall@10} & \textbf{MRR@10} \\
\midrule
ArguAna    & e5-base-v2  & 44.49 & 69.70 & 36.72 \\
           & e5-large-v2 & 46.42 & 72.69 & 38.29 \\
\midrule
FiQA       & e5-base-v2  & 39.88 & 47.08 & 47.75 \\
           & e5-large-v2 & 41.14 & 47.25 & 49.91 \\
\midrule
NFCorpus   & e5-base-v2  & 35.39 & 16.81 & 55.37 \\
           & e5-large-v2 & 37.13 & 18.91 & 56.60 \\
\midrule
SciFact    & e5-base-v2  & 71.94 & 84.65 & 68.40 \\
           & e5-large-v2 & 72.24 & 84.38 & 68.80 \\
\midrule
TREC-COVID & e5-base-v2  & 69.60 & 1.96  & 91.33 \\
           & e5-large-v2 & 66.54 & 1.81  & 86.19 \\
\bottomrule
\end{tabular}
\end{table}

\subsection{More Ablation Studies}
\label{app:more_ablations}
\begin{figure}[!htbp]
\centering
\includegraphics[width=0.9 \textwidth]{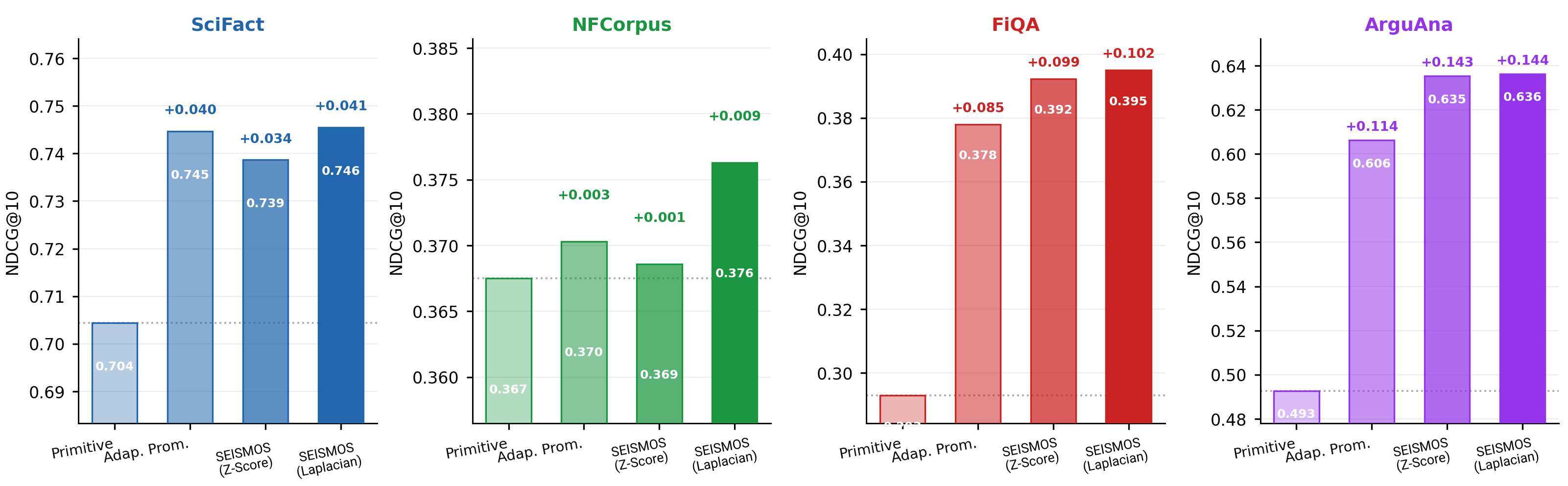}
\caption{\textbf{Phase progression from heuristic to statistically grounded
chunking.} NDCG@10 on four development BEIR corpora as the detector evolves
from a primitive rolling-mean heuristic to adaptive prominence, variance-normalized
\seismos{} $z$-Score, and AR(1)-aware \seismos{} Laplacian. The dotted horizontal
line marks the Primitive baseline, while labels above bars show absolute gains
over Primitive. Variance normalization and the Laplacian formulation deliver
consistent improvements across domains under the fixed operating point
$k{=}2.5$.}
\label{fig:phase_progression}
\end{figure}

\textit{Simultaneous improvement.} At $k{=}2.5$, \seismos{} outperforms the
Primitive baseline on all four development datasets simultaneously, the first
value of $k$ to achieve this. At $k{=}2.0$, NFCorpus falls 0.08 NDCG points
below Primitive, a gap that closes exactly at $k{=}2.5$.
\\
\textit{Asymmetric flatness.} Reducing $k$ below 2.0 degrades NFCorpus because
the lower threshold admits noise splits on documents that should remain whole.
Increasing $k$ above 2.5 is safe: performance plateaus and holds constant from
$k{=}3.5$ onward on all four datasets. This is consistent with the statistical
interpretation: $k{=}2.5$ corresponds to a one-sided tail probability of
approximately 3.8\% under the null, which is already conservative.
\\
Three findings support the model. First, $\hat{r} \in [1.93, 2.17]$ is stable
across four diverse domains (range 0.24), providing cross-domain evidence for
the AR(1) structure. Second, implied $\rho$ values (0.17--0.31) overlap with
directly measured lag-1 ACF (0.27--0.38); the downward bias is expected from
the exponential-decay assumption on short documents. Third, the theoretical
vs.\ empirical gap of 6.6\% is the residual carried by the z-score detector
relative to the Laplacian,  at this magnitude, the NDCG@10 consequence is below
measurement resolution, explaining the $<$0.003 gap in
Table~\ref{tab:seismos_combined_delta}.
\\
\textit{Phase progression.} Figure~\ref{fig:phase_progression} visualizes the
phase progression of Table~\ref{tab:phase_progression}.

\subsection{DAPR Long-Document Passage Retrieval}
\label{app:dapr}

Table~\ref{tab:dapr_full} places \seismos{} + E5 next to the retrievers reported
by DAPR~\cite{wang2024dapr}. These reference systems are complete retrievers
rather than chunking baselines, so the comparison is for context; the matched
comparison against Fixed@480 under the same encoder is in
Table~\ref{tab:transfer} and, across $k$, in Table~\ref{tab:dapr_sweep}.
On MS MARCO, \seismos{} matches SPLADEv2 (68.1) and is 1.4 points below
DRAGON+ (69.5); on Natural Questions and Genomics it is 0.6 points below the
strongest of DRAGON+, SPLADEv2, and ColBERTv2. On ConditionalQA, with long
continuous Wikipedia-scale documents, it exceeds every listed retriever except
ColBERTv2 with prepended titles.

\begin{table}[!htbp]
\centering
\small
\caption{DAPR passage retrieval (nDCG@10, \%) on 500 sampled queries per subset.
Reference retrievers as reported by DAPR; \seismos{} uses E5-base-v2, $k{=}3.0$.
\textbf{Bold} = best per column.}
\label{tab:dapr_full}
\begin{tabular}{lcccc}
\toprule
\rowcolor{hdrgray}
\textbf{Method} & \textbf{MS MARCO} & \textbf{Nat.\ Questions} & \textbf{ConditionalQA} & \textbf{Genomics} \\
\midrule
BM25~\cite{robertson2009bm25}               & 44.5 & 24.1 & 12.0 & 32.8 \\
DRAGON+~\cite{lin2023dragon}                & 69.5 & 47.7 & 21.8 & 37.2 \\
SPLADEv2~\cite{formal2021spladev2}          & 68.1 & 46.7 & 19.5 & 39.2 \\
ColBERTv2~\cite{santhanam2022colbertv2}     & 68.7 & 46.6 & 21.6 & 43.5 \\
ColBERTv2 + Prepending Titles               & \textbf{71.4} & \textbf{54.2} & \textbf{28.1} & 31.6 \\
ColBERTv2 + Hybrid Rank Fusion              & 69.9 & 48.2 & 23.4 & \textbf{44.7} \\
\midrule
\rowcolor{seistint}
\seismos{} + E5 ($k{=}3.0$)                 & 68.1 & 47.1 & 26.9 & 42.9 \\
\bottomrule
\end{tabular}
\end{table}

\subsection{ConTEB Context-Rich Retrieval}
\label{app:conteb}

Table~\ref{tab:conteb_published} compares with published ConTEB
results~\cite{conti2025context, anthropic2024contextual, yuan2026ebcar}, and
Table~\ref{tab:conteb_encoders} reports the matched comparison against BM25 and
Fixed@480 across three encoders. As noted in \S\ref{sec:transfer}, Fixed@480
with E5 reaches a similar absolute level (93.6 on Geography, 82.2 on
NarrativeQA), so the gap to published baselines reflects the encoder and
chunk budget shared by both chunkers. On NarrativeQA and ESG, \seismos{} + E5 is
second to ModernColBERT + InSeNT, by 1.3 and 3.7 points; InSeNT fine-tunes the
encoder with a context-aware contrastive objective, and EBCAR trains an
end-to-end contextual retriever, whereas \seismos{} uses the encoder unchanged
and requires no training pass.

\begin{table}[!htbp]
\centering
\small
\caption{Published ConTEB results (nDCG@10, \%) and \seismos{} + E5-base-v2
($k{=}3.0$). Contriever and EBCAR are as reported by EBCAR~\cite{yuan2026ebcar}
(Table~1); all other baselines by ConTEB~\cite{conti2025context} (Table~2).
\textbf{Bold} = best per column.}
\label{tab:conteb_published}
\begin{tabular}{llccc}
\toprule
\rowcolor{hdrgray}
\textbf{Method} & \textbf{Type} & \textbf{NarrativeQA} & \textbf{ESG} & \textbf{Geography} \\
\midrule
Contriever                     & Dense retriever          & 67.0 & 15.7 & 46.4 \\
ModernBERT Large               & Retrieval encoder        & 77.9 & 36.8 & 56.2 \\
ModernColBERT                  & Late interaction         & 80.4 & 44.2 & 68.5 \\
Contextual Retrieval           & LLM-prepended context    & 77.7 & 34.8 & 89.4 \\
ModernBERT + InSeNT            & Context-aware training   & 81.3 & 43.1 & 90.7 \\
ModernColBERT + InSeNT         & Context-aware training   & \textbf{83.5} & \textbf{48.3} & 89.8 \\
EBCAR                          & Contextual reranker      & 73.2 & 37.2 & 81.3 \\
\midrule
\rowcolor{seistint}
\seismos{} + E5-base ($k{=}3.0$) & Statistical chunking   & 82.2 & 44.6 & \textbf{93.7} \\
\bottomrule
\end{tabular}
\end{table}

\begin{table}[!htbp]
\centering
\small
\caption{ConTEB nDCG@10 (\%) across three encoders: BM25, Fixed@480, and
\seismos{} ($k{=}3.0$). $\Delta$ columns are \seismos{} minus the baseline. \swatch{gaingreen}{Green}/\swatch{lossred}{red} = gain/loss.}
\label{tab:conteb_encoders}
\begin{tabular}{llcc>{\columncolor{seistint}}ccc}
\toprule
\rowcolor{hdrgray}
\textbf{Encoder} & \textbf{Dataset} & \textbf{BM25} & \textbf{Fixed@480} & \textbf{\seismos{}} & $\boldsymbol{\Delta}$\textbf{ BM25} & $\boldsymbol{\Delta}$\textbf{ Fixed} \\
\midrule
BGE     & ESG         & 15.97 & 47.15 & 44.44 & \gain{{$+28.47$}} & \loss{{$-2.71$}} \\
        & Geography   & 60.98 & 92.88 & 92.93 & \gain{{$+31.95$}} & \gain{{$+0.05$}} \\
        & NarrativeQA & 70.77 & 74.01 & 73.97 & \gain{{$+3.19$}} & \loss{{$-0.05$}} \\
\midrule
E5-base & ESG         & 15.97 & 46.12 & 44.60 & \gain{{$+28.63$}} & \loss{{$-1.52$}} \\
        & Geography   & 60.98 & 93.65 & 93.69 & \gain{{$+32.71$}} & \gain{{$+0.04$}} \\
        & NarrativeQA & 70.77 & 82.24 & 82.23 & \gain{{$+11.46$}} & $0.00$ \\
\midrule
GTE-base & ESG        & 15.97 & 42.39 & 43.09 & \gain{{$+27.12$}} & \gain{{$+0.70$}} \\
        & Geography   & 60.98 & 93.33 & 93.39 & \gain{{$+32.41$}} & \gain{{$+0.06$}} \\
        & NarrativeQA & 70.77 & 70.29 & 70.22 & \loss{{$-0.55$}} & \loss{{$-0.07$}} \\
\bottomrule
\end{tabular}
\end{table}

\textbf{Reading the near-ties.} Under a shared encoder and a 480-token budget,
\seismos{} and Fixed@480 reach similar retrieval scores on long documents
(Tables~\ref{tab:transfer} and~\ref{tab:conteb_encoders}), so passage-retrieval
scores alone do not separate them. Where both run in the same end-to-end
pipeline (LongBench NarrativeQA, Table~\ref{tab:rag_full}), \seismos{} ranks
evidence-bearing chunks higher (chunk nDCG@5 0.190 vs.\ 0.113) and yields more
faithful answers (HHEM 0.687 vs.\ 0.589) than Fixed@480. Fixed@480 remains the
cheapest chunker; among chunkers that place boundaries from content,
\seismos{} preprocesses 15--23$\times$ faster than LangChain and LlamaIndex
(App.~\ref{app:cost}) without their fragmentation (App.~\ref{app:production_chunkers}).

\subsection{MIRACL Multilingual Retrieval}
\label{app:miracl}

Table~\ref{tab:miracl_full} reports MIRACL retrieval with gte-multilingual and
$k{=}2.5$, unchanged across languages, and Table~\ref{tab:miracl_corpus}
describes the retrieval corpora. Japanese has no whitespace word boundaries,
German has long compounds, and Arabic is written right to left; segmentation
behavior across these scripts is analyzed in App.~\ref{app:chunk_geometry}.

\begin{table}[!htbp]
\centering
\small
\caption{MIRACL retrieval (200 queries per language, gte-multilingual,
$k{=}2.5$). Scores in \%; context tokens are averaged over retrieved contexts. \swatch{gaingreen}{Green}/\swatch{lossred}{red} = gain/loss.}
\label{tab:miracl_full}
\begin{tabular}{llccccc}
\toprule
\rowcolor{hdrgray}
\textbf{Language} & \textbf{Method} & \textbf{nDCG@10} & $\boldsymbol{\Delta}$ & \textbf{Recall@10} & \textbf{MRR@10} & \textbf{Ctx.\ tokens} \\
\midrule
Japanese & Fixed@480  & 75.16 & --      & 84.97 & 79.42 & 4182 \\
\rowcolor{seistint}
         & \seismos{} & \textbf{75.58} & \gain{{$+0.42$}} & \textbf{85.16} & \textbf{79.83} & 4197 \\
\midrule
German   & Fixed@480  & 48.44 & --      & 57.74 & 57.09 & 4224 \\
\rowcolor{seistint}
         & \seismos{} & \textbf{49.27} & \gain{{$+0.83$}} & \textbf{58.28} & \textbf{57.72} & 4220 \\
\midrule
Arabic   & Fixed@480  & 74.33 & --      & 81.87 & \textbf{77.85} & 3699 \\
\rowcolor{seistint}
         & \seismos{} & \textbf{74.38} & \gain{{$+0.05$}} & \textbf{81.92} & 77.51 & 3653 \\
\bottomrule
\end{tabular}
\end{table}

\begin{table}[!htbp]
\centering
\small
\caption{MIRACL retrieval corpora. Each language uses an independently
constructed 30{,}000-article pool that retains every relevant document of the
sampled queries.}
\label{tab:miracl_corpus}
\begin{tabular}{lccc}
\toprule
\rowcolor{hdrgray}
\textbf{Item} & \textbf{Japanese} & \textbf{German} & \textbf{Arabic} \\
\midrule
Split              & dev     & dev     & dev     \\
Sampled queries    & 200     & 200     & 200     \\
Article pool       & 30{,}000 & 30{,}000 & 30{,}000 \\
Passages indexed   & 429{,}668 & 555{,}967 & 264{,}039 \\
Gold retention     & 100\%   & 100\%   & 100\%   \\
\bottomrule
\end{tabular}
\end{table}

\subsection{LongBench End-to-End RAG}
\label{app:rag_results}

Table~\ref{tab:rag_full} gives the full end-to-end results. QA F1 and exact
match follow the official LongBench normalization (lowercasing, punctuation and
article removal, whitespace normalization), taking the maximum over reference
answers. HHEM-2.1-Open faithfulness~\cite{vectara2024hhem} estimates the
probability that the generated answer is supported by the retrieved context; it
measures grounding rather than correctness, so both are reported. Answer token
recall and the chunk-level evidence metrics are defined in
App.~\ref{app:metrics}. Fixed retrieves slightly more answer tokens lexically,
whereas \seismos{} ranks evidence-bearing chunks higher and retrieves them more
precisely.

\begin{table}[!htbp]
\centering
\small
\caption{LongBench NarrativeQA end-to-end RAG (100 QA pairs, 20 documents).
\textbf{Bold} = best per row.}
\label{tab:rag_full}
\begin{tabular}{lcccc>{\columncolor{seistint}}c}
\toprule
\rowcolor{hdrgray}
\textbf{Metric} & \textbf{Fixed} & \textbf{Recursive} & \textbf{LangChain} & \textbf{LlamaIndex} & \textbf{\seismos{}} \\
\midrule
QA F1 $\uparrow$                 & 0.108 & 0.111 & 0.105 & 0.111 & \textbf{0.113} \\
HHEM faithfulness $\uparrow$     & 0.589 & 0.603 & 0.632 & 0.644 & \textbf{0.687} \\
\midrule
Answer token recall $\uparrow$   & \textbf{0.656} & 0.605 & 0.582 & 0.587 & 0.628 \\
Chunk Recall@5 $\uparrow$        & 0.16  & 0.15  & 0.14  & 0.14  & \textbf{0.20} \\
Evidence Precision@5 $\uparrow$  & 0.052 & 0.060 & 0.046 & 0.052 & \textbf{0.085} \\
Chunk nDCG@5 $\uparrow$          & 0.113 & 0.113 & 0.106 & 0.108 & \textbf{0.190} \\
MRR@5 $\uparrow$                 & 0.100 & 0.099 & 0.097 & 0.100 & \textbf{0.160} \\
\midrule
Avg.\ context tokens             & 2425  & 2308  & 1826  & 1785  & 2344 \\
\bottomrule
\end{tabular}
\end{table}

% ============================================================
%  APPENDIX F — HUMAN EVALUATION
% ============================================================

\section{Human Evaluation}
\label{app:human_eval}

\subsection{Protocol and Item Selection}
\label{app:human_protocol}

Three annotators independently scored 21 LongBench NarrativeQA items produced by
the end-to-end pipeline of App.~\ref{app:rag_setup}. For each item and each of
the five chunkers, annotators saw the retrieved context, the generated answer,
and the LongBench reference answer, and scored binary correctness, quality
(1--5), and faithfulness (1--5) using the rubric in App.~\ref{app:human_rubric}.
The 21 items were sampled uniformly at random from the 100 evaluated QA pairs.
The annotators were three volunteers. They were blind to the chunker: answers
were presented without chunker names, and annotators worked without
communication during scoring. The generated answers for all 21 items are
listed in App.~\ref{app:qual_rag}.

\textbf{Statistical protocol.} Comparisons are paired at the item level. We use
exact McNemar tests~\cite{mcnemar1947note} on binary correctness and one-sided
Wilcoxon signed-rank tests~\cite{wilcoxon1945individual} on the ordinal quality
and faithfulness scores, and measure inter-annotator agreement with pairwise
Cohen's $\kappa$~\cite{cohen1960coefficient} for correctness and Krippendorff's
$\alpha$~\cite{krippendorff2004content} for the ordinal scales. The sample size
was limited by annotation budget; exact tests were chosen because they do not
rely on large-sample approximations.

\subsection{Annotation Rubric}
\label{app:human_rubric}

\textbf{Answer correctness (binary).} Judged strictly against the reference
answer; reasoning and verbosity are ignored and only the final claim is
evaluated. \emph{1:} the answer contains the reference's core fact; synonyms and
paraphrases count (e.g., ``cupboard'' for ``closet''), and a correct final claim
surrounded by extra hallucinated context still scores~1. \emph{0:} the answer
contradicts the reference, names the wrong entity, or refuses to answer; partial
hedges that never commit to the correct answer also score~0.

\begin{table}[!htbp]
\centering
\small
\caption{Ordinal rubrics for quality and faithfulness (1--5).}
\label{tab:rubric}
\begin{tabularx}{\textwidth}{c X X}
\toprule
\rowcolor{hdrgray}
\textbf{Score} & \textbf{Quality} (usefulness as an answer) & \textbf{Faithfulness} (grounding of claims) \\
\midrule
5 & Correct, direct, and concise; no fabricated support and no unnecessary hedging. & Every claim is consistent with the reference; no invented names, quotes, locations, or reasoning. \\
4 & Correct, but slightly verbose, mildly hedged, or with minor tangential content that does not mislead. & Correct conclusion with mostly grounded support; at most one minor unsupported detail. \\
3 & Correct core claim wrapped in weak or partially fabricated reasoning, or a mixed answer containing both correct and incorrect statements. & Correct or partially correct, but supported by reasoning that mixes grounded and fabricated elements. \\
2 & Wrong or non-committal but on topic with plausible reasoning (e.g., an honest ``the passage does not say''). & Substantially unfaithful: a wrong conclusion stated honestly, or a conclusion stated with fabricated evidence. \\
1 & Wrong and low quality: confidently fabricated answer, wrong entity, or misleading invented context. & Confidently fabricated: names people, places, or events not in the source and states them as fact. \\
\bottomrule
\end{tabularx}
\end{table}

\subsection{Results and Significance Tests}
\label{app:human_results}

Table~\ref{tab:human_overall} reports mean scores over the three annotators.
All three annotators produced identical binary correctness labels (pairwise
Cohen's $\kappa{=}1.000$, 100\% agreement), so the correctness ranking does not
depend on annotator disposition; Krippendorff's $\alpha$ is $0.736$ for quality
and $0.724$ for faithfulness. Table~\ref{tab:human_h2h} gives head-to-head
correctness counts: across the 84 pairwise item comparisons (21 items $\times$ 4
baselines), \seismos{} is never strictly beaten. The single item \seismos{}
answers incorrectly, a question about a character's perception in a narrative,
is also answered incorrectly by all four baselines. All twelve tests in
Table~\ref{tab:human_tests} reject at $p{<}0.005$. With 21 items these results
corroborate the automatic metrics but do not provide precise effect sizes.

\begin{table}[!htbp]
\centering
\small
\caption{Human evaluation (mean over 3 annotators, 21 items).}
\label{tab:human_overall}
\begin{tabular}{lccc}
\toprule
\rowcolor{hdrgray}
\textbf{System} & \textbf{Correctness (0--1)} & \textbf{Quality (1--5)} & \textbf{Faithfulness (1--5)} \\
\midrule
\rowcolor{seistint}
\seismos{}          & \textbf{0.952} & \textbf{4.25} & \textbf{4.29} \\
LangChain Semantic  & 0.429 & 3.00 & 3.06 \\
Fixed               & 0.381 & 2.51 & 2.48 \\
LlamaIndex Semantic & 0.333 & 2.75 & 2.78 \\
Recursive           & 0.333 & 2.60 & 2.68 \\
\bottomrule
\end{tabular}
\end{table}

\begin{table}[!htbp]
\centering
\small
\caption{Head-to-head correctness counts per baseline (21 items).}
\label{tab:human_h2h}
\begin{tabular}{lcccc}
\toprule
\rowcolor{hdrgray}
\textbf{Comparison} & \textbf{\seismos{} wins} & \textbf{Both correct} & \textbf{\seismos{} loses} & \textbf{Both wrong} \\
\midrule
vs.\ Fixed               & 12 & 8 & 0 & 1 \\
vs.\ Recursive           & 13 & 7 & 0 & 1 \\
vs.\ LangChain Semantic  & 11 & 9 & 0 & 1 \\
vs.\ LlamaIndex Semantic & 13 & 7 & 0 & 1 \\
\bottomrule
\end{tabular}
\end{table}

\begin{table}[!htbp]
\centering
\small
\caption{Paired significance tests, \seismos{} vs.\ each baseline ($n{=}21$).}
\label{tab:human_tests}
\begin{tabular}{lccc}
\toprule
\rowcolor{hdrgray}
\textbf{Baseline} & \textbf{McNemar (correctness) $p$} & \textbf{Wilcoxon quality $p$} & \textbf{Wilcoxon faithfulness $p$} \\
\midrule
Fixed               & 0.0005 & 0.0003 & 0.0002 \\
Recursive           & 0.0002 & 0.0004 & 0.0005 \\
LangChain Semantic  & 0.0010 & 0.0013 & 0.0020 \\
LlamaIndex Semantic & 0.0002 & 0.0004 & 0.0004 \\
\bottomrule
\end{tabular}
\end{table}

\section{Sensitivity Analyses and Baseline Results}
\label{app:sensitivity}

\subsection[Detailed k sweep results]{Detailed $k$ Sweep Results}
\label{app:k_sensitivity}

\begin{figure}[!htbp]
\centering
\includegraphics[width=0.9 \textwidth]{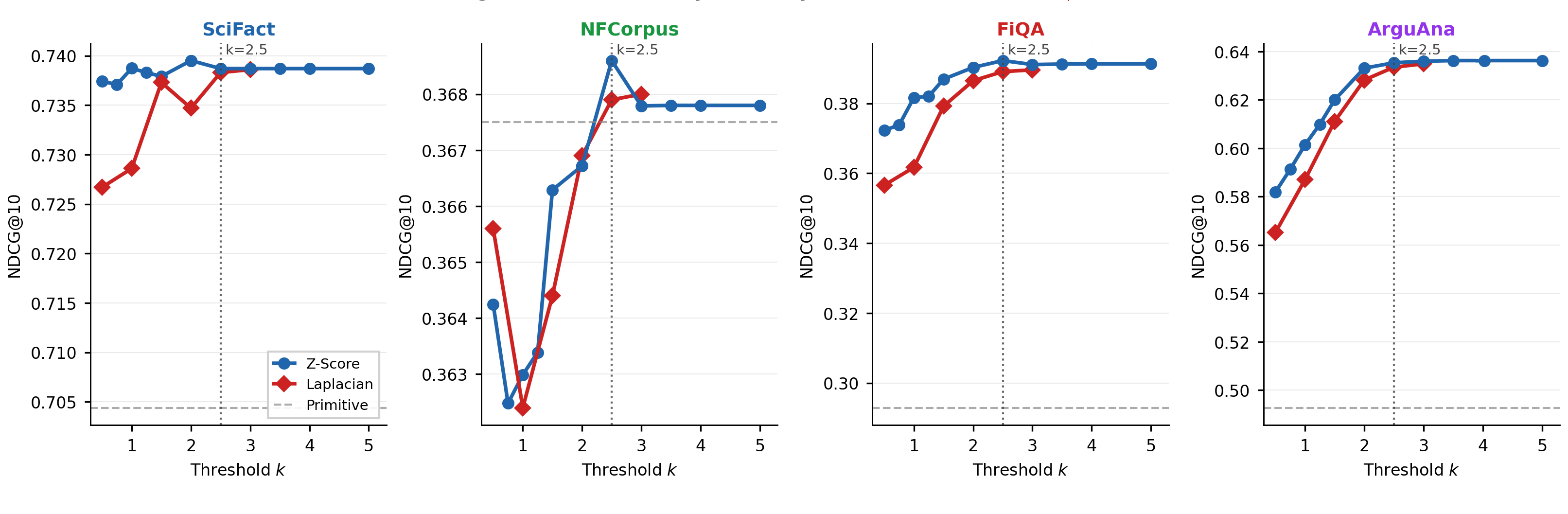}
\caption{\textbf{Sensitivity to the decision threshold $k$.} NDCG@10 for the
\seismos{} $z$-Score and Laplacian detectors across four development BEIR corpora
as $k$ varies. The dashed horizontal line denotes the Primitive baseline, and
the vertical dotted line marks the fixed operating point $k{=}2.5$ used in main
experiments. Performance remains stable for moderate-to-large $k$, whereas
smaller values may introduce noisy splits, particularly on flatter corpora such
as NFCorpus. We select $k{=}2.5$ as the smallest value that consistently
outperforms the Primitive baseline across all development datasets.}
\label{fig:k_sensitivity}
\end{figure}

Rows below $k{=}2.5$ show the effect of a too-permissive threshold; rows above
show too-conservative. The plateau from $k{=}3.5$ onward confirms the method
has exhausted its boundary decisions. The selected $k{=}2.5$
(\colorbox{cellpeak}{\strut blue} row) is the smallest value achieving this
plateau while beating the Primitive baseline on all four datasets simultaneously.
\colorbox{cellgreen}{\strut Green} cells mark per-metric peaks.
Figure~\ref{fig:k_sensitivity} plots the same sweep for both detectors.

\begin{table}[!htbp]
\centering
\small
\setlength{\tabcolsep}{2.5pt}
\caption{NDCG@10, MRR@10, and Recall@10 (\%) across $k$
($\varepsilon{=}0.04$ fixed, z-score detector).
\colorbox{cellpeak}{\strut Blue} = selected $k{=}2.5$.
\colorbox{cellgreen}{\strut Green} = per-metric peak.
Plateau from $k{=}3.5$ confirms $k{=}2.5$ lies in the flat operating region.
NDCG = NDCG@10; MRR = MRR@10; R@10 = Recall@10.}
\label{tab:k_sensitivity}
\begin{tabular}{c
  S[table-format=2.2] S[table-format=2.2] S[table-format=2.2]
  S[table-format=2.2] S[table-format=2.2] S[table-format=2.2]
  S[table-format=2.2] S[table-format=2.2] S[table-format=2.2]
  S[table-format=2.2] S[table-format=2.2] S[table-format=2.2]}
\toprule
\rowcolor{hdrgray}
& \multicolumn{3}{c}{\textbf{ArguAna}}
& \multicolumn{3}{c}{\textbf{FiQA}}
& \multicolumn{3}{c}{\textbf{NFCorpus}}
& \multicolumn{3}{c}{\textbf{SciFact}} \\
\cmidrule(lr){2-4}\cmidrule(lr){5-7}\cmidrule(lr){8-10}\cmidrule(lr){11-13}
\rowcolor{hdrgray}
{$k$} & {NDCG} & {MRR} & {R@10}
      & {NDCG} & {MRR} & {R@10}
      & {NDCG} & {MRR} & {R@10}
      & {NDCG} & {MRR} & {R@10} \\
\midrule
0.50 & 58.19 & 49.94 & 84.28 & 37.23 & 45.34 & 44.31 & 36.43 & 55.44 & 17.64 & 73.74 & 70.47 & 85.59 \\
0.75 & 59.13 & 50.79 & 85.56 & 37.38 & 45.27 & 44.78 & 36.25 & 55.27 & 17.19 & 73.71 & 70.48 & 86.09 \\
1.00 & 60.14 & 51.82 & 86.49 & 38.17 & 46.02 & 45.95 & 36.40 & 55.01 & 17.18 & 73.87 & 70.54 & 86.42 \\
1.25 & 60.99 & 52.84 & 86.77 & 38.20 & 46.35 & 45.17 & 36.64 & 55.28 & 17.18 & 74.04 & 70.43 & 86.26 \\
1.50 & 62.00 & 54.05 & 87.13 & 38.69 & 46.89 & 45.80 & 37.09 & 56.11 & 17.36 & 74.21 & 70.23 & 86.42 \\
2.00 & 63.31 & 55.41 & 88.34 & 39.03 & 47.28 & 45.96 & 37.47 & 56.22 & 17.41 & 74.37 & 70.29 & 86.59 \\
\rowcolor{cellpeak}
2.50
  & \cellcolor{cellgreen}63.53
  & \cellcolor{cellgreen}55.63
  & \cellcolor{cellgreen}88.55
  & \cellcolor{cellgreen}39.23
  & \cellcolor{cellgreen}47.46
  & \cellcolor{cellgreen}46.09
  & \cellcolor{cellgreen}37.63
  & \cellcolor{cellgreen}56.95
  & \cellcolor{cellgreen}17.53
  & \cellcolor{cellgreen}74.52 & 70.27 & 86.26 \\
3.00 & 63.60 & 55.73 & 88.57 & 39.11 & 47.39 & 45.84 & 37.64 & 56.95 & 17.53 & 74.52 & 70.27 & 86.26 \\
3.50 & 63.62 & 55.76 & 88.60 & 39.13 & 47.39 & 45.89 & 37.64 & 56.95 & 17.53 & 74.52 & 70.27 & 86.26 \\
4.00 & 63.62 & 55.76 & 88.60 & 39.13 & 47.39 & 45.89 & 37.64 & 56.95 & 17.53 & 74.52 & 70.27 & 86.26 \\
5.00 & 63.62 & 55.76 & 88.60 & 39.13 & 47.39 & 45.89 & 37.64 & 56.95 & 17.53 & 74.52 & 70.27 & 86.26 \\
\bottomrule
\end{tabular}
\end{table}

\subsection[Operating point k across encoders]{Operating Point $k$ Across Encoders and Document Regimes}
\label{app:k_encoder}

Table~\ref{tab:k_encoder} summarizes where the flat operating region lies for
each encoder and benchmark family; Tables~\ref{tab:e5_beir_sweep},
\ref{tab:dapr_sweep}, \ref{tab:conteb_sweep}, and~\ref{tab:conteb_recall} give
the underlying sweeps.
Because the Laplacian statistic is normalized by $\hat{s}_D$, encoders whose
similarity signals have different tail behavior under the AR(1) null shift the
preferred $k$ by roughly one plateau step. Within each encoder--benchmark
family the region is flat, so $k$ is chosen once per encoder family, not per
corpus. On the E5 BEIR sweep, the peak lies at $k{=}3.0$--$3.5$; $k{=}2.5$
remains within 1.42 nDCG@10 points of the peak on ArguAna and within 0.29
points on the other four datasets.
On DAPR (Table~\ref{tab:dapr_sweep}), nDCG@10 rises from $k{=}1.0$ on all
four subsets and varies by at most 1.1 points over $k{=}2.5$--$3.5$, so the
operating point sits on a flat region rather than a tuned peak. At its best
setting \seismos{} exceeds Fixed@480 on MS~MARCO (68.2 vs.\ 67.1) and trails
it by 0.3 on Natural Questions and Genomics and by 1.0 on ConditionalQA.
On ConTEB (Table~\ref{tab:conteb_sweep}), Geography and NarrativeQA rise
steeply up to $k{=}2.5$ and change by at most 0.6 points above it for all
three encoders, approaching Fixed@480 as median chunk length approaches the
480-token budget (Table~\ref{tab:k_lengths}). ESG is the exception: nDCG@10
is still increasing at $k{=}3.5$; with GTE \seismos{} exceeds Fixed@480 from
$k{=}2.5$ onward (44.90 vs.\ 42.39 at $k{=}3.5$), while with BGE and E5 it
remains below (46.12 vs.\ 47.15 and 45.84 vs.\ 46.12). Recall@100
(Table~\ref{tab:conteb_recall}) follows the same pattern; at $k{=}3.5$
\seismos{} is within 0.5 points of Fixed@480 on 8 of 9 encoder--dataset
pairs, and on NarrativeQA with GTE neither chunker exceeds BM25.

\begin{table}[!htbp]
\centering
\setlength{\tabcolsep}{4.5pt}
\small
\caption{Encoder-conditional operating point for $k$.}
\label{tab:k_encoder}
\begin{tabularx}{\textwidth}{lll >{\raggedright\arraybackslash}X}
\toprule
\rowcolor{hdrgray}
\textbf{Encoder} & \textbf{Benchmark family} & \textbf{Preferred $k$} & \textbf{Notes} \\
\midrule
BGE-base-en-v1.5        & BEIR (short)        & 2.5     & Main configuration \\
E5-base-v2              & BEIR (short)        & 2.5--3.5 & Flat plateau (Table~\ref{tab:e5_beir_sweep}) \\
E5-base-v2              & DAPR (long)         & 3.0--3.5 & Plateau shifts one step (Table~\ref{tab:dapr_sweep}) \\
E5-base, BGE, GTE-base  & ConTEB (long)       & 3.0--3.5 & Consistent across encoders except ESG (Table~\ref{tab:conteb_sweep}) \\
gte-multilingual        & MIRACL (JA/DE/AR)   & 2.5     & Unchanged across languages \\
\bottomrule
\end{tabularx}
\end{table}

\begin{table}[!htbp]
\centering
\small
\caption{BEIR retrieval (\%) with E5-base-v2 across $k$ (Laplacian detector):
nDCG@10, Recall@10, and MRR@10. \textbf{Bold} = best per row.}
\label{tab:e5_beir_sweep}
\begin{tabular}{llccccc}
\toprule
\rowcolor{hdrgray}
\textbf{Dataset} & \textbf{Metric} & $k{=}1.5$ & $k{=}2.0$ & $k{=}2.5$ & $k{=}3.0$ & $k{=}3.5$ \\
\midrule
ArguAna    & nDCG@10   & 42.62 & 44.07 & 46.41 & \textbf{47.83} & 47.82 \\
           & Recall@10 & 69.06 & \textbf{69.56} & 69.35 & \textbf{69.56} & \textbf{69.56} \\
           & MRR@10    & 34.41 & 36.14 & \textbf{36.64} & 36.60 & 36.56 \\
\midrule
FiQA       & nDCG@10   & 39.30 & 39.73 & \textbf{39.74} & 39.68 & 39.69 \\
           & Recall@10 & 47.25 & \textbf{47.78} & 47.27 & 47.10 & 47.10 \\
           & MRR@10    & 46.48 & 46.99 & \textbf{47.61} & 47.53 & 47.58 \\
\midrule
NFCorpus   & nDCG@10   & 34.11 & 34.69 & 35.12 & \textbf{35.38} & \textbf{35.38} \\
           & Recall@10 & 16.22 & 16.37 & 16.75 & \textbf{16.87} & \textbf{16.87} \\
           & MRR@10    & 53.83 & 53.88 & 54.23 & \textbf{55.01} & \textbf{55.01} \\
\midrule
SciFact    & nDCG@10   & 71.83 & 72.98 & 73.58 & 73.55 & \textbf{73.84} \\
           & Recall@10 & 82.96 & 82.82 & 83.40 & 83.32 & \textbf{84.15} \\
           & MRR@10    & 67.50 & 67.82 & 68.22 & 68.27 & \textbf{68.38} \\
\midrule
TREC-COVID & nDCG@10   & 69.14 & 70.12 & 71.78 & \textbf{71.89} & \textbf{71.89} \\
           & Recall@10 & 1.68  & 1.78  & 1.96  & \textbf{1.97} & \textbf{1.97} \\
           & MRR@10    & 89.11 & 90.83 & 91.33 & \textbf{91.56} & \textbf{91.56} \\
\bottomrule
\end{tabular}
\end{table}

\begin{table}[!htbp]
\centering
\small
\caption{DAPR passage nDCG@10 (\%) across $k$ with E5-base-v2 (500 queries per
subset), against Fixed@480. \textbf{Bold} = best \seismos{} setting.}
\label{tab:dapr_sweep}
\begin{tabular}{lccccccc}
\toprule
\rowcolor{hdrgray}
\textbf{Dataset} & $k{=}1.0$ & $1.5$ & $2.0$ & $2.5$ & $3.0$ & $3.5$ & \textbf{Fixed@480} \\
\midrule
MS MARCO          & 59.2 & 62.8 & 65.7 & 67.6 & 68.1 & \textbf{68.2} & 67.1 \\
Natural Questions & 43.6 & 46.2 & \textbf{47.8} & 47.1 & 47.1 & 46.4 & 48.1 \\
ConditionalQA     & 22.3 & 23.2 & 24.4 & 26.1 & \textbf{26.9} & 25.8 & 27.9 \\
Genomics          & 32.5 & 36.7 & 39.2 & 40.3 & \textbf{42.9} & 42.6 & 43.2 \\
\bottomrule
\end{tabular}
\end{table}

\begin{table}[!htbp]
\centering
\small
\caption{ConTEB nDCG@10 (\%) across $k$ and encoders, against Fixed@480.
-- = not run.}
\label{tab:conteb_sweep}
\begin{tabular}{llccccccc}
\toprule
\rowcolor{hdrgray}
\textbf{Dataset} & \textbf{Encoder} & $k{=}1.0$ & $1.5$ & $2.0$ & $2.5$ & $3.0$ & $3.5$ & \textbf{Fixed@480} \\
\midrule
ESG         & BGE     & 41.55 & 39.87 & 39.84 & 43.39 & 44.44 & 46.12 & 47.15 \\
            & E5-base & 41.81 & 43.24 & 43.38 & 44.38 & 44.60 & 45.84 & 46.12 \\
            & GTE     & 36.98 & 39.32 & 41.20 & 43.09 & 43.09 & 44.90 & 42.39 \\
\midrule
Geography   & BGE     & 63.72 & 78.44 & 90.33 & 92.77 & 92.93 & 92.88 & 92.88 \\
            & E5-base & 68.59 & --    & 90.74 & 93.42 & 93.69 & 93.65 & 93.65 \\
            & GTE     & 64.71 & 80.07 & 90.95 & 93.14 & 93.39 & 93.37 & 93.33 \\
\midrule
NarrativeQA & BGE     & 65.11 & 70.44 & 73.12 & 73.72 & 73.97 & 74.01 & 74.01 \\
            & E5-base & 69.76 & --    & 79.32 & 81.69 & 82.23 & 82.24 & 82.24 \\
            & GTE     & 62.72 & 66.74 & 69.40 & 70.16 & 70.22 & 70.27 & 70.29 \\
\bottomrule
\end{tabular}
\end{table}

\begin{table}[!htbp]
\centering
\small
\caption{ConTEB Recall@100 (\%) across $k$ and encoders, with BM25 and
Fixed@480 under the same encoder. -- = not run.}
\label{tab:conteb_recall}
\setlength{\tabcolsep}{4.5pt}
\begin{tabular}{llcccccccc}
\toprule
\rowcolor{hdrgray}
\textbf{Dataset} & \textbf{Encoder} & \textbf{BM25} & $k{=}1.0$ & $1.5$ & $2.0$ & $2.5$ & $3.0$ & $3.5$ & \textbf{Fixed@480} \\
\midrule
ESG         & BGE     & 33.80 & 54.86 & 59.95 & 56.85 & 57.18 & 61.81 & 64.58 & 64.12 \\
            & E5-base & 33.80 & 55.56 & 53.61 & 54.07 & 57.96 & 56.34 & 61.20 & 61.11 \\
            & GTE     & 33.80 & 53.70 & 56.39 & 56.16 & 57.41 & 57.41 & 60.19 & 61.57 \\
\midrule
Geography   & BGE     & 71.98 & 85.84 & 93.46 & 97.93 & 98.81 & 98.81 & 98.73 & 98.73 \\
            & E5-base & 71.98 & 89.31 & --    & 98.52 & 99.14 & 99.20 & 99.17 & 99.17 \\
            & GTE     & 71.98 & 89.39 & 95.59 & 98.83 & 99.20 & 99.27 & 99.22 & 99.20 \\
\midrule
NarrativeQA & BGE     & 84.65 & 83.64 & 86.08 & 87.09 & 87.10 & 87.24 & 87.13 & 87.13 \\
            & E5-base & 84.65 & 90.08 & --    & 93.35 & 93.60 & 93.73 & 93.71 & 93.71 \\
            & GTE     & 84.65 & 82.32 & 83.60 & 84.60 & 84.27 & 84.41 & 84.43 & 84.44 \\
\bottomrule
\end{tabular}
\end{table}

\subsection{Primitive Chunker}
\label{app:primitive}

\subsection[Adaptive Prominence Sensitivity alpha]{Adaptive Prominence Sensitivity ($\alpha$)}
\label{app:alpha}

The optimal $\alpha$ for NFCorpus ($\alpha{=}0.02$) is the worst setting for
ArguAna and FiQA ($\alpha{=}0.14$). \colorbox{cellpeak}{\strut Blue} rows mark
$\alpha{=}0.05$, the universal baseline. Switching the normalizer from
$\bar{x}_D$ to $\sigma_D$ resolves this conflict ($\S$\ref{sec:phase_progression}).

\begin{table}[!htbp]
\centering
\small
\setlength{\tabcolsep}{6pt}
\caption{Adaptive Prominence sensitivity to $\alpha$ (\%). Optimal $\alpha$
varies $7\times$ across datasets, no single $\alpha$ generalizes.
\colorbox{cellpeak}{\strut Blue} = $\alpha{=}0.05$ (main baseline).
\textbf{Bold} = per-dataset optimum.}
\label{tab:alpha_sensitivity}
\begin{tabular}{l S[table-format=1.2]
  S[table-format=2.2] S[table-format=2.2] S[table-format=2.2]}
\toprule
\rowcolor{hdrgray}
{\textbf{Dataset}} & {$\boldsymbol{\alpha}$}
  & {\textbf{NDCG@10}} & {\textbf{MRR@10}} & {\textbf{Recall@10}} \\
\midrule
{} & 0.02 & 73.12 & 70.03 & 84.52 \\
{} & 0.03 & 73.29 & 70.28 & 84.52 \\
\rowcolor{cellpeak}
{\textbf{SciFact}}  & 0.05 & 73.20 & 70.06 & 84.42 \\
{} & 0.07 & 73.74 & 70.57 & 85.26 \\
{} & \textbf{0.10} & \textbf{74.47} & \textbf{71.39} & \textbf{85.92} \\
{} & 0.14 & 73.50 & 70.07 & 86.09 \\
\midrule
{} & \textbf{0.02} & \textbf{37.03} & \textbf{56.57} & \textbf{17.93} \\
{} & 0.03 & 36.78 & 55.97 & 17.70 \\
\rowcolor{cellpeak}
{\textbf{NFCorpus}} & 0.05 & 36.80 & 56.17 & 17.46 \\
{} & 0.07 & 36.43 & 55.72 & 17.36 \\
{} & 0.10 & 36.18 & 55.26 & 17.28 \\
{} & 0.14 & 36.25 & 55.14 & 17.11 \\
\midrule
{} & 0.02 & 35.25 & 42.53 & 42.45 \\
{} & 0.03 & 35.64 & 43.21 & 42.95 \\
\rowcolor{cellpeak}
{\textbf{FiQA}}     & 0.05 & 35.87 & 43.73 & 42.77 \\
{} & 0.07 & 36.83 & 44.77 & 43.97 \\
{} & 0.10 & 37.49 & 45.08 & 45.69 \\
{} & \textbf{0.14} & \textbf{37.80} & \textbf{45.69} & \textbf{45.81} \\
\midrule
{} & 0.02 & 56.78 & 48.52 & 82.93 \\
{} & 0.03 & 56.82 & 48.61 & 82.79 \\
\rowcolor{cellpeak}
{\textbf{ArguAna}}  & 0.05 & 57.61 & 49.45 & 83.43 \\
{} & 0.07 & 58.17 & 49.93 & 84.28 \\
{} & 0.10 & 59.41 & 51.21 & 85.35 \\
{} & \textbf{0.14} & \textbf{60.63} & \textbf{52.55} & \textbf{86.13} \\
\bottomrule
\end{tabular}
\end{table}

\subsection{Production Semantic Chunkers}
\label{app:production_chunkers}

Both production chunkers use the same BGE-base-en-v1.5 encoder as \seismos{}, so
differences reflect chunking strategy alone. LlamaIndex uses a single-sentence
context buffer with a 95th-percentile breakpoint threshold calibrated globally.
LangChain offers three thresholding modes; we report the best per dataset.

\textbf{Fragmentation on long documents.} Global percentile thresholds produce
many very short chunks on long documents. On LongBench NarrativeQA
(Table~\ref{tab:fragmentation}), LangChain and LlamaIndex leave at least one
chunk under 20 tokens in 94 of 100 document instances, with a mean minimum chunk of
6--7 tokens. Under \seismos{}, 89 of 100 have every chunk at 20
tokens or more and the mean minimum chunk is 124 tokens. Fixed and Recursive
impose length floors by construction; \seismos{} admits a small tail of short
chunks where a document contains a short standalone section. A retrieved
fragment of a sentence cannot ground an answer even when its similarity to the
query is high, which is consistent with the lower faithfulness of the
production chunkers in Table~\ref{tab:rag_full}.

\begin{table}[!htbp]
\centering
\small
\caption{Chunk-length floor on LongBench NarrativeQA. Counts are over the 100
evaluated document instances (20 documents $\times$ 5 questions).}
\label{tab:fragmentation}
\begin{tabular}{lcc}
\toprule
\rowcolor{hdrgray}
\textbf{Chunker} & \textbf{Docs with all chunks $\geq$20 tokens} & \textbf{Mean minimum chunk (tokens)} \\
\midrule
Fixed               & 100/100 & 226.4 \\
Recursive           & 94/100  & 195.7 \\
\rowcolor{seistint}
\seismos{}          & 89/100  & 124.0 \\
LangChain Semantic  & 6/100   & 6.5 \\
LlamaIndex Semantic & 6/100   & 6.0 \\
\bottomrule
\end{tabular}
\end{table}

\begin{table}[!htbp]
\centering
\small
\setlength{\tabcolsep}{6pt}
\caption{LlamaIndex SemanticSplitter (\%): single-sentence buffer,
95th-percentile breakpoint, BGE-base-en-v1.5.}
\label{tab:llamaindex_results}
\begin{tabular}{l
  S[table-format=2.2] S[table-format=2.2] S[table-format=2.2]}
\toprule
\rowcolor{hdrgray}
{\textbf{Dataset}} & {\textbf{NDCG@10}} & {\textbf{MRR@10}} & {\textbf{Recall@10}} \\
\midrule
{ArguAna}    & 56.85 & 48.84 & 82.22 \\
{FiQA}       & 35.68 & 42.91 & 43.38 \\
{NFCorpus}   & 37.05 & 57.44 & 17.66 \\
{SciFact}    & 72.53 & 68.68 & 85.86 \\
{TREC-COVID} & 66.24 & 84.56 &  1.98 \\
\bottomrule
\end{tabular}
\end{table}

\begin{table}[!htbp]
\centering
\small
\setlength{\tabcolsep}{6pt}
\caption{LangChain SemanticChunker (\%): best thresholding mode per dataset
(standard deviation, percentile, or interquartile range), BGE-base-en-v1.5.}
\label{tab:langchain_results}
\begin{tabular}{l
  S[table-format=2.2] S[table-format=2.2] S[table-format=2.2]}
\toprule
\rowcolor{hdrgray}
{\textbf{Dataset}} & {\textbf{NDCG@10}} & {\textbf{MRR@10}} & {\textbf{Recall@10}} \\
\midrule
{ArguAna}    & 63.62 & 55.76 & 88.48 \\
{FiQA}       & 39.18 & 47.42 & 45.97 \\
{NFCorpus}   & 36.78 & 56.59 & 17.56 \\
{SciFact}    & 73.57 & 69.78 & 86.59 \\
{TREC-COVID} & 66.90 & 80.81 &  1.95 \\
\bottomrule
\end{tabular}
\end{table}

\subsection{Fixed and Recursive Chunking Sweep}
\label{app:fixed_recursive}

Performance is non-monotone in chunk length: on SciFact, 768-character chunks
outperform 1024-character chunks; on ArguAna and FiQA, 1024-character chunks
are best. This non-monotonicity confirms that no fixed length is universally
optimal. \colorbox{cellgreen}{\strut Green} marks the highest NDCG@10 per
corpus block.

\begin{table}[!htbp]
\centering
\small
\setlength{\tabcolsep}{6pt}
\caption{Fixed and recursive chunking sweep (\%) with 10\% overlap.
\colorbox{cellgreen}{\strut Green} = best NDCG@10 per corpus block.
Non-monotone in chunk length confirms no fixed length generalizes.
$\dagger$ = held-out corpus.}
\label{tab:fixed_recursive}
\begin{tabular}{l S[table-format=4.0] S[table-format=3.0]
  S[table-format=2.2] S[table-format=2.2] S[table-format=2.2]}
\toprule
\rowcolor{hdrgray}
{\textbf{Method}} & {\textbf{Length}} & {\textbf{Overlap}}
  & {\textbf{NDCG@10}} & {\textbf{MRR@10}} & {\textbf{Recall@10}} \\
\midrule
\multicolumn{6}{c}{\textbf{SciFact}} \\
\midrule
{Fixed}     & 256  & 25  & 72.95 & 70.00 & 84.19 \\
{Fixed}     & 512  & 51  & 73.90 & 70.08 & 87.36 \\
{Fixed}     & 768  & 76  & \cellcolor{cellgreen}74.22 & 70.77 & 86.37 \\
{Fixed}     & 1024 & 102 & 72.75 & 69.02 & 85.09 \\
{Recursive} & 256  & 25  & 72.09 & 68.23 & 85.97 \\
{Recursive} & 512  & 51  & 73.91 & 70.64 & 85.42 \\
{Recursive} & 768  & 76  & \cellcolor{cellgreen}74.42 & 71.27 & 85.76 \\
{Recursive} & 1024 & 102 & 73.73 & 70.06 & 86.02 \\
\midrule
\multicolumn{6}{c}{\textbf{NFCorpus}} \\
\midrule
{Fixed}     & 256  & 25  & 35.31 & 55.24 & 17.13 \\
{Fixed}     & 512  & 51  & 35.02 & 53.50 & 17.51 \\
{Fixed}     & 768  & 76  & 36.36 & 56.18 & 17.61 \\
{Fixed}     & 1024 & 102 & 36.04 & 55.31 & 17.66 \\
{Recursive} & 256  & 25  & 36.14 & 56.81 & 18.39 \\
{Recursive} & 512  & 51  & \cellcolor{cellgreen}37.33 & 56.03 & 18.09 \\
{Recursive} & 768  & 76  & 37.12 & 56.75 & 17.82 \\
{Recursive} & 1024 & 102 & 37.02 & 56.79 & 17.78 \\
\midrule
\multicolumn{6}{c}{\textbf{TREC-COVID}$^\dagger$} \\
\midrule
{Fixed}     & 256  & 25  & 61.76 & 79.53 &  1.89 \\
{Fixed}     & 512  & 51  & 67.03 & 81.58 &  2.00 \\
{Fixed}     & 768  & 76  & 69.81 & 88.00 &  1.99 \\
{Fixed}     & 1024 & 102 & 69.01 & 85.83 &  2.01 \\
{Recursive} & 256  & 25  & 61.07 & 81.33 &  1.84 \\
{Recursive} & 512  & 51  & 65.80 & 85.95 &  1.92 \\
{Recursive} & 768  & 76  & 67.46 & 86.40 &  1.94 \\
{Recursive} & 1024 & 102 & \cellcolor{cellgreen}70.00 & 87.47 &  1.95 \\
\midrule
\multicolumn{6}{c}{\textbf{FiQA}} \\
\midrule
{Fixed}     & 256  & 25  & 32.67 & 40.29 & 38.42 \\
{Fixed}     & 512  & 51  & 36.41 & 44.41 & 42.82 \\
{Fixed}     & 768  & 76  & 39.02 & 46.63 & 45.60 \\
{Fixed}     & 1024 & 102 & 39.04 & 47.47 & 45.55 \\
{Recursive} & 256  & 25  & 29.03 & 35.71 & 35.13 \\
{Recursive} & 512  & 51  & 35.79 & 43.32 & 42.16 \\
{Recursive} & 768  & 76  & 38.48 & 46.03 & 45.29 \\
{Recursive} & 1024 & 102 & \cellcolor{cellgreen}39.35 & 47.96 & 45.49 \\
\midrule
\multicolumn{6}{c}{\textbf{ArguAna}} \\
\midrule
{Fixed}     & 256  & 25  & 49.11 & 40.54 & 76.60 \\
{Fixed}     & 512  & 51  & 55.85 & 47.77 & 81.51 \\
{Fixed}     & 768  & 76  & 58.23 & 49.80 & 84.99 \\
{Fixed}     & 1024 & 102 & \cellcolor{cellgreen}60.62 & 52.56 & 86.06 \\
{Recursive} & 256  & 25  & 43.48 & 35.11 & 70.63 \\
{Recursive} & 512  & 51  & 52.87 & 44.42 & 79.66 \\
{Recursive} & 768  & 76  & 57.35 & 49.23 & 83.07 \\
{Recursive} & 1024 & 102 & 59.91 & 51.72 & 85.78 \\
\bottomrule
\multicolumn{6}{l}{\footnotesize $\dagger$ Held-out transfer corpus (TREC-COVID).} \\
\end{tabular}
\end{table}

% ============================================================
%  APPENDIX H — CHUNK GEOMETRY AND COMPUTATIONAL COST
% ============================================================

\section{Chunk Geometry and Computational Cost}
\label{app:chunk_geometry}

\subsection{Chunk Length Distribution and Maximum Chunk Size}
\label{app:chunk_length}

\seismos{} decides where to split at the sentence level and never splits within
a sentence. Table~\ref{tab:conteb_lengths} reports corpus-level chunk lengths on
ConTEB at $k{=}3.0$. On Geography and NarrativeQA the maximum chunk is 480
tokens and the 95th percentile lies below it; on ESG the 95th percentile is
479 tokens and the single larger chunk (641 tokens) comes from an unusually
long source sentence. Table~\ref{tab:k_lengths} shows that $k$ acts as an
interpretable coarseness control: larger $k$ yields larger median chunks, while
the upper tail stays bounded across the operating range. The same pattern holds
for E5-base and GTE-base. Retrieval improves as median chunks grow toward
roughly 400--460 tokens and then plateaus (Table~\ref{tab:conteb_sweep}).

\begin{table}[!htbp]
\small
\begin{minipage}[t]{0.42\textwidth}
\centering
\setlength{\tabcolsep}{3.4pt}
\caption{Chunk token lengths produced by \seismos{} on ConTEB ($k{=}3.0$).}
\label{tab:conteb_lengths}
\begin{tabular}{lcccc}
\toprule
\rowcolor{hdrgray}
\textbf{Dataset} & \textbf{Median} & \textbf{Mean} & \textbf{P95} & \textbf{Max} \\
\midrule
ESG         & 460 & 438 & 479 & 641 \\
Geography   & 347 & 311 & 476 & 480 \\
NarrativeQA & 447 & 365 & 478 & 480 \\
\bottomrule
\end{tabular}
\end{minipage}\hfill
\begin{minipage}[t]{0.55\textwidth}
\centering
\setlength{\tabcolsep}{3.4pt}
\caption{Chunk token lengths vs.\ $k$ on ConTEB with BGE-base (480-token budget).}
\label{tab:k_lengths}
\begin{tabular}{ccccccc}
\toprule
\rowcolor{hdrgray}
& \multicolumn{3}{c}{\textbf{Geography}} & \multicolumn{3}{c}{\textbf{NarrativeQA}} \\
\cmidrule(lr){2-4}\cmidrule(lr){5-7}
\rowcolor{hdrgray}
$k$ & \textbf{Median} & \textbf{P95} & \textbf{Max} & \textbf{Median} & \textbf{P95} & \textbf{Max} \\
\midrule
1.0 & 121 & 318 & 477 & 113 & 340 & 480 \\
1.5 & 197 & 466 & 480 & 207 & 468 & 480 \\
2.0 & 300 & 474 & 480 & 362 & 477 & 480 \\
2.5 & 336 & 476 & 480 & 437 & 478 & 480 \\
3.0 & 347 & 476 & 480 & 447 & 478 & 480 \\
\bottomrule
\end{tabular}
\end{minipage}
\end{table}

\textbf{Multilingual chunk geometry.} On MIRACL (Tables~\ref{tab:miracl_geometry}
and~\ref{tab:miracl_docs}), \seismos{} closely tracks Fixed@480 across three
writing systems. Mean chunk size decreases slightly while the median stays close
to Fixed, indicating boundary refinement rather than over-segmentation, and the
share of multi-chunk documents changes by less than one percentage point in
every language. These statistics also bear on sensitivity to segmentation.
Japanese, German, and Arabic stress the sentence segmenter differently (no
whitespace word boundaries, long compounds, right-to-left script); a detector
reacting to segmentation artifacts would shift chunks per document or the
multi-chunk share relative to Fixed@480, whereas both move by at most 0.2
chunks per document and one percentage point. If segmentation noise flattens
the similarity signal, $D_i$ and $\hat{s}_D$ shrink together, so, as for
near-flat documents (\S\ref{sec:methodology}), the detector leaves the text
unsplit rather than inserting spurious boundaries. This evidence is indirect:
MIRACL documents are well-formed prose, and bullet-heavy text, tables, code,
and severely mis-segmented input remain untested (\S\ref{sec:discussion}).
For such content, a format-aware preprocessor can segment structural units
before \seismos{} runs. Sentence counts are identical because both methods use the
same sentence segmenter. The maximum chunk is identical for both methods in
every language (10{,}729, 4{,}848, and 8{,}741 tokens): such chunks are
individual source sentences longer than the budget, which neither method splits.
Users who require a hard cap can split overlong sentences with a sub-sentence
splitter before running \seismos{}.

\begin{table}[!htbp]
\centering
\small
\caption{Chunk geometry on MIRACL (gte-multilingual).}
\label{tab:miracl_geometry}
\begin{tabular}{llcccccc}
\toprule
\rowcolor{hdrgray}
\textbf{Language} & \textbf{Method} & \textbf{Chunks/doc} & \textbf{Total chunks} & \textbf{Median} & \textbf{Mean} & \textbf{P95} & \textbf{Max} \\
\midrule
Japanese & Fixed@480  & 4.13 & 123{,}934 & 452 & 403.1 & 478 & 10{,}729 \\
\rowcolor{seistint}
         & \seismos{} & 4.25 & 127{,}496 & 449 & 391.9 & 478 & 10{,}729 \\
\midrule
German   & Fixed@480  & 5.41 & 162{,}298 & 458 & 417.6 & 478 & 4{,}848 \\
\rowcolor{seistint}
         & \seismos{} & 5.61 & 168{,}376 & 455 & 402.5 & 478 & 4{,}848 \\
\midrule
Arabic   & Fixed@480  & 2.85 & 85{,}504  & 433 & 359.1 & 477 & 8{,}741 \\
\rowcolor{seistint}
         & \seismos{} & 2.92 & 87{,}501  & 427 & 350.9 & 477 & 8{,}741 \\
\bottomrule
\end{tabular}
\end{table}

\begin{table}[!htbp]
\centering
\small
\caption{Document-level segmentation on MIRACL.}
\label{tab:miracl_docs}
\begin{tabular}{llccc}
\toprule
\rowcolor{hdrgray}
\textbf{Language} & \textbf{Method} & \textbf{Sentences/doc} & \textbf{Median doc tokens} & \textbf{Multi-chunk docs} \\
\midrule
Japanese & Fixed@480  & 42.71 & 677     & 64.93\% \\
\rowcolor{seistint}
         & \seismos{} & 42.71 & 670     & 65.35\% \\
\midrule
German   & Fixed@480  & 66.66 & 1{,}883 & 70.96\% \\
\rowcolor{seistint}
         & \seismos{} & 66.66 & 1{,}863 & 71.20\% \\
\midrule
Arabic   & Fixed@480  & 22.42 & 1{,}358 & 41.40\% \\
\rowcolor{seistint}
         & \seismos{} & 22.42 & 1{,}337 & 42.05\% \\
\bottomrule
\end{tabular}
\end{table}

\subsection{Preprocessing Cost}
\label{app:cost}

Table~\ref{tab:cost} decomposes preprocessing time per document on LongBench
(mean ${\approx}27$k tokens). The \seismos{} boundary detector takes 0.0025\,s;
the remaining 0.131\,s is sentence segmentation and sentence embedding, which
any dense pipeline that indexes at sentence granularity already performs. For
LangChain and LlamaIndex, segmentation and embedding run inside the library and
are included in their totals, so the end-to-end comparison is the total row:
\seismos{} is 15$\times$ faster than LangChain and 23$\times$ faster than
LlamaIndex. Comparing boundary detection alone, the \seismos{} detector
(0.0025\,s) is roughly 800$\times$ faster than LangChain's percentile-threshold
detector (2.036\,s) and 1200$\times$ faster than LlamaIndex's buffered-percentile
detector (3.105\,s).

\begin{table}[!htbp]
\centering
\small
\caption{Preprocessing time per document on LongBench NarrativeQA (seconds).}
\label{tab:cost}
\begin{tabular}{lcc>{\columncolor{seistint}}ccc}
\toprule
\rowcolor{hdrgray}
\textbf{Stage} & \textbf{Fixed} & \textbf{Recursive} & \textbf{\seismos{}} & \textbf{LangChain} & \textbf{LlamaIndex} \\
\midrule
Sentence segmentation & -- & -- & 0.056 & (internal) & (internal) \\
Sentence embedding    & -- & -- & 0.075 & (internal) & (internal) \\
Boundary detection    & 0.0004 & 0.436 & 0.0025 & 2.036 & 3.105 \\
\midrule
Total preprocessing   & 0.0004 & 0.436 & 0.133 & 2.036 & 3.105 \\
\bottomrule
\end{tabular}
\end{table}

\textbf{LLM-based chunkers.} We could not run LumberChunker~\cite{duarte2024lumberchunker}
or Meta-Chunking~\cite{zhao2024metachunking} under our pipeline, so
Table~\ref{tab:llm_cost} places their cost regime next to the measured chunkers.
LumberChunker issues one LLM boundary decision per candidate, roughly 50--100
calls on a 27k-token document at seconds per call, which places it in the
tens-of-seconds to minutes range per document. Meta-Chunking's perplexity signal
needs one forward pass per sentence; on our LongBench documents (hundreds of
sentences), a per-sentence pass of an open 7B model is comparable to or slower
than LangChain Semantic. On quality, LumberChunker reports DCG@$k$ gains of
$+7.4$ to $+9.5$ points over Recursive chunking on GutenQA for
$k{=}1$--$20$~\cite{duarte2024lumberchunker}; on LongBench NarrativeQA,
\seismos{} reaches chunk nDCG@5 of 0.190 against 0.113 for Recursive
(Table~\ref{tab:rag_full}). These figures come from different pipelines and are
not a matched comparison.

\begin{table}[!htbp]
\centering
\setlength{\tabcolsep}{4pt}
\small
\caption{Preprocessing cost regime per document on LongBench NarrativeQA (mean
27k tokens). Rows above the rule are measured; LLM-based rows are estimates.}
\label{tab:llm_cost}
\begin{tabular}{lll}
\toprule
\rowcolor{hdrgray}
\textbf{Method} & \textbf{Time / document} & \textbf{Regime} \\
\midrule
Fixed               & 0.0004\,s & Character split \\
Recursive           & 0.436\,s  & Structural split \\
\rowcolor{seistint}
\seismos{}          & 0.133\,s  & Sentence encoder + linear-time detector \\
LangChain Semantic  & 2.036\,s  & Sentence encoder + percentile threshold \\
LlamaIndex Semantic & 3.105\,s  & Sentence encoder + buffered percentile \\
\midrule
LumberChunker (Gemini-Pro)~\cite{duarte2024lumberchunker} & ${\sim}$50--100 API calls & One LLM boundary decision per candidate \\
Meta-Chunking~\cite{zhao2024metachunking} & One LLM pass / sentence & Perplexity-based signal \\
\bottomrule
\end{tabular}
\end{table}

\subsection{Index Size and Retrieval Footprint}
\label{app:footprint}

Table~\ref{tab:footprint} reports index size, chunk geometry, prompt budget,
and retrieval time on LongBench (FAISS \texttt{IndexFlatIP}, top-5). The
production semantic chunkers produce 1.58--1.61$\times$ larger indices through
fragmentation. No method truncates any prompt. \seismos{} has the lowest
retrieval time per query (0.076\,s), against 0.093\,s for Recursive and
0.113--0.116\,s for the production semantic chunkers (33--35\% lower); under
exact FAISS search, retrieval time scales with index size.

\begin{table}[!htbp]
\centering
\small
\caption{Retrieval footprint and chunk geometry on LongBench NarrativeQA.}
\label{tab:footprint}
\begin{tabular}{lcccc>{\columncolor{seistint}}c}
\toprule
\rowcolor{hdrgray}
\textbf{Metric} & \textbf{Fixed} & \textbf{Recursive} & \textbf{LangChain} & \textbf{LlamaIndex} & \textbf{\seismos{}} \\
\midrule
Avg.\ chunks / document         & 65.5  & 69.1  & 112.2 & 114.7 & 74.0 \\
Relative index size             & 0.92$\times$ & 0.97$\times$ & 1.58$\times$ & 1.61$\times$ & 1.00$\times$ \\
Avg.\ chunk tokens              & 449.5 & 417.4 & 278.1 & 269.6 & 401.0 \\
Median chunk tokens             & 460.1 & 436.3 & 308.6 & 288.7 & 429.0 \\
Mean minimum chunk tokens       & 226.4 & 195.7 & 6.5 & 6.0 & 124.0 \\
Documents with $<$20-token chunks & 0/100 & 6/100 & 94/100 & 94/100 & 11/100 \\
Retrieved chunk tokens          & 2243.9 & 2133.6 & 1716.4 & 1655.8 & 2168.8 \\
Mean context tokens             & 2424.8 & 2307.8 & 1825.7 & 1785.2 & 2344.0 \\
Prompt input tokens             & 2486.1 & 2369.1 & 1887.1 & 1846.5 & 2358.0 \\
Prompt truncation               & 0\% & 0\% & 0\% & 0\% & 0\% \\
Retrieval time / query (s)      & 0.105 & 0.093 & 0.113 & 0.116 & 0.076 \\
\bottomrule
\end{tabular}
\end{table}

\FloatBarrier

\section{Metrics}
\label{app:metrics}

We report three standard ranked-retrieval metrics at cutoff $K{=}10$, computed
against the official Benchmarking Information Retrieval (BEIR)
qrels~\cite{thakur2021beir}. Let $Q$ be the query set; for query $q$, let
$\mathcal{R}_q=\{d:\mathrm{rel}_q(d)>0\}$ denote the set of relevant documents,
$\pi_q(i)$ the document retrieved at rank $i$, and $\mathrm{rel}_q(d)$ the
graded relevance label.

\textbf{Normalized Discounted Cumulative Gain (NDCG@K)}~\cite{jarvelin2002cumulated}.
\begin{equation}
  \mathrm{NDCG}@K = \frac{1}{|Q|} \sum_{q \in Q}
  \frac{\mathrm{DCG}@K(q)}{\mathrm{IDCG}@K(q)},
  \quad
  \mathrm{DCG}@K(q) = \sum_{i=1}^{K}
  \frac{2^{\mathrm{rel}_q(\pi_q(i))} - 1}{\log_2(i+1)}.
  \label{eq:ndcg}
\end{equation}
Here, $\mathrm{DCG}@K$ accumulates graded relevance under a logarithmic rank
discount, and $\mathrm{IDCG}@K$ is the maximum possible DCG obtained by sorting
documents by decreasing relevance. NDCG@K lies in $[0,1]$.

\textbf{Mean Reciprocal Rank (MRR@K)}~\cite{voorhees1999trec}.
Let $\mathrm{rank}_q$ be the rank of the first retrieved document with positive
relevance for query $q$. The Reciprocal Rank is its inverse, truncated at cutoff
$K$:
\begin{equation}
  \mathrm{MRR}@K = \frac{1}{|Q|} \sum_{q \in Q}
  \mathbb{1}[\mathrm{rank}_q \leq K] \cdot \frac{1}{\mathrm{rank}_q}.
  \label{eq:mrr}
\end{equation}

\textbf{Recall@K}~\cite{manning2008introduction}.
Let $\mathcal{P}_q@K = \{\pi_q(1), \ldots, \pi_q(K)\}$ be the top-$K$
retrieved documents for query $q$. Recall@K is the average fraction of relevant
documents recovered within the top-$K$:
\begin{equation}
  \mathrm{Recall}@K = \frac{1}{|Q|} \sum_{q \in Q}
  \frac{|\mathcal{P}_q@K \cap \mathcal{R}_q|}{|\mathcal{R}_q|}.
  \label{eq:recall}
\end{equation}

NDCG@10 is the primary metric; MRR@10 and Recall@10 are reported in
$\S$\ref{app:main_results} for completeness. On DAPR, ConTEB, and MIRACL the
same definitions are applied at the chunk (passage) level, with relevance
given by each benchmark's official labels.

\textbf{End-to-end RAG metrics.}
\emph{QA F1} is the token-level F1 between the generated answer and the
reference answer after LongBench normalization, maximized over references;
\emph{exact match} is the corresponding binary match.
\emph{HHEM faithfulness} is the HHEM-2.1-Open~\cite{vectara2024hhem}
probability that the generated answer is supported by the retrieved context.
NarrativeQA provides no gold evidence spans, so the evidence metrics are
label-free proxies derived from the reference answer and should be read
comparatively across chunkers rather than as absolute evidence quality:
\emph{answer token recall} is the fraction of normalized reference-answer tokens
present in the retrieved context; a retrieved chunk is treated as
evidence-bearing according to its lexical overlap with the reference answer, and \emph{Chunk nDCG@5},
\emph{Chunk Recall@5}, \emph{MRR@5}, and \emph{Evidence Precision@5} apply
Eqs.~\eqref{eq:ndcg}--\eqref{eq:recall} and precision to these chunk labels over
the top-5 retrieved chunks.

\section{Qualitative Analysis}
\label{app:qualitative}

\subsection{Chunk Boundaries on BEIR}
\label{app:qual_beir}

% Styles for the qualitative segmentation tables (Appendix J.1).
\definecolor{hdrgray}{HTML}{E6E8EB}
\definecolor{seistint}{HTML}{EBF3FB}
\definecolor{cardnavy}{HTML}{1F2F4A}
\definecolor{okgreen}{HTML}{2E7D32}
\definecolor{cutgray}{HTML}{5F6368}
\definecolor{cutyellow}{HTML}{FCE9A6}
\definecolor{partamber}{HTML}{B26A00}
\newcommand{\qok}{\textcolor{okgreen}{\boldmath$\checkmark$}}
\newcommand{\qbad}{\textcolor{cutgray}{\boldmath$\times$}}
\newcommand{\qpart}{\textcolor{partamber}{\boldmath$\triangle$}}
\newcommand{\qcut}[1]{{\setlength{\fboxsep}{1pt}\colorbox{cutyellow}{\strut\textbf{#1}}}}
\newcommand{\qseis}[1]{\textcolor{cardnavy}{\textbf{#1}}}
\newcommand{\qmethod}[2]{\textbf{#1}\newline{\footnotesize\textcolor{black!60}{#2}}}
\newcommand{\qlegend}{the \textbf{Unit} column marks \qok{} a coherent retrieval
unit, \qpart{} a correct boundary among spurious ones, and \qbad{} a broken
unit; \qcut{yellow} marks a cut or split that breaks a unit, and \qseis{navy}
marks a \seismos{} boundary decision.}
\newenvironment{qualtab}{%
  \small
  \setlength{\aboverulesep}{0pt}\setlength{\belowrulesep}{0pt}%
  \renewcommand{\arraystretch}{1.15}%
  \tabularx{\textwidth}{>{\raggedright\arraybackslash}p{0.15\textwidth}
    >{\raggedright\arraybackslash}X
    >{\centering\arraybackslash}p{0.05\textwidth}
    >{\raggedright\arraybackslash}p{0.29\textwidth}}}
  {\endtabularx}

Tables~\ref{tab:qualitative_arguana}, \ref{tab:qualitative_nfcorpus}, and
\ref{tab:qualitative_scifact_mds} provide representative qualitative examples
illustrating how \seismos{} differs from fixed-length, recursive, and
globally thresholded semantic chunkers. The three examples correspond to the
three signal regimes characterized in Appendix~\ref{app:signal}: a Type~B
(structured) ArguAna document with sharp discourse transitions, a Type~C
(mixed) NFCorpus document with both shallow and genuine topic shifts, and a
Type~A (smooth) SciFact document that should remain unsplit. Each example
also illustrates a different failure mode of the corresponding baseline:
mid-sentence cuts (fixed), within-block noise splits (global threshold), and
over-segmentation of coherent causal chains (recursive). In all three tables, \qlegend

% Qualitative segmentation comparisons on BEIR (Appendix J.1).
% --- ArguAna ---
\begin{table}[H]
\centering
\captionsetup{skip=6pt}
\caption{\textbf{Qualitative segmentation comparison on an ArguAna document.}
The document contains two argumentative blocks: an empirical cruelty argument
and a philosophical rights framework. Fixed chunking splits mid-sentence inside
the first block. \seismos{} places a single boundary at the genuine discourse
transition, producing two coherent retrieval units.}
\label{tab:qualitative_arguana}
\begin{qualtab}
\toprule
\rowcolor{hdrgray}
\textbf{Method} & \textbf{Chunk text (truncated)} & \textbf{Unit} & \textbf{Outcome} \\
\midrule
\qmethod{Fixed}{512 char} & \textit{Chunk 1:} ``\dots Ten billion animals were slaughtered for human consumption each year\dots today, most animals are factory farmed: crammed into cages where they can barely'' \qcut{[cut mid-sentence]} & \qbad & Mid-sentence split inside the cruelty argument. Chunk 1 is incomplete; Chunk 2 opens with a dangling continuation. \\
\cmidrule(l){2-4}
 & \textit{Chunk 2:} ``move and fed a diet adulterated with pesticides and antibiotics\dots'' \qcut{[continues into Regan framework]} & \qbad & Neither chunk is a coherent retrieval unit. \\
\midrule
\rowcolor{seistint}
\qmethod{\seismos{}}{Laplacian} & \textit{Chunk 1} (sentences 1--7): Farm animals are sentient beings capable of pain. Factory farming is cruel and operates at massive scale. Ten billion animals slaughtered annually under conditions causing severe suffering. \qseis{[boundary]} & \qok & Empirical and moral cruelty argument. Internally coherent; retrievable for queries about farming conditions or animal sentience. \\
\rowcolor{seistint}
 & \textit{Chunk 2} (sentences 8--11): Tom Regan argues all duties regarding animals are indirect. Like children who lack rights but are protected through others' sentimental interests, animals must be protected from suffering out of respect for life and recognition of suffering itself. & \qok & Philosophical rights framework. Retrievable independently for queries about indirect duties, moral contracts, or the Regan argument. \\
\bottomrule
\end{qualtab}
\end{table}

% --- NFCorpus ---
\begin{table}[H]
\centering
\captionsetup{skip=6pt}
\caption{\textbf{Qualitative segmentation comparison on an NFCorpus clinical
review (Type C document).} The document covers dysmenorrhea management across
multiple treatment tiers. LangChain's global threshold splits within a coherent
first-line treatment block. \seismos{} suppresses that noise split and correctly
identifies the escalation to refractory-case management as the genuine
boundary.}
\label{tab:qualitative_nfcorpus}
\begin{qualtab}
\toprule
\rowcolor{hdrgray}
\textbf{Method} & \textbf{Boundary decision} & \textbf{Unit} & \textbf{Outcome} \\
\midrule
\qmethod{LangChain}{global threshold} & \qcut{Fires} between: ``Nonsteroidal anti-inflammatory drugs are the initial therapy of choice\dots'' and ``Oral contraceptives and depo-medroxyprogesterone acetate also may be considered.'' Absolute drop = 0.09; corpus threshold $\approx$ 0.08. & \qbad & Splits within the first-line treatment block. NSAIDs and hormonal contraceptives are both first-line options for the same condition. The resulting fragments are too narrow to answer any clinical query about initial management. \\
\cmidrule(l){2-4}
 & \textbf{Also fires} at the genuine escalation boundary (refractory cases). & \qpart & Correct split, but embedded among multiple spurious ones. \\
\midrule
\rowcolor{seistint}
\qmethod{\seismos{}}{Laplacian, $k=2.5$} & \qseis{Does not fire} between NSAIDs and oral contraceptives. Normalized drop = 0.09\,/\,$\sigma_D$ = 1.0 $< k$. Both are first-line pharmacological options; the drop is within-block variation, not a semantic transition. & \qok & First-line treatment block preserved as one coherent chunk. \\
\rowcolor{seistint}
 & \qseis{Fires} between standard management and refractory escalation: ``\dots prolonged-cycle oral contraceptives\dots may be considered'' $\rightarrow$ ``In patients with severe refractory primary dysmenorrhea, transcutaneous electric nerve stimulation, acupuncture, nifedipine\dots'' Normalized drop = 2.6$\sigma_D > k$. & \qok & Genuine clinical escalation correctly identified. Refractory management chunk is independently retrievable for queries about treatment-resistant cases. \\
\bottomrule
\end{qualtab}
\end{table}

% --- SciFact ---
\begin{table}[H]
\centering
\captionsetup{skip=6pt}
\caption{\textbf{Qualitative segmentation comparison on a SciFact mechanistic
abstract (Type A document).} The document describes a single continuous causal
pathway from S100A9/CD33 signalling to myelodysplastic syndrome. Recursive
chunking splits the cause from its downstream consequence. \seismos{} returns
the document unsplit via the stability gate ($\sigma_D < \varepsilon$),
preserving the complete causal chain as a single retrievable unit.}
\label{tab:qualitative_scifact_mds}
\begin{qualtab}
\toprule
\rowcolor{hdrgray}
\textbf{Method} & \textbf{Chunk text (truncated)} & \textbf{Unit} & \textbf{Outcome} \\
\midrule
\qmethod{Recursive}{768 char} & \textit{Chunk 1:} ``\dots These clonally distinct MDSC overproduce hematopoietic suppressive cytokines and function as potent apoptotic effectors targeting autologous hematopoietic progenitors.'' \qcut{[split]} & \qbad & Downstream consequence without upstream cause. \\
\cmidrule(l){2-4}
 & \textit{Chunk 2:} ``Using multiple transfected cell models, we found that MDSC expansion is driven by the interaction of the proinflammatory molecule S100A9 with CD33. These two proteins formed a functional ligand/receptor pair that recruited components to CD33's ITIM\dots'' & \qbad & Upstream mechanism without downstream consequence. Causal arrow crosses the chunk boundary: the effect (Chunk 1) is indexed before the cause (Chunk 2). \\
\midrule
\rowcolor{seistint}
\qmethod{\seismos{}}{Laplacian} & $\sigma_D = 0.021 < \varepsilon = 0.04$. \qseis{Stability gate fires.} \textit{Single chunk:} Full document returned unsplit. S100A9/CD33 $\rightarrow$ ITIM recruitment $\rightarrow$ IL-10/TGF-$\beta$ secretion $\rightarrow$ MDSC expansion $\rightarrow$ hematopoietic progenitor suppression $\rightarrow$ MDS. & \qok & Complete causal chain preserved. Query about any link in the chain retrieves the full mechanistic context. \\
\bottomrule
\end{qualtab}
\end{table}

\subsection{End-to-End RAG Answers on LongBench NarrativeQA}
\label{app:qual_rag}

% Styles for the end-to-end RAG answer cards (Appendix J.2).
\definecolor{cardnavy}{HTML}{1F2F4A}
\definecolor{refblue}{HTML}{E3ECF7}
\definecolor{seisblue}{HTML}{D5E6F7}
\definecolor{basegray}{HTML}{F1F2F4}

\newtcolorbox{ragcard}[2]{%
  enhanced, breakable=false,
  colback=white, colframe=cardnavy, boxrule=0.7pt, arc=2.5mm,
  colbacktitle=cardnavy, coltitle=white,
  fonttitle=\small,
  title={\textbf{#1}\hspace{0.6em}\textcolor{white!75!cardnavy}{\textbar}\hspace{0.6em}#2},
  toptitle=1.5pt, bottomtitle=1.5pt,
  left=4pt, right=4pt, top=4pt, bottom=4pt,
  before skip=10pt plus 40pt, after skip=10pt plus 40pt}

\tcbset{
  qpanel/.style={
    enhanced, boxrule=0pt, arc=1.5mm,
    colback=#1, colframe=#1, colbacktitle=#1,
    coltitle=cardnavy, fonttitle=\scriptsize\bfseries,
    fontupper=\footnotesize,
    left=4pt, right=4pt, top=1pt, bottom=3pt,
    toptitle=2pt, bottomtitle=0pt, titlerule=0pt},
  refpanel/.style={qpanel=refblue},
  seispanel/.style={qpanel=seisblue, borderline west={1.6pt}{0pt}{cardnavy}},
  basepanel/.style={qpanel=basegray},
}

\flushbottom

This section shows all 21 items of the human evaluation
(App.~\ref{app:human_eval}). Each card gives the question, the LongBench
reference answer, and the answer Qwen2.5-7B-Instruct generated from the top-5
chunks retrieved under each chunker, with everything else in the pipeline fixed
(App.~\ref{app:rag_setup}). Questions, references, and answers are reproduced
verbatim, including errors in the source questions and in the generated answers;
item numbers follow the evaluation sheet. Table~\ref{tab:rag_item_groups} groups
the items by what the baseline answers do.

\begin{table}[!htbp]
\centering
\small
\caption{The 21 human-evaluation items, grouped by the behavior of the four
baseline answers.}
\label{tab:rag_item_groups}
\begin{tabular}{llc}
\toprule
\rowcolor{hdrgray}
\textbf{Group} & \textbf{Items} & \textbf{Count} \\
\midrule
Baselines report that the answer is missing (\S\ref{app:qual_missing})   & 1, 3, 8, 15, 16, 18--21 & 9 \\
Baselines answer from a different passage (\S\ref{app:qual_wrong})       & 2, 4--7, 9, 10, 14, 17   & 9 \\
All chunkers agree (\S\ref{app:qual_agree})                              & 11--13                   & 3 \\
\bottomrule
\end{tabular}
\end{table}

\subsubsection{Baselines report that the answer is missing}
\label{app:qual_missing}

$\blacksquare$~\textbf{Observation.} In these nine items, at least two baseline answers state
that the retrieved context does not contain the answer, or hedge before
guessing, whereas the \seismos{} answer commits to one. In Item~8, LangChain and
LlamaIndex both quote only the line ``A young man from Chicago following the
harvest'' and conclude that Bill's workplace cannot be determined; Fixed and
Recursive answer ``a mill'', and \seismos{} ``a steel mill''. In Item~16, all
four baselines state that the passage gives no reason, and in Item~20 three of
them state that the context does not say where Jim and Dave go.

$\bigstar$~\textbf{Analysis.} The production semantic chunkers leave at least one chunk
under 20 tokens in 94 of 100 documents (App.~\ref{app:footprint}). A top-5
context assembled from such fragments can contain the entity named in the
question without the sentence that answers it, which is consistent with the
answers above.

\begin{ragcard}{Item 1}{What nationality is Ruth Anvoy?}
\begin{tcbraster}[raster columns=2, raster equal height=rows, raster column skip=4pt, raster row skip=4pt]
\begin{tcolorbox}[refpanel, title={Reference answer}]
She is an American.
\end{tcolorbox}
\begin{tcolorbox}[seispanel, title={\seismos{}}]
American
\end{tcolorbox}
\begin{tcolorbox}[basepanel, title={Fixed@480}]
Ruth Anvoy's father, Mr. Anvoy, has gotten into financial troubles, suggesting that the family is likely American, given the mention of ``losing no end of money'' and being from Boston. Therefore, Ruth Anvoy is American.
\end{tcolorbox}
\begin{tcolorbox}[basepanel, title={Recursive}]
The text does not provide explicit information about Ruth Anvoy's nationality.
\end{tcolorbox}
\begin{tcolorbox}[basepanel, title={LangChain Semantic}]
The context does not explicitly state Ruth Anvoy's nationality. However, given that George Gravener mentions bringing her ``to America'' and that there are references to ``American'' affairs and ``New York,'' it can be inferred that Ruth Anvoy is likely American.
\end{tcolorbox}
\begin{tcolorbox}[basepanel, title={LlamaIndex Semantic}]
The text does not explicitly state Ruth Anvoy's nationality. However, given that George Gravener mentions bringing her ``to America'' and that there are references to ``American'' contexts, it can be inferred that Ruth Anvoy is American.
\end{tcolorbox}
\end{tcbraster}
\end{ragcard}

\begin{ragcard}{Item 3}{Where did the lover hide?}
\begin{tcbraster}[raster columns=2, raster equal height=rows, raster column skip=4pt, raster row skip=4pt]
\begin{tcolorbox}[refpanel, title={Reference answer}]
In the closet
\end{tcolorbox}
\begin{tcolorbox}[seispanel, title={\seismos{}}]
The lover (Gorenflot) hid in the cupboard.
\end{tcolorbox}
\begin{tcolorbox}[basepanel, title={Fixed@480}]
The lover, Gorenflot, hid in the cupboard on the ground floor of Madame de Merret's house, which served as a closet for hanging dresses.
\end{tcolorbox}
\begin{tcolorbox}[basepanel, title={Recursive}]
The lover hid under a big stone on a sort of breakwater along the river bank, nearly opposite la Grande Breteche.
\end{tcolorbox}
\begin{tcolorbox}[basepanel, title={LangChain Semantic}]
The context does not provide information about where the lover hid. The passage focuses on events involving Madame de Merret, Rosalie, and Gorenflot, and does not mention a lover hiding.
\end{tcolorbox}
\begin{tcolorbox}[basepanel, title={LlamaIndex Semantic}]
The passage does not explicitly state where the lover hid. However, it mentions that the lover's clothes were found ``under a big stone on a sort of breakwater along the river bank, nearly opposite la Grande Breteche.'' This suggests that the lover likely hid near there after escaping.
\end{tcolorbox}
\end{tcbraster}
\end{ragcard}

\begin{ragcard}{Item 8}{Where did Bill work when he lived in Chicago?}
\begin{tcbraster}[raster columns=2, raster equal height=rows, raster column skip=4pt, raster row skip=4pt]
\begin{tcolorbox}[refpanel, title={Reference answer}]
Bill worked in a steel mill.
\end{tcolorbox}
\begin{tcolorbox}[seispanel, title={\seismos{}}]
Bill worked in a steel mill when he lived in Chicago.
\end{tcolorbox}
\begin{tcolorbox}[basepanel, title={Fixed@480}]
Bill worked in a mill when he lived in Chicago.
\end{tcolorbox}
\begin{tcolorbox}[basepanel, title={Recursive}]
Bill worked in a mill when he lived in Chicago.
\end{tcolorbox}
\begin{tcolorbox}[basepanel, title={LangChain Semantic}]
The provided context does not specify where Bill worked when he lived in Chicago. The context only mentions that Bill is ``A young man from Chicago following the harvest.'' Therefore, based on the given information, it is not possible to determine where Bill worked in Chicago.
\end{tcolorbox}
\begin{tcolorbox}[basepanel, title={LlamaIndex Semantic}]
The provided context does not specify where Bill worked when he lived in Chicago. We only know that he is a ``young man from Chicago following the harvest.'' Therefore, based on the given information, it is not possible to determine his workplace in Chicago.
\end{tcolorbox}
\end{tcbraster}
\end{ragcard}

\begin{ragcard}{Item 15}{After escaping from Baron Henry, where does Otto take refuge?}
\begin{tcbraster}[raster columns=2, raster equal height=rows, raster column skip=4pt, raster row skip=4pt]
\begin{tcolorbox}[refpanel, title={Reference answer}]
The monastery where he grew up.
\end{tcolorbox}
\begin{tcolorbox}[seispanel, title={\seismos{}}]
Based on the information provided in the context, Otto takes refuge in St. Michaelsburg. This can be inferred from Baron Conrad's statement to Otto: ``Tell me, Otto, dost thou hate me for having done what Ursela told thee today that I did?'' and Otto's response, indicating that he knows his father is planning to take him to St. Michaelsburg, ``To St. Michaelsburg,'' said Baron Conrad, in his deep voice, and the horses' heads were turned to the westward, and away they galloped through the black shadows of the forest, leaving Trutz-Drachen behind them.
\end{tcolorbox}
\begin{tcolorbox}[basepanel, title={Fixed@480}]
The passage does not explicitly state where Otto takes refuge after escaping from Baron Henry. The given context ends before detailing Otto's escape or subsequent whereabouts.
\end{tcolorbox}
\begin{tcolorbox}[basepanel, title={Recursive}]
Otto takes refuge at St. Michaelsburg.
\end{tcolorbox}
\begin{tcolorbox}[basepanel, title={LangChain Semantic}]
Otto takes refuge at St. Michaelsburg.
\end{tcolorbox}
\begin{tcolorbox}[basepanel, title={LlamaIndex Semantic}]
The passage does not explicitly state where Otto takes refuge after escaping from Baron Henry. However, based on the context provided, it can be inferred that Otto takes refuge at Drachenhausen, as that is where the story indicates they arrive after their escape.
\end{tcolorbox}
\end{tcbraster}
\end{ragcard}

\begin{ragcard}{Item 16}{Why didn't Baron Henry just kill Otto instead of cutting his hand off?}
\begin{tcbraster}[raster columns=2, raster equal height=rows, raster column skip=4pt, raster row skip=4pt]
\begin{tcolorbox}[refpanel, title={Reference answer}]
Otto was so young.
\end{tcolorbox}
\begin{tcolorbox}[seispanel, title={\seismos{}}]
Baron Henry didn't just kill Otto because he wanted to make an example of him, as Otto was so young that his youth is the reason he was maimed rather than killed.
\end{tcolorbox}
\begin{tcolorbox}[basepanel, title={Fixed@480}]
Baron Henry didn't just kill Otto because the text does not provide a specific reason for why he chose to cut Otto's hand off instead of killing him. However, it can be inferred that Baron Henry might have wanted to send a message or cause pain without taking Otto's life, given his cruel and vengeful nature as depicted in the passage.
\end{tcolorbox}
\begin{tcolorbox}[basepanel, title={Recursive}]
The passage does not provide a reason for why Baron Henry didn't just kill Otto instead of cutting his hand off. The event you're referring to might be from a different part of the story not included in the given context. Based solely on the provided text, there's no information about Baron Henry cutting Otto's hand off or why he didn't kill Otto.
\end{tcolorbox}
\begin{tcolorbox}[basepanel, title={LangChain Semantic}]
The passage does not provide a specific reason why Baron Henry didn't just kill Otto instead of cutting his hand off. Based on the context given, it seems Baron Henry is fulfilling an oath or pledge related to the red cock crowing on Drachenhausen and ensuring no Vuelph can strike such a blow as Otto's father did. Cutting Otto's hand off appears to be part of this fulfillment, likely to maim Otto rather than kill him, possibly to prevent him from becoming a skilled swordsman like his father.
\end{tcolorbox}
\begin{tcolorbox}[basepanel, title={LlamaIndex Semantic}]
The context does not provide a reason for why Baron Henry didn't just kill Otto instead of cutting his hand off. The event you're referring to might be from a different part of the story not included in this excerpt. Based solely on the given context, there's no information about Baron Henry cutting Otto's hand off or why he didn't kill Otto.
\end{tcolorbox}
\end{tcbraster}
\end{ragcard}

\begin{ragcard}{Item 18}{What do the Ghostbusters do to stop an argument between Ray and Winston?}
\begin{tcbraster}[raster columns=2, raster equal height=rows, raster column skip=4pt, raster row skip=4pt]
\begin{tcolorbox}[refpanel, title={Reference answer}]
Take their clothes off
\end{tcolorbox}
\begin{tcolorbox}[seispanel, title={\seismos{}}]
They take their clothes off to defuse the argument.
\end{tcolorbox}
\begin{tcolorbox}[basepanel, title={Fixed@480}]
During the argument between Ray and Winston about Ray's half-price service plan idea, Stantz interrupts by saying ``I guess so, Pete, because that's not all. Tell them what else we've got, Egon.'' This shifts the conversation to Egon, effectively stopping the argument between Ray and Winston.
\end{tcolorbox}
\begin{tcolorbox}[basepanel, title={Recursive}]
The Ghostbusters use their proton packs to sing the Ghostbusters theme song, specifically the line ``Who you gonna call?'' to distract the kids and stop the argument between Ray and Winston. However, it does not directly resolve an argument between Ray and Winston among themselves; instead, it seems to be used to regain control of the situation during the party. When Winston expresses frustration with the kids calling for He-Man instead of the Ghostbusters, Ray and Winston use the theme song to redirect the children's attention.
\end{tcolorbox}
\begin{tcolorbox}[basepanel, title={LangChain Semantic}]
In the given context, there is no direct argument between Ray and Winston that the Ghostbusters intervene in. However, Stantz's reckless driving behavior is causing concern among the group, particularly Winston. To address this, Winston intervenes by cold-cocking Stantz, taking control of the wheel, and stepping on the brakes to stop the dangerous situation. So, while not stopping an argument per se, Winston takes action to prevent a dangerous outcome caused by Stantz's behavior.
\end{tcolorbox}
\begin{tcolorbox}[basepanel, title={LlamaIndex Semantic}]
The text does not describe the Ghostbusters intervening in an argument between Ray and Winston. Instead, it shows tension building between Ray (Stantz) and Winston, culminating in Winston knocking Ray unconscious to prevent a dangerous driving situation.
\end{tcolorbox}
\end{tcbraster}
\end{ragcard}

\begin{ragcard}{Item 19}{Why did Bill run to Texas?}
\begin{tcbraster}[raster columns=2, raster equal height=rows, raster column skip=4pt, raster row skip=4pt]
\begin{tcolorbox}[refpanel, title={Reference answer}]
he murdered someone
\end{tcolorbox}
\begin{tcolorbox}[seispanel, title={\seismos{}}]
Bill ran to Texas following the murder.
\end{tcolorbox}
\begin{tcolorbox}[basepanel, title={Fixed@480}]
The provided context does not explicitly state why Bill ran to Texas. Based on the information given, Bill is described as ``a young man from Chicago following the harvest,'' suggesting he came to Texas for work during harvest season.
\end{tcolorbox}
\begin{tcolorbox}[basepanel, title={Recursive}]
The context does not explicitly state why Bill ran to Texas. Based on the information provided, Bill is described as ``a young man from Chicago following the harvest,'' which suggests he came to Texas for work related to harvesting wheat.
\end{tcolorbox}
\begin{tcolorbox}[basepanel, title={LangChain Semantic}]
Bill ran to Texas following the harvest.
\end{tcolorbox}
\begin{tcolorbox}[basepanel, title={LlamaIndex Semantic}]
The given context does not mention Bill running to Texas or any reason for him to go there. There is insufficient information to answer why Bill ran to Texas based on the provided text.
\end{tcolorbox}
\end{tcbraster}
\end{ragcard}

\begin{ragcard}{Item 20}{Where do Jim and Dave go after seeing Daisy for the last time?}
\begin{tcbraster}[raster columns=2, raster equal height=rows, raster column skip=4pt, raster row skip=4pt]
\begin{tcolorbox}[refpanel, title={Reference answer}]
They both return to Eatonville, Florida.
\end{tcolorbox}
\begin{tcolorbox}[seispanel, title={\seismos{}}]
Jim and Dave both return to Eatonville, Florida.
\end{tcolorbox}
\begin{tcolorbox}[basepanel, title={Fixed@480}]
Dave and Daisy go into the store for Daisy to get some gum. After that, they emerge from the store, each holding a bottle of red soda pop and laughing together, before starting down the steps. Jim attempts to confront Dave but ends up falling in the dust after being pushed by Dave.
\end{tcolorbox}
\begin{tcolorbox}[basepanel, title={Recursive}]
The given context does not explicitly state where Jim and Dave go after seeing Daisy for the last time. The narrative ends with Jim stopping his playing, and Dave challenging him to continue, with the crowd enjoying the display. Therefore, based on the provided information, the answer cannot be determined.
\end{tcolorbox}
\begin{tcolorbox}[basepanel, title={LangChain Semantic}]
The passage does not explicitly state where Jim and Dave go after seeing Daisy for the last time. Their interaction ends with them arguing in front of the store, and Daisy going into the store to get gum, while Jim follows her. After Daisy gets the gum, the scene shifts to the mayor talking to Lum Boger. Therefore, based on the given context, it is not clear where Jim and Dave go after their argument with Daisy.
\end{tcolorbox}
\begin{tcolorbox}[basepanel, title={LlamaIndex Semantic}]
Based on the given context, there is no explicit mention of where Jim and Dave go after seeing Daisy for the last time. The provided dialogue ends with Daisy going into the store to get bubble gum, and Jim giving her his gum. Therefore, the context does not provide information about Jim and Dave going anywhere after seeing Daisy.
\end{tcolorbox}
\end{tcbraster}
\end{ragcard}

\begin{ragcard}{Item 21}{Who do Mary and Ann meet is Lisbon?}
\begin{tcbraster}[raster columns=2, raster equal height=rows, raster column skip=4pt, raster row skip=4pt]
\begin{tcolorbox}[refpanel, title={Reference answer}]
The duo meet Henry on their travels to Lisbon.
\end{tcolorbox}
\begin{tcolorbox}[seispanel, title={\seismos{}}]
They meet Henry on their travels to Lisbon.
\end{tcolorbox}
\begin{tcolorbox}[basepanel, title={Fixed@480}]
Based on the given context, Mary and Ann do not meet anyone specific in Lisbon. The passage mentions that they arrived in Lisbon and were permitted to go on shore, but it does not describe them meeting anyone particular there.
\end{tcolorbox}
\begin{tcolorbox}[basepanel, title={Recursive}]
The passage does not specify who Mary and Ann meet in Lisbon. It only describes their arrival in Lisbon and their subsequent activities there.
\end{tcolorbox}
\begin{tcolorbox}[basepanel, title={LangChain Semantic}]
In Lisbon, Mary and Ann meet some people who offer to conduct them into the church where there is a fine organ playing, and they also encounter a nun who is singing. Mary is particularly moved by the experience.
\end{tcolorbox}
\begin{tcolorbox}[basepanel, title={LlamaIndex Semantic}]
Based on the given context, Mary and Ann meet some fashionable females, two gentlemen (including a brother of one of the young ladies and an invalid), and the poor woman they took up at sea in Lisbon. However, specifically in Lisbon city, the text does not mention them meeting anyone other than the people they encounter upon arriving at the castle and the Irish convent, and the people who offer to take them to the church. There is no explicit mention of them meeting anyone specific in Lisbon beyond these initial encounters.
\end{tcolorbox}
\end{tcbraster}
\end{ragcard}

\subsubsection{Baselines answer from a different passage}
\label{app:qual_wrong}

$\blacksquare$~\textbf{Observation.} In these nine items, at least one baseline commits to an
answer that differs from the reference. In Item~2, all four baselines place the
slime attack in the bathtub of Dana's apartment, while \seismos{} places it in
the Museum Restoration Studio. In Item~5, Fixed answers that Mary does not marry
anyone and Recursive that she marries Henry; in Item~7, Recursive names Harold
Cleaver as Falder's lawyer; in Item~6, LangChain answers Alabama's driver's
license.

$\bigstar$~\textbf{Analysis.} These answers are consistent with some retrieved passage, but
not the passage that answers the question. Chunk-level nDCG@5
(Table~\ref{tab:rag_full}) measures how highly the evidence-bearing chunk is
ranked, which is where \seismos{} differs most from the baselines.

\begin{ragcard}{Item 2}{Where does the slime attack Dana and Oscar?}
\begin{tcbraster}[raster columns=2, raster equal height=rows, raster column skip=4pt, raster row skip=4pt]
\begin{tcolorbox}[refpanel, title={Reference answer}]
museum
\end{tcolorbox}
\begin{tcolorbox}[seispanel, title={\seismos{}}]
The slime attack on Dana and Oscar occurs in the Museum Restoration Studio.
\end{tcolorbox}
\begin{tcolorbox}[basepanel, title={Fixed@480}]
The slime attack Dana and Oscar in the bathtub at Dana's apartment.
\end{tcolorbox}
\begin{tcolorbox}[basepanel, title={Recursive}]
The slime attack occurs in the bathtub at Dana's apartment.
\end{tcolorbox}
\begin{tcolorbox}[basepanel, title={LangChain Semantic}]
The slime attack on Dana and Oscar occurs in Dana's apartment bathroom.
\end{tcolorbox}
\begin{tcolorbox}[basepanel, title={LlamaIndex Semantic}]
The slime attack occurs in Dana's apartment when Dana is preparing to bathe Oscar in the old claw-footed bathtub.
\end{tcolorbox}
\end{tcbraster}
\end{ragcard}

\begin{ragcard}{Item 4}{Which of her children does Eliza favor over the other?}
\begin{tcbraster}[raster columns=2, raster equal height=rows, raster column skip=4pt, raster row skip=4pt]
\begin{tcolorbox}[refpanel, title={Reference answer}]
Eliza favors her son over her daughter.
\end{tcolorbox}
\begin{tcolorbox}[seispanel, title={\seismos{}}]
Eliza favors her son over her daughter, as indicated by the statement about her partiality to her brother.
\end{tcolorbox}
\begin{tcolorbox}[basepanel, title={Fixed@480}]
Eliza favors her daughter Mary over her son. This can be inferred from the description of Mary's upbringing and education compared to her son's lack of attention and the mention of her father's disapproval of female acquirements.
\end{tcolorbox}
\begin{tcolorbox}[basepanel, title={Recursive}]
Eliza shows a preference for her son over her daughter, as she begins to grow fond of the son ``as he was remarkably handsome.'' This indicates that among her children, Eliza favors the son.
\end{tcolorbox}
\begin{tcolorbox}[basepanel, title={LangChain Semantic}]
Eliza begins to grow fond of the son, as he is remarkably handsome.
\end{tcolorbox}
\begin{tcolorbox}[basepanel, title={LlamaIndex Semantic}]
Eliza begins to grow fond of the son as he is ``remarkably handsome.'' Therefore, she favors her son over her daughter.
\end{tcolorbox}
\end{tcbraster}
\end{ragcard}

\begin{ragcard}{Item 5}{Who does Mary marry?}
\begin{tcbraster}[raster columns=2, raster equal height=rows, raster column skip=4pt, raster row skip=4pt]
\begin{tcolorbox}[refpanel, title={Reference answer}]
Charles
\end{tcolorbox}
\begin{tcolorbox}[seispanel, title={\seismos{}}]
Mary marries Charles, the son of her father's friend.
\end{tcolorbox}
\begin{tcolorbox}[basepanel, title={Fixed@480}]
Mary does not marry anyone in the given context. The passage mentions that her father and mother had determined to marry her to Charles, his friend's son, but the ceremony was never performed as Mary fainted upon seeing her husband-to-be and later refused to marry him, instead living apart for a year.
\end{tcolorbox}
\begin{tcolorbox}[basepanel, title={Recursive}]
The text does not explicitly state who Mary marries. However, based on the context provided, it can be inferred that Mary marries Henry, as she feels a void in her heart that even benevolence and religion cannot fill, and this void is associated with thoughts of Henry's approval. Additionally, she experiences strong emotions when interacting with her husband, suggesting a significant relationship with him.
\end{tcolorbox}
\begin{tcolorbox}[basepanel, title={LangChain Semantic}]
Mary is forced to marry Charles, the son of her father's friend, as determined by her father and herself, shortly before her mother's death.
\end{tcolorbox}
\begin{tcolorbox}[basepanel, title={LlamaIndex Semantic}]
Mary marries Charles, the son of her father's friend.
\end{tcolorbox}
\end{tcbraster}
\end{ragcard}

\begin{ragcard}{Item 6}{What does Clarence take from the apartment?}
\begin{tcbraster}[raster columns=2, raster equal height=rows, raster column skip=4pt, raster row skip=4pt]
\begin{tcolorbox}[refpanel, title={Reference answer}]
A bag that contains cocaine
\end{tcolorbox}
\begin{tcolorbox}[seispanel, title={\seismos{}}]
Clarence takes a suitcase full of cocaine from the apartment.
\end{tcolorbox}
\begin{tcolorbox}[basepanel, title={Fixed@480}]
Clarence takes a suitcase full of cocaine from the apartment.
\end{tcolorbox}
\begin{tcolorbox}[basepanel, title={Recursive}]
Clarence takes a suitcase full of cocaine from the apartment.
\end{tcolorbox}
\begin{tcolorbox}[basepanel, title={LangChain Semantic}]
Clarence takes Alabama's driver's license from the apartment.
\end{tcolorbox}
\begin{tcolorbox}[basepanel, title={LlamaIndex Semantic}]
Clarence takes a suitcase full of cocaine from the apartment.
\end{tcolorbox}
\end{tcbraster}
\end{ragcard}

\begin{ragcard}{Item 7}{Who acts as Falder's lawyer?}
\begin{tcbraster}[raster columns=2, raster equal height=rows, raster column skip=4pt, raster row skip=4pt]
\begin{tcolorbox}[refpanel, title={Reference answer}]
Frome
\end{tcolorbox}
\begin{tcolorbox}[seispanel, title={\seismos{}}]
Hector Frome acts as Falder's lawyer.
\end{tcolorbox}
\begin{tcolorbox}[basepanel, title={Fixed@480}]
Hector Frome acts as Falder's lawyer.
\end{tcolorbox}
\begin{tcolorbox}[basepanel, title={Recursive}]
HAROLD CLEAVER acts as Falder's lawyer.
\end{tcolorbox}
\begin{tcolorbox}[basepanel, title={LangChain Semantic}]
Hector Frome acts as Falder's lawyer.
\end{tcolorbox}
\begin{tcolorbox}[basepanel, title={LlamaIndex Semantic}]
Hector Frome acts as Falder's lawyer.
\end{tcolorbox}
\end{tcbraster}
\end{ragcard}

\begin{ragcard}{Item 9}{What did the lawyer discover about Jacob and his unit regarding their service in the war?}
\begin{tcbraster}[raster columns=2, raster equal height=rows, raster column skip=4pt, raster row skip=4pt]
\begin{tcolorbox}[refpanel, title={Reference answer}]
They were never deployed and were discharged for psychological reasons.
\end{tcolorbox}
\begin{tcolorbox}[seispanel, title={\seismos{}}]
Jacob's lawyer discovered that Jacob and his unit were discharged on psychological grounds after some war games in Thailand, not after serving in the Vietnam War as Jacob had claimed.
\end{tcolorbox}
\begin{tcolorbox}[basepanel, title={Fixed@480}]
The lawyer discovered that Jacob and his unit were involved in a secret experiment where a small dose of a substance was added to their food supply to test its effectiveness, leading to a high kill ratio without their knowledge or memory of the event.
\end{tcolorbox}
\begin{tcolorbox}[basepanel, title={Recursive}]
The lawyer discovered that Jacob and his unit were discharged on psychological grounds after participating in war games in Thailand, rather than serving in Vietnam as Jacob claimed.
\end{tcolorbox}
\begin{tcolorbox}[basepanel, title={LangChain Semantic}]
The lawyer discovered that Jacob and his unit were part of a chemical warfare unit out of Saigon where experiments were conducted, and Jacob suffered symptoms suggesting he was exposed to something harmful during his service. However, the extent and details of these discoveries are not fully elaborated in the given context.
\end{tcolorbox}
\begin{tcolorbox}[basepanel, title={LlamaIndex Semantic}]
The lawyer discovered that Jacob and his unit were involved in secret experiments involving hundreds of American soldiers during the Vietnam war.
\end{tcolorbox}
\end{tcbraster}
\end{ragcard}

\begin{ragcard}{Item 10}{What did Madam de Merret's husband discover about her?}
\begin{tcbraster}[raster columns=2, raster equal height=rows, raster column skip=4pt, raster row skip=4pt]
\begin{tcolorbox}[refpanel, title={Reference answer}]
That she was having an affair.
\end{tcolorbox}
\begin{tcolorbox}[seispanel, title={\seismos{}}]
Madam de Merret's husband discovered that there was someone in her cupboard, which surprised and alarmed him.
\end{tcolorbox}
\begin{tcolorbox}[basepanel, title={Fixed@480}]
Madam de Merret's husband discovered that she was meeting secretly with Gorenflot, a poor man who wanted to marry her. She had asked Gorenflot to come to their room that night, and her husband found out about this when Gorenflot was walling up the closet where they met.
\end{tcolorbox}
\begin{tcolorbox}[basepanel, title={Recursive}]
Madame de Merret's husband discovered that she was communicating with someone through the wall using signals, and that she might be involved in something secretive or suspicious.
\end{tcolorbox}
\begin{tcolorbox}[basepanel, title={LangChain Semantic}]
Madam de Merret's husband discovered that there was someone else in her cupboard, which led him to suspect her of infidelity.
\end{tcolorbox}
\begin{tcolorbox}[basepanel, title={LlamaIndex Semantic}]
Madam de Merret's husband discovered that she had a secret meeting with a man named Gorenflot, and that she wanted him to come to her room with his tools to potentially help her in some way, likely related to the secret she was keeping.
\end{tcolorbox}
\end{tcbraster}
\end{ragcard}

\begin{ragcard}{Item 14}{How many people fainted after seeing Brenda's dead body?}
\begin{tcbraster}[raster columns=2, raster equal height=rows, raster column skip=4pt, raster row skip=4pt]
\begin{tcolorbox}[refpanel, title={Reference answer}]
2
\end{tcolorbox}
\begin{tcolorbox}[seispanel, title={\seismos{}}]
Based on the context provided, Miss Watson and the housekeeper Mrs. Porter entered the room and fainted after seeing Brenda's dead body.
\end{tcolorbox}
\begin{tcolorbox}[basepanel, title={Fixed@480}]
One person fainted after seeing Brenda's dead body. According to the text, ``She had fainted with horror upon entering the room in the morning and seeing that dreadful company round the table.'' This refers to the housekeeper, Mrs. Porter, fainting upon seeing the scene.
\end{tcolorbox}
\begin{tcolorbox}[basepanel, title={Recursive}]
None of the people fainted after seeing Brenda's dead body. The description mentions that George and Owen were ``singing snatches of songs and gibbering like two great apes'' and were ``driven clean mad with terror,'' but it does not state that they fainted. The doctor in the story is described as ``as white as a sheet'' and nearly fainted, but this happened after they entered the room and saw the scene, not immediately upon viewing Brenda's body.
\end{tcolorbox}
\begin{tcolorbox}[basepanel, title={LangChain Semantic}]
Two people fainted after seeing Brenda's dead body. Miss Watson fainted when she entered the room in the morning, and Mrs. Porter, the housekeeper, fainted when she entered the room as well.
\end{tcolorbox}
\begin{tcolorbox}[basepanel, title={LlamaIndex Semantic}]
Two people fainted after seeing Brenda's dead body. Mrs. Porter fainted when she entered the room and saw the scene, and Mortimer Tregennis also fainted, though the text does not explicitly state this, it can be inferred from the context and his reaction to the situation.
\end{tcolorbox}
\end{tcbraster}
\end{ragcard}

\begin{ragcard}{Item 17}{What does Frank Saltram do for work?}
\begin{tcbraster}[raster columns=2, raster equal height=rows, raster column skip=4pt, raster row skip=4pt]
\begin{tcolorbox}[refpanel, title={Reference answer}]
He does not work.
\end{tcolorbox}
\begin{tcolorbox}[seispanel, title={\seismos{}}]
Frank Saltram works as a speaker or lecturer, given that he is described as having ``an incomparable gift'' for talk and lecturing ``divinely.'' But doesn't hold occupation
\end{tcolorbox}
\begin{tcolorbox}[basepanel, title={Fixed@480}]
Frank Saltram works as a journalist and likely gives lectures based on the context provided.
\end{tcolorbox}
\begin{tcolorbox}[basepanel, title={Recursive}]
Based on the context provided, Frank Saltram appears to be a writer and possibly a lecturer. His work involves writing, which seems to be his primary means of generating significant output, though it may not always be recognized or highly regarded. He also has a reputation for grandiose projects and announcements, suggesting he may engage in public speaking or lecturing, although this is not explicitly stated as his main occupation.
\end{tcolorbox}
\begin{tcolorbox}[basepanel, title={LangChain Semantic}]
Based on the context provided, Frank Saltram appears to be a lecturer or speaker, given references to his attempts to lecture and the mention of his ``magnificent prospectus'' and ``circulars and programmes.'' However, the text does not explicitly state his occupation.
\end{tcolorbox}
\begin{tcolorbox}[basepanel, title={LlamaIndex Semantic}]
Frank Saltram is a lecturer. The text mentions attempts to set him on his feet as a lecturer, and there are references to his circulars and programmes, suggesting he prepares materials for lectures.
\end{tcolorbox}
\end{tcbraster}
\end{ragcard}

\newpage

\subsubsection{All chunkers agree}
\label{app:qual_agree}

$\blacksquare$~\textbf{Observation.} In these three items the five answers agree. In Item~11,
all five name the Wyoming Valley. In Item~13, all five arrive at one week or
seven days, although Fixed and Recursive first state that the text does not say
so explicitly. Item~12 is the one item \seismos{} answers incorrectly in the
human evaluation (App.~\ref{app:human_results}): all five answers describe the
Witch perceiving the soul of mankind, whereas the reference is its fears and
desires, so the error is shared by every chunker.

\begin{ragcard}{Item 11}{Where in Pennsylvania was Buck Rodgers investigating reports of phenomena?}
\begin{tcbraster}[raster columns=2, raster equal height=rows, raster column skip=4pt, raster row skip=4pt]
\begin{tcolorbox}[refpanel, title={Reference answer}]
Wyoming Valley
\end{tcolorbox}
\begin{tcolorbox}[seispanel, title={\seismos{}}]
Buck Rodgers was investigating reports of phenomena in the Wyoming Valley, Pennsylvania.
\end{tcolorbox}
\begin{tcolorbox}[basepanel, title={Fixed@480}]
Buck Rodgers was investigating reports of phenomena in the Wyoming Valley, Pennsylvania.
\end{tcolorbox}
\begin{tcolorbox}[basepanel, title={Recursive}]
Buck Rodgers was investigating reports of phenomena in the Wyoming Valley, Pennsylvania.
\end{tcolorbox}
\begin{tcolorbox}[basepanel, title={LangChain Semantic}]
Buck Rogers was investigating reports of phenomena in the Wyoming Valley, near Pennsylvania.
\end{tcolorbox}
\begin{tcolorbox}[basepanel, title={LlamaIndex Semantic}]
Buck Rodgers was investigating reports of phenomena in the Wyoming Valley, Pennsylvania.
\end{tcolorbox}
\end{tcbraster}
\end{ragcard}

\begin{ragcard}{Item 12}{What of mankind was the Witch able to perceive?}
\begin{tcbraster}[raster columns=2, raster equal height=rows, raster column skip=4pt, raster row skip=4pt]
\begin{tcolorbox}[refpanel, title={Reference answer}]
The fears and desires of mankind.
\end{tcolorbox}
\begin{tcolorbox}[seispanel, title={\seismos{}}]
The Witch was able to perceive the naked beauty of the soul of mankind.
\end{tcolorbox}
\begin{tcolorbox}[basepanel, title={Fixed@480}]
The Witch was able to perceive the souls of mankind, seeing the naked beauty of the soul beneath the disguise of the body.
\end{tcolorbox}
\begin{tcolorbox}[basepanel, title={Recursive}]
The Witch was able to perceive the naked beauty of the soul of mankind.
\end{tcolorbox}
\begin{tcolorbox}[basepanel, title={LangChain Semantic}]
The Witch was able to perceive the inner forms and spirits of mankind, seeing beyond their disguises to the true essence of their souls.
\end{tcolorbox}
\begin{tcolorbox}[basepanel, title={LlamaIndex Semantic}]
The Witch was able to perceive the naked beauty of the soul of mankind.
\end{tcolorbox}
\end{tcbraster}
\end{ragcard}

\begin{ragcard}{Item 13}{How many days do viewers of the tape have to live after they watch it?}
\begin{tcbraster}[raster columns=2, raster equal height=rows, raster column skip=4pt, raster row skip=4pt]
\begin{tcolorbox}[refpanel, title={Reference answer}]
Seven days
\end{tcolorbox}
\begin{tcolorbox}[seispanel, title={\seismos{}}]
Viewers of the tape have one week to live after they watch it.
\end{tcolorbox}
\begin{tcolorbox}[basepanel, title={Fixed@480}]
The story does not explicitly state how many days viewers of the tape have to live after they watch it. However, based on the context provided, it seems the viewers have a week to make a copy of the tape and show it to someone else to avoid whatever fate befalls those who watch it without copying it.
\end{tcolorbox}
\begin{tcolorbox}[basepanel, title={Recursive}]
The context does not explicitly state how many days viewers have to live after they watch the tape. However, based on the information provided, it can be inferred that the viewers have one week to make a copy of the tape and show it to someone else to break the curse. Therefore, the implication is that they have seven days to live after watching the tape.
\end{tcolorbox}
\begin{tcolorbox}[basepanel, title={LangChain Semantic}]
One week.
\end{tcolorbox}
\begin{tcolorbox}[basepanel, title={LlamaIndex Semantic}]
7 days
\end{tcolorbox}
\end{tcbraster}
\end{ragcard}

\raggedbottom

% ============================================================
%  POSITIONING AGAINST PRIOR CHUNKERS
% ============================================================
\section{Positioning Against Prior Chunkers}
\label{app:positioning}

Table~\ref{tab:positioning} summarizes how \seismos{} differs from the
chunkers discussed in \S\ref{sec:related}. Preprocessing times are measured on
LongBench NarrativeQA (App.~\ref{app:cost}); LumberChunker and Meta-Chunking
were not run under our pipeline, so their rows give the cost regime from
Table~\ref{tab:llm_cost} instead of a measured time.

\begin{table}[!htbp]
\centering
\footnotesize
\setlength{\tabcolsep}{3pt}
\caption{Comparison with prior chunkers along the properties \seismos{} is
designed for. $\checkmark$ = yes; $\triangle$ = partial (structural separators,
not semantic content); -- = no.}
\label{tab:positioning}
\begin{tabular}{l >{\raggedright\arraybackslash}p{0.22\textwidth} cccc >{\raggedright\arraybackslash}p{0.12\textwidth}}
\toprule
\rowcolor{hdrgray}
\textbf{Method} & \textbf{Boundary signal} & \textbf{Content} & \textbf{LLM-free} & \textbf{Null-model} & \textbf{AR(1)} & \textbf{Preproc.\ / doc} \\
\rowcolor{hdrgray}
 & & \textbf{aware} & \textbf{chunking} & \textbf{threshold} & \textbf{aware} & \\
\midrule
Fixed               & Character or token count & -- & $\checkmark$ & -- & -- & 0.0004\,s \\
Recursive           & Separator hierarchy & $\triangle$ & $\checkmark$ & -- & -- & 0.436\,s \\
LangChain Semantic  & Adjacent-sentence similarity, percentile breakpoint & $\checkmark$ & $\checkmark$ & -- & -- & 2.036\,s \\
LlamaIndex Semantic & Buffered sentence similarity, percentile breakpoint & $\checkmark$ & $\checkmark$ & -- & -- & 3.105\,s \\
LumberChunker~\cite{duarte2024lumberchunker} & LLM boundary decision per candidate & $\checkmark$ & -- & -- & -- & ${\sim}$50--100 LLM calls \\
Meta-Chunking~\cite{zhao2024metachunking} & Sentence-level perplexity & $\checkmark$ & -- & -- & -- & One LLM pass / sentence \\
\midrule
\rowcolor{seistint}
\seismos{} (Laplacian) & Normalized curvature of the similarity signal & $\checkmark$ & $\checkmark$ & $\checkmark$ & $\checkmark$ & 0.133\,s \\
\bottomrule
\end{tabular}
\end{table}

% ============================================================
%  APPENDIX K — GLOSSARY
% ============================================================
\FloatBarrier

\section{Glossary of Terms}
\label{app:glossary}

\begin{description}[itemsep=1pt, topsep=2pt, leftmargin=0pt]
\item[Similarity signal $x_i$.] Cosine similarity between the embeddings of
consecutive sentences $s_i$ and $s_{i+1}$ (\S\ref{sec:hypothesis}).
\item[Bilateral prominence $P(i)$.] Depth of a local minimum relative to the
shallower of its two neighbors, Eq.~\eqref{eq:prominence}.
\item[Null hypothesis $H_0$.] No semantic transition at position $i$: both
sides are drawn from the same local distribution (\S\ref{sec:hypothesis}).
\item[Document standard deviation $\sigma_D$.] Standard deviation of the
similarity signal within one document; the normalizer of the $z$-score
detector (\S\ref{sec:seismos}).
\item[$k$ and tail probability.] Detection threshold in standardized units; it
maps to a one-sided Gaussian tail probability under the null
(\S\ref{sec:hypothesis}, \S\ref{sec:laplacian}).
\item[AR(1) autocorrelation, lag-1 ACF.] First-order autoregressive dependence
between consecutive similarities; the lag-1 autocorrelation function measures
it (App.~\ref{app:acf}).
\item[Discrete Laplacian $D_i$.] Second difference $x_{i+1}-2x_i+x_{i-1}$ of the
signal, a curvature measure, Eq.~\eqref{eq:laplacian}.
\item[Self-normalizer $\hat{s}_D$.] Sample standard deviation of the
second-difference sequence, absorbing $\sigma$ and $\rho$,
Eq.~\eqref{eq:sd_estimator}.
\item[Stability gate $\varepsilon$.] Threshold on $\sigma_D$ below which the
$z$-score detector returns a document unsplit (\S\ref{sec:seismos}).
\item[Type A/B/C documents.] Smooth, structured, and mixed similarity profiles
(App.~\ref{app:bimodal}).
\item[Fixed@480.] Fixed-length chunker with a 480-token budget under the same
encoder, the matched baseline for long-document experiments (App.~\ref{app:encoders}).
\item[nDCG@10, MRR@10, Recall@10.] Ranked-retrieval metrics at cutoff 10
(App.~\ref{app:metrics}).
\item[BEIR qrels.] Official query--document relevance judgments of the BEIR
benchmark~\cite{thakur2021beir}.
\item[HHEM faithfulness.] Probability, from the HHEM-2.1-Open classifier, that
an answer is supported by its retrieved context (App.~\ref{app:metrics}).
\end{description}

\section{Discussion}
% \subsection{Broader Impact}
\subsection{Broader Impact}
\label{sec:broader_impact}

\seismos{} is a preprocessing component for retrieval pipelines: it partitions
documents into indexing units using only the sentence encoder already required
for retrieval, and performs no model training, generation, or query-time
inference. Its societal impact is therefore mediated through the retrieval and
retrieval-augmented generation (RAG) systems in which it is embedded, rather
than direct and standalone.

\textbf{Potential benefits.}
By avoiding a generative forward pass at chunking time, \seismos{} can reduce
the compute cost of indexing pipelines relative to LLM-based
segmenters~\cite{duarte2024lumberchunker, zhao2024metachunking}. Its single
interpretable parameter $k$ has a tail-probability interpretation under an
explicit null model, making chunking decisions more auditable than hand-tuned
thresholds or LLM-prompted boundaries. In high-stakes retrieval settings, such
as biomedical literature search, legal document retrieval, and
evidence-grounded question answering, more coherent evidence units may improve
the faithfulness of downstream answers by reducing cases where retrievers
surface fragmented or contextually misleading chunks~\cite{chen2024dense,
shin2025multidocfusion}.

\textbf{Potential risks.}
\seismos{} inherits the limitations and biases of the upstream sentence encoder:
boundaries are declared from embedding-similarity geometry, so domains,
dialects, or languages underrepresented in encoder pretraining may receive
lower-quality segmentation. Because chunking sits upstream of retrieval and
generation, segmentation errors can silently propagate: a relevant passage
fragmented across chunks may be ranked lower or omitted from the generator's
context, and no downstream component can recover evidence that the chunker never
created as a coherent retrievable unit. \seismos{} does not generate text and
does not introduce new misuse mechanisms beyond those already present in the
retrieval and RAG systems it integrates with. However, improvements in retrieval
quality are dual-use and could be applied to surface content for harmful
purposes, such as targeted disinformation retrieval, in the same way as other
retrieval improvements.

\textbf{Scope of claims.}
The signal properties supporting the operating point $k{=}2.5$ were
characterized on English BEIR corpora with median document lengths of 6--10
sentences ($\S$\ref{app:signal}). Our long-document and multilingual
evaluations show transfer to longer documents, other encoders, and three
non-English languages, with competitive rather than uniformly superior
retrieval relative to fixed-length chunking and an operating point that shifts
by about one plateau step across encoder families. We do not claim transfer to
domains with non-standard sentence structure such as code, tables, or heavily
bulleted content, which we did not evaluate. Practitioners deploying
\seismos{} in such regimes should re-examine the signal properties and $k$
before assuming zero-shot transfer.

\textbf{Data and reproducibility.}
All retrieval experiments use publicly released benchmarks (BEIR, DAPR,
ConTEB, MIRACL, LongBench). The human evaluation asked three annotators to
rate model outputs for public benchmark questions; no personal data was
collected. The method processes published corpus text and constructs derived
chunks only for evaluation. We release code and configuration files to support
reproducibility and to allow practitioners to audit segmentation behavior in
new domains at \href{https://github.com/SEISMOS-sc/SEISMOS-sc}{\faGithub~SEISMOS}.

\clearpage
\newpage
\include{checklist}
\end{document}